\documentclass{l4dc2027}

\title[Fully Online Decentralized Learning in Markov $\alpha$-Potential Games]{Fully Online Decentralized  Learning in Markov $\alpha$-Potential Games with High-Probability Nash Regret and Last-Iterate Guarantees}
\usepackage{times}
\usepackage{xcolor} 
\let\For\relax
\usepackage{algpseudocode} 
\newtheorem{assumption}[theorem]{Assumption}
\DeclareMathOperator*{\argmin}{arg\,min}
\providecommand{\TV}{\mathrm{TV}}

\usepackage{etoolbox}
\newcommand{\compactdisplaygaps}{%
  \setlength{\abovedisplayskip}{8pt plus 2pt minus 3pt}%
  \setlength{\belowdisplayskip}{8pt plus 2pt minus 3pt}%
  \setlength{\abovedisplayshortskip}{0pt plus 2pt}%
  \setlength{\belowdisplayshortskip}{5pt plus 2pt minus 2pt}%
}
\appto\normalsize{\compactdisplaygaps}
\AtBeginDocument{\compactdisplaygaps}
\newcommand{\compacttheoremgaps}{%
  \setlength{\topsep}{6pt plus 2pt minus 2pt}%
}
\AtBeginEnvironment{definition}{\compacttheoremgaps}
\AtBeginEnvironment{assumption}{\compacttheoremgaps}
\AtBeginEnvironment{theorem}{\compacttheoremgaps}
\AtBeginEnvironment{lemma}{\compacttheoremgaps}
\AtBeginEnvironment{corollary}{\compacttheoremgaps}
\AtBeginEnvironment{remark}{\compacttheoremgaps}

\author{%
 \Name{S. Rasoul Etesami} \Email{etesami1@illinois.edu}\\
 \addr Department of Industrial and Systems Engineering, Coordinated Science Laboratory\\University of Illinois Urbana-Champaign, Urbana, IL, 61801
}

\begin{document}

\maketitle

\begin{abstract}%
We study decentralized learning of Nash equilibria (NE) in infinite-horizon discounted Markov games under bandit feedback, focusing on Markov $\alpha$-potential games. We develop an algorithm for a fully online setting in which each player receives a single realized cost sample per time step and updates its policy only at the visited state along a continuing trajectory, without any coordination. In this setting, we address the challenges of online state visitation, drifting occupancy measures, simultaneous policy adaptation, and one-sample estimation through novel stopping-time, coupling, charging, and dynamic-tracking arguments. Our algorithm achieves a high-probability $\widetilde O(T^{-1/5})$ 
time-averaged Nash-gap (NE-regret) bound, together with residual terms 
capturing the potential approximation error $\alpha$, estimation-oracle 
bias $L_{\widehat A}$, and transition sensitivity $\delta_P$, thereby 
accommodating multiple sources of approximation error within a unified 
finite-time analysis. With a different choice of parameters, we also 
show that the same algorithm achieves a high-probability 
$\widetilde O(T^{-1/9})$ last-iterate NE-gap bound with slightly worse residual 
terms. Crucially, neither bound depends on a distribution-mismatch 
coefficient, which can scale prohibitively with the size of the state 
space. To our knowledge, this work provides the first fully online,
decentralized learning framework that establishes both finite-time
NE-regret and last-iterate NE-gap guarantees for Markov
$\alpha$-potential games, thereby closing an important gap in the literature.
\end{abstract}


\section{Introduction}
\label{sec:introduction}

Learning equilibrium behavior in strategic multi-agent systems is a fundamental problem at the intersection of game theory and machine learning. In a noncooperative system, each player seeks to optimize its own objective while the environment evolves as other players learn simultaneously. Nash equilibrium (NE) provides a natural stability benchmark: at an NE, no player can improve its objective through a unilateral deviation. In large-scale systems, practical equilibrium learning requires three properties that are often in tension: \emph{convergence}, \emph{scalability}, and \emph{independence}. Ideally, a learning rule should converge within a controlled time, avoid exponential dependence on the number of players when the game structure permits, and allow each player to learn from local observations without exchanging information. These requirements are particularly challenging under bandit feedback, where each player observes only its realized cost.

Markov (or stochastic) games, introduced by \citep{shapley1953stochastic}, extend normal-form games to sequential environments in which the state evolves stochastically with the players' joint actions, modeling applications in wireless communication~\citep{altman2008constrained}, transportation and routing~\citep{fox2022independent}, and cyber-physical security~\citep{etesami2019dynamic}. Unlike in repeated static games, current actions in Markov games affect 
both instantaneous costs and future state distributions, coupling 
strategic interactions with long-run state occupancies. This dynamic 
coupling, together with the general computational intractability of 
computing equilibria~\citep{daskalakis2009complexity}, motivates the study 
of structured game classes with exploitable geometry. Potential 
games~\citep{introMondererShapley1996} provide a canonical example by 
aligning unilateral changes in players' objectives with changes in a 
common potential function. This notion was extended to Markov potential 
games (MPGs) by \citep{introMacua2018}. We adopt the policy-level 
formulation of \citep{leonardos2022global} for MPGs, who established the global 
convergence of independent policy-gradient methods to NE policies. 
MPGs have since emerged as an important model class for developing 
provably convergent multi-agent reinforcement learning algorithms.

Despite this potential structure, finite-time guarantees under genuinely \emph{independent} learning remain challenging. In our setting, players exchange neither policies, gradients, nor cost functions, and need not observe others' actions; they independently randomize, observe only their own realized costs, and learn from local samples in a shared evolving Markov environment. The environment is therefore nonstationary from each player's perspective as all players adapt simultaneously. The difficulty is amplified in the fully online setting, where the system is not reset and the policies are updated only at the visited states along a single continuing trajectory. Our goal is to establish finite-time, high-probability guarantees
on both the \emph{time-averaged NE gap}, also referred to as
\emph{NE regret}, and the \emph{last-iterate NE gap} under this
decentralized, fully online, bandit-feedback regime.

\subsection{Related Literature}\label{subsec:intro-related-work}

 A substantial recent literature has established increasingly sharp convergence guarantees for policy-gradient-type methods in exact MPGs. \citep{fox2022independent} proved last-iterate asymptotic convergence of independent natural policy gradient (NPG) to an NE policy in MPGs with constant learning rates. \citep{ding2022independent} obtained global nonasymptotic rates for independent policy gradient, including an $O(1/\epsilon^2)$ exact-gradient iteration bound and sample-based guarantees with function approximation. \citep{zhang2022global} analyzed decentralized softmax gradient and natural-gradient play, with and without log-barrier regularization, and quantified the role of trajectory-dependent constants. \citep{introZhangRenLi2024} further studied stationary points, local stability, and sample complexity for gradient play in stochastic games, obtaining global guarantees for MPGs. \citep{sun2023provably} sharpened the exact-policy-evaluation complexity of independent NPG to $O(1/\epsilon)$ under a suboptimality-gap condition. \citep{introAlatur2024} showed that Kullback–Leibler (KL) regularized policy mirror descent can improve the dependence on the number of players. \citep{introZhangDecoupled2023} considered finite-horizon Markov games with decoupled agent dynamics, deriving price-of-anarchy results and a distributed soft policy-iteration method with sample-complexity guarantees for the MPG subclass. \citep{introDong2024} studied stochastic-cost and bandit-feedback potential games and MPGs using a Frank--Wolfe method with exploration and episodic full-table gradient estimation, achieving an expected Nash regret of $O(T^{-1/5})$ for MPGs.

Several complementary extensions further illustrate the breadth of independent policy-gradient methods for structured Markov games. \citep{introCheng2024} move beyond the discounted setting and establish global convergence of independent policy gradient and NPG for infinite-horizon average-reward MPGs. Given access to a gradient or differential-$Q$ oracle, their policy-gradient, proximal-$Q$, and NPG methods reach an $\epsilon$-NE in $O(1/\epsilon^2)$ iterations; they also provide a sample-based policy-gradient guarantee with $\widetilde O(1/\epsilon^5)$ sample complexity. \citep{introJordan2024} study constrained MPGs and develop an independent policy-gradient method for computing approximate constrained NEs based on proximal-point-type updates. Thus, although these works substantially broaden the scope of independent learning in MPGs, their algorithmic and sampling models remain different from the fully online regime considered here, in which each player receives a single realized cost sample per time step and updates its policy only at the visited state, along a single evolving trajectory.

An earlier fully online approach for exact MPGs is due to 
\citet{introMaheshwari2025}, who studied independent and decentralized 
learning in infinite-horizon discounted MPGs, where players observe 
realized states and their own payoffs without knowing the underlying 
model. Their two-timescale actor--critic dynamics update the 
$Q$-estimates faster than the policies, with asymptotic convergence 
established via asynchronous stochastic approximation. \citet{maheshwari2024convergence} extended this framework 
to general-sum Markov games using a gradient-level notion of 
approximate potentiality, but their guarantees remain asymptotic 
and involve distribution-mismatch and ergodicity-dependent coefficients. 
In contrast, our fully online algorithm applies to the more general 
class of Markov $\alpha$-potential games, introduced 
by~\citet{introGuo2026}, which allow for uniform additive errors 
of at most $\alpha$ between changes in a player's objective under 
unilateral deviations and the corresponding changes in a potential 
function. Moreover, our algorithm 
accommodates additional sources of error in the one-sample estimation 
oracle and establishes explicit high-probability finite-time bounds 
on both the NE regret and the last-iterate NE gap without relying 
on distribution-mismatch coefficients.

\citep{introGuo2026} showed that Markov $\alpha$-potential games encompass important structured models, including Markov congestion games and perturbed team games, and derived Nash-regret guarantees for projected gradient ascent and sequential maximum-improvement schemes under exact $Q$-function oracle access. More broadly, \citep{introGuoLiZhang2025} develop an $\alpha$-potential framework for general $N$-player dynamic games, characterize approximate potentiality through asymmetries of second-order derivatives, and specialize it to stochastic differential games with distributed and mean-field interactions. While these works provide complementary perspectives on approximate potentiality, our focus is on finite-state, finite-action Markov games under substantially weaker feedback: players learn independently from bandit samples, including in a fully online regime. \citep{das2024learning} developed an episodic best-response algorithm for constrained Markov $\alpha$-potential games with finite-time guarantees for approximate NE.
In contrast, our algorithm is fully online and uncoordinated, operates on a single uninterrupted trajectory, and achieves logarithmic rather than polynomial dependence on the inverse failure probability.

A closely related structural direction considers stochastic games
with independent or decoupled dynamics. \citep{etesami2024learning,qin2023scalable}
studied $n$-player stochastic games with independently evolving
state-action processes coupled through their payoffs, without imposing
an MPG assumption. Using local payoff observations, they developed independent
episodic algorithms with high-probability polynomial-time and
sample-complexity guarantees under fixed-comparator Nash regret.
\citep{etesami2026fully} extended this framework to fully online learning,
achieving a high-probability $\widetilde O(T^{-1/2})$
fixed-comparator Nash regret bound and hence an approximate coarse-correlated
equilibrium guarantee, as well as asymptotic last-iterate convergence to
a stationary $\epsilon$-NE under global variational stability.
\citep{introJordanKamgarpour2026} considered partially observable Markov
potential games (POMGs) with decoupled transition and observation
dynamics. Under filter stability, they construct a finite-history
superstate Markov game that inherits a near-potential structure,
enabling communication-free approximate-NE learning with quasi-polynomial
sample and computational complexity. While these works exploit
independent transition dynamics, our framework allows coupled dynamics
under full state observability and establishes finite-time NE-regret
and last-iterate NE-gap bounds under approximate potentiality.

Another line of research studies decentralized $Q$-learning
and best-response dynamics in stochastic games.
For two-player zero-sum games,
\citep{sayin2021decentralized,sayin2022fictitious} established
asymptotic convergence guarantees for decentralized $Q$-learning
and fictitious play, respectively. For weakly acyclic stochastic
games, including exact MPGs,
\citep{arslan2017decentralized,yongacoglu2025unsynchronized}
developed decentralized $Q$-learning algorithms with synchronized
and unsynchronized exploration phases, respectively, without
explicit polynomial-time rates. \citep{gao2023sample} established
finite-sample guarantees for the synchronized setting with
exponential dependence on the number of players.
Our approach requires neither exploration phases nor coordination
and provides high-probability finite-time guarantees with
polynomial dependence on the number of players.

In an earlier version of this work~\citep{etesami2026high}, we established
a high-probability NE-regret bound of $\widetilde O(T^{-2/15})$, up to
additive residual terms, for fully online KL-projected NPG in Markov
$\alpha$-potential games. Here, by introducing a squared-$\ell_1$ proximal
update and an adaptive stepsize rule, we improve the NE-regret rate to
$\widetilde O(T^{-1/5})$ and establish a last-iterate NE-gap bound of
$\widetilde O(T^{-1/9})$ while substantially reducing the residual
terms to their fundamental limits.
Table~\ref{tab:intro-comparison} compares our work with existing
approaches in terms of information structure and convergence
guarantees. While some methods achieve faster rates under stronger
assumptions or in expectation, we establish high-probability
guarantees for fully online, decentralized learning in Markov
$\alpha$-potential games.

\begin{table}[t]
\centering
\caption{Comparison with related results. Finite-time guarantees include bounds on regret, iterations, or sample complexity. In the last-iterate column, \emph{Yes} denotes asymptotic convergence and an explicit rate denotes a finite-time bound at a prescribed terminal time.}
\label{tab:intro-comparison}
\newcommand{\comparisoncell}[1]{\ensuremath{\vcenter{\hbox{\shortstack{#1}}}}}
\renewcommand{\arraystretch}{1.78}
\setlength{\tabcolsep}{3pt}
\resizebox{\linewidth}{!}{%
\begin{tabular}{lccccccc}
\hline
Work & Game class & Feedback/oracle & Independent & \comparisoncell{Fully\\online}
& \comparisoncell{Finite-\\time} & \comparisoncell{Last\\iterate} & Main distinction \\
\hline
\citep{fox2022independent}
& MPG
& \comparisoncell{exact policy\\quantities}
& Yes & No & No & Yes
& \comparisoncell{asymptotic last-iterate\\NPG convergence} \\
\hline

\citep{ding2022independent}
& MPG
& \comparisoncell{exact / sampled\\gradients}
& Yes & No & Yes & --
& \comparisoncell{global PG rates;\\function approximation} \\
\hline

\citep{introCheng2024}
& \comparisoncell{average-reward\\MPG}
& \comparisoncell{oracle / sampled\\gradients}
& Yes & No & Yes & --
& \comparisoncell{independent PG/NPG\\for average reward} \\
\hline

\citep{introJordan2024}
& \comparisoncell{constrained\\MPG}
& \comparisoncell{stochastic\\gradients}
& Yes & No & Yes & --
& \comparisoncell{independent learning\\with constraints} \\
\hline

\citep{zhang2022global}
& MPG
& gradient access
& Yes & No & Yes & --
& \comparisoncell{softmax PG/NPG\\rates} \\
\hline

\citep{sun2023provably}
& MPG
& \comparisoncell{exact policy\\evaluation}
& Yes & No & Yes & --
& \comparisoncell{$O(1/\epsilon)$ under\\suboptimality gap} \\
\hline

\citep{introDong2024}
& MPG
& stochastic bandit
& Yes & No & Yes & --
& \comparisoncell{expected NE-regret\\$O(T^{-1/5})$ over $T$ episodes} \\
\hline

\citep{etesami2026fully}
& \comparisoncell{independent-chain\\stochastic game}
& \comparisoncell{bandit / \\ realized payoffs}
& \comparisoncell{Yes} & Yes & Yes & Yes
& \comparisoncell{fixed-comparator regret\\asymptotic last-iterate} \\
\hline

\citep{introJordanKamgarpour2026}
& \comparisoncell{decoupled POMG\\near-potential}
& \comparisoncell{local trajectories;\\model estimation}
& Yes & No & Yes & --
& \comparisoncell{partial observability;\\finite-history approximation} \\
\hline

\citep{introMaheshwari2025}
& MPG
& \comparisoncell{one-stage payoff\\samples}
& Yes & Yes & No & Yes
& \comparisoncell{asymptotic last-iterate\\two-timescale} \\
\hline

\citep{introGuo2026}
& \comparisoncell{Markov\\$\alpha$-potential}
& \comparisoncell{policy-improvement\\oracle}
& Partly & No & Yes & --
& \comparisoncell{approximate-potential\\regret analysis} \\
\hline

\citep{introCui2022}
& \comparisoncell{congestion /\\Markov congestion}
& \comparisoncell{bandit /\\semi-bandit}
& \comparisoncell{No} & No & Yes & --
& \comparisoncell{centralized Markov-\\congestion learning} \\
\hline

\textbf{This work}
& \comparisoncell{Markov \\ $\alpha$-potential}
& \comparisoncell{bandit /  one\\sample online}
& \textbf{Yes} & \textbf{Yes} & \textbf{Yes}
& $\widetilde O(T^{-1/9})$
& \comparisoncell{high-probability rates\\$\widetilde O(T^{-1/5})$ NE-regret} \\
\hline
\end{tabular}%
}
\vspace{-0.3cm}
\end{table}

\vspace{-0.3cm}
\subsection{Contributions}\label{subsec:intro-contributions}
The objective of this paper is to develop a finite-time theory for
fully online, decentralized learning of NE in Markov $\alpha$-potential
games under substantially weaker information requirements than
those of exact policy evaluation or full-gradient access.
The main contributions of this work are as follows. 
\begin{enumerate}
\vspace{-0.2cm}
\item We consider Markov $\alpha$-potential games under bandit feedback 
and introduce a squared-$\ell_1$ proximal advantage update that can be 
executed independently by each player. To this end, we develop a 
sensitivity analysis that explicitly quantifies how unilateral policy 
changes affect discounted occupancies, values, and marginalized 
advantages.

\vspace{-0.2cm}
\item We then propose a fully online, decentralized algorithm that requires 
no coordination among players. At each time step, each player receives 
only a single realized cost sample and updates its policy only at the 
currently visited state. Because different states are updated at random 
times and the state distribution itself drifts as the policies evolve, 
standard episodic arguments no longer apply. We introduce stopping-time local indices, dynamic advantage tracking, 
potential-improvement and NE-gap analyses, as well as coupling
and delayed-window charging arguments to control these interactions.

\vspace{-0.2cm}
\item The proposed algorithm is simple to implement and admits a general 
adaptive stepsize rule. In particular, by employing a duality-gap-based stepsize rule,
we establish high-probability NE-regret and last-iterate NE-gap
bounds with rates of $\widetilde O(T^{-1/5})$ and
$\widetilde O(T^{-1/9})$, respectively. Moreover, our guarantees simultaneously account for potential 
approximation errors, estimation-oracle bias, and transition sensitivity, 
making the algorithm particularly appealing for learning in environments 
with multiple sources of approximation error and uncertainty.
\end{enumerate}

\vspace{-0.2cm}
Overall, this work bridges the major gap between earlier decentralized 
asymptotic results and finite-time oracle-based or episodic analyses 
by providing, to our knowledge, the first fully online, decentralized 
learning algorithm with both finite-time NE-regret and last-iterate 
NE-gap guarantees for the general class of Markov 
$\alpha$-potential games.

\subsection{Organization}
The remainder of the paper is organized as follows. 
Section~\ref{sec:model} introduces the general model, stationary 
NE policies, the NE-gap criterion, and the notions of approximate 
potentiality and transition sensitivity used throughout the paper. 
Section~\ref{sec:preliminaries} develops the necessary preliminaries 
on value functions, Q-functions, marginalized advantages, and 
squared-$\ell_1$ proximal geometry. 
Section~\ref{sec:fully-online-general-occupancy} introduces the local
and global filtrations and the one-sample estimation oracle, and
presents the fully online, decentralized learning algorithm together
with an adaptive duality-gap-based stepsize rule.
Section~\ref{sec:NE-regret} establishes our main results, namely,
high-probability finite-time bounds on both the NE-regret and the
last-iterate NE-gap of the proposed algorithm. Finally, Section~\ref{sec:conclusions} presents concluding remarks, 
with supporting technical lemmas and detailed proofs deferred to 
the appendices.

\smallskip
\noindent
{\bf Notation:} For any positive integer $n$, we write $[n]:=\{1,\ldots,n\}$.
For a finite set $\mathcal A$, we denote its cardinality by $|\mathcal A|$.
Random variables are denoted by uppercase letters and their realizations
by the corresponding lowercase letters. The indicator of an event $E$
is denoted by $\mathbf{1}\{E\}$. For a vector $x=(x_1,\ldots,x_n)$,
we write $x_{-i}$ for the vector obtained by removing its $i$th component. We denote the all-zero and all-one vectors by
$\boldsymbol{0}$ and $\boldsymbol{1}$, respectively.
For a collection of scalars $\{x(s,a)\}_{s,a}$, we use $x(s)$ to denote
the vector indexed by $a$ at state $s$, and $x$ to denote the full
collection indexed by $s$ and $a$. We write $\langle x,y\rangle$
for the Euclidean inner product, $\|x\|_p$ for the standard $\ell_p$ norm,
and $\|\cdot\|_{\mathrm{TV}}$ for the total variation distance.
For any vector $x\in\mathbb R^m$, we denote its span by
$\operatorname{span}(x):=\max_{j\in[m]}x_j-\min_{j\in[m]}x_j$. For any scalar $x$, we write $(x)_+:=\max\{x,0\}$.
Unless otherwise specified, $c>0$ denotes a universal constant whose
value may change from line to line. We also use $\lesssim$ to denote an inequality that holds up to a universal multiplicative constant.

\section{General Model and Problem Formulation}
\label{sec:model}

We consider an infinite horizon discrete-time finite-state discounted stochastic game (a.k.a. Markov game) with $[n]=\{1,\ldots, n\}$ players, where there is a common finite state space and each player $i\in[n]$ has its own finite set of actions $\mathcal{A}_i$. We use $\mathcal{S}$ and $\mathcal{A}=\mathcal{A}_1\times \cdots \times \mathcal{A}_n$ to denote the state space and the joint action set of players, respectively. At any discrete time $t=0,1,2,\ldots$, we use $s^t\in \mathcal{S}$ and $a_i^t\in \mathcal{A}_i$, respectively, to denote the global state and the action of player $i$ at time $t$. We also use $a^t=(a_1^t,\ldots,a_n^t)\in \mathcal{A}$ to denote the joint action profile of all players at time $t$. Moreover, we let $c_i(s^t,a^t)$ be the stage cost incurred by player $i$ at time $t$, where, without loss of generality, we assume that the costs are normalized such that $c_i:\mathcal{S}\times \mathcal{A}\to  [0, 1], \forall i\in [n]$. 

At any time $t$, let $g_i^t(s^t,a^t)$ denote the scalar feedback 
sample received by player $i$, which may depend on the current state 
and all players' actions.\footnote{For instance, under immediate-cost feedback, 
$g_i^t(s^t,a^t):=c_i(s^t,a^t)$.} The information available to player $i$ 
at time $t$ consists of the history of \emph{realized} states, its own 
actions, and its feedback samples, i.e.,
$\mathcal{H}^t_i=\{s^{\ell},a_i^{\ell},
g_i^{\ell}(s^{\ell},a^{\ell}): \ell=0,1,\ldots,t-1\}
\cup\{s^{t}\}$. In particular, player $i$ can neither observe other 
players' actions nor access the structure of its own cost function 
$c_i(\cdot)$. Based on its information set $\mathcal{H}^t_i$, player $i$ 
selects an action $a_i^t$ and receives the feedback sample 
$g_i^t(s^t,a^t)$. The system then transitions from state $s^t$ to 
state $s^{t+1}$ with probability $P(s^{t+1}\mid s^t,a^t)$. 
We refer to $P$ as the (primitive) transition probability kernel 
of the game.

A general policy for player $i$ is a sequence of probability measures $\pi_i=\{\pi^t_i, t=0,1,2,\ldots\}$ over $\mathcal{A}_i$ that at each time $t$ selects an action $a_i\in \mathcal{A}_i$ based on past observations $\mathcal{H}^t_i$ with probability $\pi^t_i(a_i\mid \mathcal{H}_i^t)$. Use of general policies is often computationally expensive, and in practical applications, players are interested in easily implementable policies. In that regard, the class of \emph{stationary} policies constitutes the most well-known class of simple policies, as defined next.

\begin{definition}
A policy $\pi_i:\mathcal S\rightarrow \Delta(\mathcal A_i)$ for player $i$ is called \emph{stationary} if the probability of choosing action $a_i$ at time $t$, denoted by $\pi_i^t(a_i\mid \mathcal{H}_i^t)$, depends only on the current state $s^t=s$ and is independent of $t$. For a stationary policy, we use $\pi_i(a_i\mid s)$ to denote this probability. 
\end{definition}

For a stationary policy profile $\pi=(\pi_i,\pi_{-i})$ and initial state distribution $\mu\in \Delta(\mathcal{S})$, the infinite-horizon discounted value function for player $i$ is given by
\begin{align*}
V_i^\pi(\mu)
:=\mathbb E_\pi\bigg[
\sum_{t=0}^{\infty}\gamma^t c_i(S^t,A^t)
\,\bigg|\,
S^0\sim \mu
\bigg],
\end{align*}
where $\gamma\in (0, 1)$ is the discount factor, and the expectation is with respect to the randomness of the state transitions and the policy profile $\pi$. Finally, a discounted Markov game is defined by the tuple $$\mathcal G
=
\big([n], \mathcal S, P, \{\mathcal A_i\}_{i=1}^n, \{c_i\}_{i=1}^{n}, \gamma, \mu \big).$$ 

\begin{definition}
Given an initial state distribution $\mu$ and $\epsilon\geq 0$,
a stationary policy profile $\pi^*$ is an
\emph{$\epsilon$-Nash equilibrium} ($\epsilon$-NE) if for every player $i$ and every stationary policy $\pi_i$, we have
\[
V_i^{\pi^*}(\mu)
\leq V_i^{(\pi_i,\pi_{-i}^*)}(\mu)+\epsilon.
\]
When $\epsilon=0$, we call $\pi^*$ a
\emph{stationary Nash equilibrium} (NE).
\end{definition}

It is known that every finite discounted Markov game admits a stationary NE \citep{fink1964equilibrium}, and our  objective in this work is to develop an independent online learning algorithm that can compute an $\epsilon$-NE with provable convergence-rate guarantees. However, computing an approximate stationary NE in general discounted Markov games is PPAD-hard \citep{daskalakis2023complexity}. Thus, to devise a scalable independent learning algorithm for computing a stationary NE, one must impose additional assumptions. To describe the assumptions, we first introduce the following definitions.

\begin{definition}\label{def:transition-sensitivity}
The (unilateral) transition sensitivity of the Markov game is defined as $$\delta_P
:=\max_{i,\,s,\,a_i,a_i',\,a_{-i}}
\left\|
P(\cdot\mid s,a_i,a_{-i})
-
P(\cdot\mid s,a_i',a_{-i})
\right\|_{\mathrm{TV}}.$$
\end{definition}

Since the total variation distance between
any two probability distributions is at most one, we always have
$\delta_P\in[0,1]$. The parameter $\delta_P$ quantifies the maximum influence that a unilateral
change in one player's action can have on the distribution of the next
state. Thus,
smaller values of $\delta_P$ correspond to games in which the state dynamics
are less sensitive to individual players' actions.

For a policy profile $\pi=(\pi_1,\ldots,\pi_n)$, we define the state transition kernel induced by $\pi$ as
\[
\bar{P}^\pi(s' \mid s)
:=\mathbb E_{A\sim\pi(s)}\left[
P(s'\mid s,A)
\right]=\sum_{a\in \mathcal{A}}P(s'\mid s,a)\prod_{j=1}^n \pi_j(a_j\mid s),
\]
where by abuse of notation, $\pi(a\mid s)=\prod_{j=1}^n \pi_j(a_j\mid s)$. Similarly, for every player $i\in[n]$, state $s\in\mathcal S$, and stationary
opponents' policy $\pi_{-i}$, we define the marginalized transition kernel as
\[
\bar P_i^{\pi_{-i}}(s'\mid s,a_i)
:=\mathbb E_{A_{-i}\sim\pi_{-i}(s)}
\bigl[P(s'\mid s,a_i,A_{-i})\bigr]=\sum_{a_{-i}\in \mathcal{A}_{-i}}P(s'\mid s,a)\prod_{j\neq i} \pi_j(a_j\mid s).
\]


\begin{definition}\label{def:discounted-state-occupancy}
For any stationary policy profile $\pi$ and initial distribution
$\mu\in\Delta(\mathcal S)$, let $\mathbb P_\pi$ denote the probability law
induced by $\pi$ and the transition kernel $P$.
For any $s\in\mathcal S$, the discounted state occupancy measure
induced by $\pi$ from $\mu$ is defined by
\begin{align*}
d_\mu^\pi(s)
&:=(1-\gamma)\sum_{t=0}^\infty
\gamma^t\mathbb P_\pi\!\left(S^t=s\mid S^0\sim\mu\right).
\end{align*}
\end{definition}
Note that, by separating the $t=0$ term in the above
definition, shifting the summation index, and using the
Markov property, we obtain:
\begin{align}\label{eq:occupancy-identity}
d_\mu^\pi(s)
=(1-\gamma)\mu(s)
+\gamma\sum_{s'\in\mathcal S}d_\mu^\pi(s')\bar P^\pi(s\mid s')\ \ \forall s\in \mathcal{S} \ \  \Longrightarrow \ \  d_\mu^\pi
=(1-\gamma)\mu+\gamma d_\mu^\pi\bar P^\pi.
\end{align}

Next, we consider the following definition of Markov $\alpha$-potential game from \citep{introGuo2026}. 

\begin{definition}
\label{def:alpha-markov-potential-game-uniform}
Given $\alpha\ge 0$, a game is called a \emph{Markov $\alpha$-potential game}
if there exists a potential function $\Psi$ on stationary policy profiles
and initial distributions such that, for every player $i\in[n]$, every
pair of stationary policy profiles $\pi=(\pi_i,\pi_{-i})$ and
$\pi'=(\pi_i',\pi_{-i})$ that differ only in player $i$'s policy,
and every initial distribution $\mu\in\Delta(\mathcal S)$,
$$\big|
\bigl(V_i^{\pi'}(\mu)-V_i^\pi(\mu)\bigr)
-
\bigl(\Psi^{\pi'}(\mu)-\Psi^\pi(\mu)\bigr)
\big|\le\alpha.$$
If, in addition, the potential $\Psi$ admits a representation
as the discounted value of a stage function, i.e.,
$\Psi^\pi(\mu)=
\mathbb E_\pi\big[
\sum_{t=0}^\infty\gamma^t\Phi(S^t,A^t)
\,\big|\,S^0\sim\mu
\big]$, we call the game a \emph{local Markov $\alpha$-potential game}.  
\end{definition}

Under bandit feedback, such as immediate realized-cost feedback,
players receive no cost observations at unvisited states.
Consequently, two games that differ only in their costs at an
unvisited state are observationally indistinguishable until that
state is reached. Thus, when such states affect the Nash gap,
a quantitative measure of state visitation is essential for
uniform finite-time learning guarantees. Accordingly, in addition
to the Markov $\alpha$-potential property, we impose the following
assumption to establish meaningful finite-time regret bounds.

\begin{assumption}\label{ass:alpha-potential-ergodicity}
There exists $\alpha \ge 0$ such that $\mathcal{G}$ is a Markov $\alpha$-potential game. Moreover, there exists $H_{\mathrm{hit}}\geq1$ such that, almost surely,
for every $t\geq0$ and $s\in\mathcal S$, at least one policy profile
$\pi$ generated during the discrete window $[t,t+\lfloor2H_{\mathrm{hit}}\rfloor)$
induces a Markov chain with transition kernel $\bar P^\pi$ whose
expected hitting time from $S^t$ to $s$ is at most $H_{\mathrm{hit}}$.
\end{assumption}

It is worth noting that our visitation assumption is substantially
weaker than the uniform bound on the maximal expected hitting time
over \emph{all} stationary policy profiles commonly imposed in the literature,
as it requires the bound only from the current state and allows a
different policy profile within the window for each target state. In particular, the induced kernels
$\bar P^\pi$ need not be aperiodic.
While each such kernel defines a time-homogeneous Markov chain,
the actual state process evolves under history-dependent kernels
$\bar P^{\pi^t}$ and, in general, need not be time-homogeneous
or Markov in the state. Thus, Assumption \ref{ass:alpha-potential-ergodicity} does not
directly bound the intervisit times of the online process.

Finally, to evaluate the convergence of our
proposed algorithm to an $\epsilon$-NE, we use the following maximum
unilateral Nash gap, which measures the largest gain from a unilateral
deviation~\citep{sun2023provably,zhang2022global}.

\begin{definition}
Given a stationary policy profile $\pi=(\pi_i,\pi_{-i})$, the NE gap function is given by:
\[
\operatorname{Gap}(\pi):=
\max_i \sup_{\pi_i'\in \Pi_i}
\left[
V_i^{(\pi_i,\pi_{-i})}(\mu)-V_i^{(\pi_i',\pi_{-i})}(\mu)
\right],\]
where the supremum is over the compact set of stationary policies $\Pi_i$ for player $i$.
\end{definition}

From this definition, it is easy to see that if $\operatorname{Gap}(\pi) \le \epsilon$, then $\pi$ must be an $\epsilon$-NE.

\section{Preliminaries}\label{sec:preliminaries}

In this section, we provide some definitions and preliminary results.

\vspace{-0.3cm}
\subsection{Value Function, Q-Function, and Advantage Function}

Fix the stationary policies $\pi_{-i}$ of all players other than player $i$.
Then player $i$ faces a single-agent discounted Markov decision process (MDP) with
state space $\mathcal S$, action space $\mathcal{A}_i$, discount factor
$\gamma\in(0,1)$, \emph{marginalized stage cost} $$\bar{c}^{\pi_{-i}}_i(s,a_i)
:=
\mathbb E_{A_{-i}\sim \pi_{-i}(s)}
\big[c_i(s,a_i,A_{-i})\big]\qquad \forall s\in \mathcal{S}, a_i\in \mathcal{A}_i,$$ and \emph{marginalized transition kernel} $\bar{P}_i^{\pi_{-i}}(s'\mid s,a_i)$. Then, the value function of player $i$ satisfies the recursive
\emph{Bellman equation}, given by
\begin{align}\label{eq:bellman}
V_i^\pi(s)
&=
\sum_{a_i\in\mathcal{A}_i}\pi_i(a_i\mid s)
\bigg[
\bar{c}_i^{\pi_{-i}}(s,a_i)
+
\gamma\sum_{s'\in\mathcal S}
\bar{P}_i^{\pi_{-i}}(s'\mid s,a_i)V_i^\pi(s')
\bigg]\cr
&=
\bar{c}_i^\pi(s)
+\gamma\sum_{s'\in\mathcal S}
\bar{P}^\pi(s'\mid s)V_i^\pi(s'),
\qquad \forall s\in\mathcal S,
\end{align}
where $\bar{c}_i^\pi(s):=
\mathbb{E}_{A\sim\pi(s)}[c_i(s,A)]$
is the expected stage cost under $\pi$ at state $s$. In particular, letting $V_i^\pi=(V_i^\pi(s))_{s\in \mathcal{S}}$, the Bellman equation \eqref{eq:bellman} can also be written in a compact vector form as 
\begin{align}\label{eq:belman-compact-vector}
V_i^\pi=\bar c_i^\pi+\gamma\bar P^\pi V_i^\pi.  
\end{align}
Moreover, one can define the Q-function and the advantage function for player $i$ as
\begin{align*}
Q_i^\pi(s,a)&:=c_i(s,a)+\gamma\sum_{s'\in\mathcal S}P(s'\mid s,a)V_i^\pi(s'),\cr 
A_i^\pi(s,a)&:=Q_i^\pi(s,a)-V_i^\pi(s).
\end{align*}
In $Q_i^\pi(s,a)$, the first joint action is set to $a$ at state $s$, and the players follow $\pi$ from time $1$ onward. Accordingly, for fixed policies of other players, $\pi_{-i}$, one can define the \emph{marginalized Q-function} and the \emph{marginalized advantage function} for a unilateral choice of player $i$'s action $a_i$ as
\begin{align*}
\!\!\!\!\!\!\bar{Q}_i^\pi(s,a_i)
&\!:=\!
\mathbb E_{A_{-i}\sim\pi_{-i}(s)}
\left[
Q_i^{\pi}(s,a_i,A_{-i})
\right]
=
\bar{c}^{\pi_{-i}}_i(s,a_i)
\!+\!
\gamma \!\sum_{s'\in\mathcal S}
\bar{P}^{\pi_{-i}}_i(s'\mid s,a_i)V_i^\pi(s'),
\cr
\!\!\!\!\!\!\bar{A}_i^\pi(s,a_i)&\!:=\!
\mathbb E_{A_{-i}\sim\pi_{-i}(s)}
\left[
A_i^{\pi}(s,a_i,A_{-i})
\right]=
\bar{c}^{\pi_{-i}}_i(s,a_i)
\!+\!
\gamma \!\sum_{s'\in\mathcal S}
\bar{P}^{\pi_{-i}}_i(s'\mid s,a_i)V_i^\pi(s')
\!-\!
V_i^\pi(s).
\end{align*}
Specifically, for fixed policies of other players $\pi_{-i}$, the marginalized advantage function measures how much better ($\bar{A}_i^\pi(s,a_i)\leq 0$) or worse ($\bar{A}_i^\pi(s,a_i)>0$) it is for player $i$ to choose action $a_i$ right now, compared to following its current policy $\pi_i$ at state $s$. In fact, the marginalized advantage function is one of the key components of our algorithmic design, as it quantifies the marginal improvement in the expected total cost obtained by selecting a particular action at a given state relative to following the current policy.

\begin{remark}
The key difference between the full \(Q\)-function (or advantage function) and its marginalized counterpart is that, in the latter, the policies of the other players, \(\pi_{-i}\), are held fixed, and the randomness induced by their actions is treated as part of the Markov environment. Consequently, by averaging over the actions generated by the other players' policies, the marginalized quantities characterize the effective single-agent MDP faced by player \(i\).
\end{remark}

\subsection{Bellman Optimality, Performance Difference, and Best-Response Characterization}

As a first step toward developing a decentralized policy-update
algorithm for computing an $\epsilon$-NE, we consider the
best-response problem faced by each player. In particular, given
a fixed policy profile $\pi_{-i}$ of the other players, player $i$
should be able to compute, or approximately compute, an optimal
policy for its marginalized MDP. Since $\pi_i$ is the only decision
variable once $\pi_{-i}$ is fixed, the (best-response)
\emph{optimal value function} of player $i$ is defined by
$V_i^*(s):=\inf_{\pi_i}V_i^{(\pi_i,\pi_{-i})}(s)$, which, by
the principle of optimality, satisfies the \emph{Bellman
optimality equation}
\begin{equation}
V_i^*(s)
=
\min_{a_i\in\mathcal A_i}
\bigg\{
\bar c_i^{\pi_{-i}}(s,a_i)
+
\gamma\sum_{s'\in\mathcal S}
\bar P_i^{\pi_{-i}}(s'\mid s,a_i)V_i^*(s')
\bigg\}.
\end{equation}
Therefore, if we let $\mathcal T_i^{\pi_{-i}}$ denote the Bellman
optimality operator of player $i$'s marginalized MDP, defined
for any vector $V_i\in\mathbb R^{|\mathcal S|}$ by
\begin{align}\label{eq:belman-operator}
(\mathcal T_i^{\pi_{-i}}V_i)(s)
:=\min_{a_i\in\mathcal A_i}\bigg\{
\bar c_i^{\pi_{-i}}(s,a_i)
+\gamma\sum_{s'\in\mathcal S}
\bar P_i^{\pi_{-i}}(s'\mid s,a_i)V_i(s')
\bigg\},
\end{align}
then the optimal value function $V_i^*$ is a fixed point of
the Bellman optimality operator, i.e.,
$\mathcal T_i^{\pi_{-i}}V_i^*-V_i^*=0$. In particular, the Bellman optimality operator is a
$\gamma$-contraction with respect to the sup-norm and
hence admits a unique fixed point \citep{puterman1994markov}. Thus, starting from any value vector $V_i$, repeated application
of this operator to $V_i$ converges to its unique fixed point,
namely, the optimal value function $V^*_i$. In other words, for fixed
policies $\pi_{-i}$ of the other players, each application of
the Bellman optimality operator brings the value vector closer
to the optimal value function, from which a best-response
policy can be obtained.

Besides the Bellman optimality operator, another useful tool
for analyzing progress toward best-response optimality is the
performance difference analysis of the value functions induced
by two different policies. To this end, the following lemma
is a straightforward adaptation of the performance difference
lemma for single-agent MDPs~\cite[Lemma~2]{agarwal2021theory}
to the marginalized MDP faced by player $i$. It provides a key
tool for expressing the difference between the value functions
induced by two policies of player $i$ in terms of the
corresponding marginalized advantage function, while holding
the policies of all other players fixed.

\begin{lemma}[Performance Difference \citep{agarwal2021theory}]
\label{lemm:performance-difference}
Fix the stationary policies of all players except player $i$,
namely $\pi_{-i}$, and let $\mu$ be any initial state
distribution. Then, for any two stationary policies $\pi_i$
and $\pi_i'$ of player $i$, we have
\begin{align*}
V_i^{(\pi_i,\pi_{-i})}(\mu)
-V_i^{(\pi_i',\pi_{-i})}(\mu)
=\frac{1}{1-\gamma}\sum_{s\in\mathcal S}
d_\mu^{(\pi_i',\pi_{-i})}(s)
\left\langle
\pi_i(s)-\pi_i'(s),
\bar A_i^{(\pi_i,\pi_{-i})}(s)
\right\rangle,
\end{align*}
where $\bar A_i^{(\pi_i,\pi_{-i})}$ denotes player $i$'s
marginalized advantage function under the policy profile
$(\pi_i,\pi_{-i})$.
\end{lemma}

Finally, the following lemma provides a primal--dual
interpretation of the Bellman optimality operator and
characterizes player $i$'s best-response optimality in terms
of a vanishing primal--dual gap, or equivalently, the
complementary slackness condition for the marginalized
advantage function. This characterization provides the key
motivation for the choice of the adaptive stepsize rule in
our main algorithm. A short proof of this lemma is given in
Appendix~\ref{app:3}.

\begin{lemma}\label{lemm:best}
Fix the policies $\pi_{-i}$ of all other players and let
$\mathcal T_i^{\pi_{-i}}$ be the Bellman operator \eqref{eq:belman-operator}.
\begin{itemize}
\item[(i)] For any $V_i\in\mathbb R^{|\mathcal S|}$, $s\in\mathcal S$,
and $a_i\in\mathcal A_i$, define
\begin{align*}
r_i(s,a_i):=
\bar c_i^{\pi_{-i}}(s,a_i)
+\gamma\sum_{s'\in\mathcal S}
\bar P_i^{\pi_{-i}}(s'\mid s,a_i)V_i(s')
-V_i(s).
\end{align*}
Then, one application of the Bellman optimality operator
amounts to solving the following:
\begin{align*}
(\mathcal T_i^{\pi_{-i}}V_i)(s)-V_i(s)
&=\min_{p\in\Delta(\mathcal A_i)}\langle p,r_i(s)\rangle=\max_{q\in\mathbb R}
\big\{q:q\le r_i(s,a_i),\ \forall a_i\in\mathcal A_i\big\}.
\end{align*}
Consequently, the suboptimality of a given primal feasible
policy vector $p=\pi_i(s)$ relative to the common optimal
value of the two LPs,
$\min_{a_i\in\mathcal A_i}\!r_i(s,a_i)$, is given by the
duality gap
\begin{align}\label{eq:primal-dual-gap}
G\big(\pi_i(s),r_i(s)\big):=\langle\pi_i(s),r_i(s)\rangle
-\min_{a_i\in\mathcal A_i}r_i(s,a_i)=\max_{p\in \Delta_i}\langle\pi_i(s)-p,r_i(s)\rangle.
\end{align}
\item[(ii)] For $V_i=V_i^\pi$, we have
$r_i(s)=\bar A_i^\pi(s)$ for all $s\in\mathcal S$.
In particular, $\pi_i$ is a best response to $\pi_{-i}$
from every initial state if and only if the duality gap
in \eqref{eq:primal-dual-gap} vanishes at every state,
or equivalently, if and only if
$\bar A_i^\pi(s)\ge\boldsymbol{0}$ and
$\langle\pi_i(s),\bar A_i^\pi(s)\rangle=0$
for all $s\in\mathcal S$.
\end{itemize}
\end{lemma}

Lemma~\ref{lemm:best} suggests a natural approach to learning
a best response by progressively reducing the primal--dual gap
in \eqref{eq:primal-dual-gap} at every state. In particular,
when exact marginalized advantages are available, driving this
duality gap to zero amounts to satisfying Bellman's optimality condition
for the marginalized MDP. Under bandit feedback, however, players
must rely on estimates $r_i(s)$ of their marginalized advantages $\bar{A}_i^{\pi}(s)$, which
need not satisfy the centering property, i.e., $\langle\pi_i(s),r_i(s)\rangle\neq 0$. This motivates retaining
both terms in \eqref{eq:primal-dual-gap} when assessing the
suboptimality of the current policy. We use this lemma to inform our stepsize update rule in the learning algorithm.

\subsection{Squared-$\ell_1$ Proximal Updates}

Fix the stationary policies $\pi_{-i}$ of all players other than player $i$. 
Then player $i$ faces a marginalized MDP whose transition kernel and one-stage 
cost are induced by $\pi_{-i}$, as defined above. Standard policy-gradient 
methods, such as natural policy gradient (NPG) \citep{agarwal2021theory}, 
can therefore be applied to this marginalized MDP, as in our prior work 
\citep{etesami2026high}. However, to improve our bounds, we instead 
consider a squared-$\ell_1$ proximal policy update over a truncated simplex. 
This variant retains the simplicity and decentralized nature of the policy update while ensuring a uniform lower bound on all action probabilities and providing better control over policy movements. More precisely, for each player $i$ and exploration parameter 
$\zeta\in(0,1)$, define the \emph{truncated simplex}
\[
\Delta_{i,\zeta}
:=
\left\{
p\in\Delta(\mathcal A_i):
p(a_i)\ge
\frac{\zeta}{|\mathcal A_i|},
\quad
\forall a_i\in\mathcal A_i
\right\}.
\]
At iteration $t$, assume player $i$  has a score vector $r_i(s)\in \mathbb{R}^{|\mathcal{A}_i|}$ (e.g., $r_i(s)=\bar{A}_i^{\pi^t}(s)$), and denote its current policy by $\pi_i^t$. Then, player $i$ updates its policy to $\pi_i^{t+1}$ according to the update rule
\begin{align}\label{eq:kl-projected-npg-update}
\pi_i^{t+1}(s)
&\in
\argmin_{p\in\Delta_{i,\zeta}}
\bigg\{
\frac{\eta}{1-\gamma}
\left\langle
p,
r_i(s)
\right\rangle+\frac12\|p-\pi_i^t(s)\|_1^2
\bigg\},
\end{align}
where the squared-$\ell_1$ term is a convex proximal penalty and 
$\eta$ is a stepsize. Our main 
algorithm (Algorithm~\ref{alg:fully-online-general-occupancy}) employs 
this squared-$\ell_1$ geometry, whose key properties are established 
in Lemma~\ref{lem:kl-projected-local-geometry}.

\section{Fully Online Decentralized Learning with Bandit Feedback}
\label{sec:fully-online-general-occupancy}

We now present a fully online decentralized learning algorithm for
Markov $\alpha$-potential games that operates along a single trajectory
without episodes and updates policies only at the visited states.  

\vspace{-0.3cm}
\subsection{Global Time and Local Indices}\label{sec:online-notations}

Throughout, we reserve $t$ for global time and $k$
for the local visit index. For every $s\in\mathcal S$, we use
\begin{align*}
N_t(s):=\sum_{\tau=0}^{t-1}\mathbf 1\{S^\tau=s\}
\end{align*}
to denote the number of visits to $s$ \emph{before} global time $t$. Let $\tau_k(s)$
denote the global time of the $(k+1)$st visit to $s$, so that
$N_{\tau_k(s)}(s)=k$ and $S^{\tau_k(s)}=s$. In particular, at the state $S^t$ visited at global time $t$, we have $t=\tau_{N_t(S^t)}(S^t)$. At global time $t$, the current policy profile $\pi^t$ is defined
statewise by $\pi^t=(\pi_i^t(s)\ \forall i,s)$. In our fully online algorithm, since players'
policies at state $s$ are updated only when $s$ is visited, exactly
$N_t(s)$ local updates have occurred at $s$ before global time $t$.
Consequently, the policy stored at state $s$ at the beginning of
any global time $t$ is the locally indexed policy
$\pi_i^{N_t(s)}(s)$, and therefore we write
$$
\pi_i^t(s)
:=
\pi_i^{N_t(s)}(s),
\qquad i\in[n],\ s\in\mathcal S.
$$
In other words, if $N_t(s)=k$, then
$\pi_i^t(s)=\pi_i^k(s)$. Moreover, for notational simplicity, for global-policy quantities evaluated
at the $(k+1)$st visit to state $s$, we use the shorthands
$$
d_\mu^k(s)
:=
d_\mu^{\pi^{\tau_k(s)}}(s),
\qquad
\bar A_i^k(s)
:=
\bar A_i^{\pi^{\tau_k(s)}}(s).
$$
Thus, $d_\mu^k(s)$ and $\bar A_i^k(s)$ denote, respectively, the
occupancy of state $s$ and player $i$'s marginalized advantage at
state $s$, both evaluated under the global policy profile at the $(k+1)$st
visit to $s$.

\vspace{-0.15cm}
\subsection{Global and Stopped Filtrations} Let $\{\mathcal F_t\}_{t\ge0}$ denote the global filtration, where
$\mathcal F_t$ contains the complete history up to the beginning of time
$t$, including the current state $S^t$, but before the actions $A^t$ and
the oracle randomness at time $t$ are generated. Throughout, we write
$\mathbb E_t[\cdot]:=\mathbb E[\cdot\mid\mathcal F_t]$. Thus, conditioning on $\mathcal F_t$ fixes $S^t$, the visit counts $N_t(\cdot)$, the stored
policy profile $\pi^t$, and all recursive estimates constructed before time
$t$, whereas $A^t$ and the new raw oracle samples $g^t$ remain
random.

Since our proposed algorithm is also indexed by the local visit count $k$
at each state $s$, we will frequently condition on the global history
available at the corresponding visit time $\tau_k(s)$. For this purpose,
note that $\tau_k(s)$ is an $\{\mathcal F_t\}$-stopping time, since
$\{\tau_k(s)\le t\}\in\mathcal F_t$. We therefore use the corresponding
stopped sigma-field $\mathcal F_{\tau_k(s)}$ and write $
\mathbb E_{\tau_k(s)}[\cdot]
:=
\mathbb E[\cdot\mid\mathcal F_{\tau_k(s)}].$\footnote{For a stopping time $\tau$,
$\mathcal F_\tau:=\{E:E\cap\{\tau\le t\}\in\mathcal F_t
\text{ for every }t\}$.}
Thus, $\mathcal F_{\tau_k(s)}$ represents the global history available at
the beginning of the $(k+1)$st visit to state $s$, before the fresh actions
and oracle randomness at that visit are generated, and
$\mathcal F_{\tau_k(s)}\subseteq\mathcal F_{\tau_{k+1}(s)}$. In particular, if $t=\tau_k(s)$, then $S^t=s$, $N_t(s)=k$, and
$\pi_i^k(s)=\pi_i^t(s)$ are measurable with respect to the stopped history $\mathcal F_{\tau_k(s)}$, while $A^t$, $g^t$, and
the resulting one-sample estimators are not. We use $\mathbb E_t, \mathbb P_t$ when working in global time $t$ and $\mathbb E_{\tau_k(s)}, \mathbb P_{\tau_k(s)}$ when working with
the local visit index $k$.

\vspace{-0.15cm}
\subsection{Online One-Sample Estimation Oracle}

At time $t=\tau_k(s)$, player $i$ observes state $S^t=s$ and draws
$A_i^t\sim\pi_i^k(s)=\pi_i^t(s)$ independently of the others and receives a scalar raw sample $g_i^t(s,A^t)$. For instance, the raw sample $g_i^t(s,A^t)$ may represent a realization of player $i$'s cost at time $t$ or another form of feedback, depending on the application. Here, the conditional law of the raw sample $g_i^t$ is allowed to vary with time and depend on the entire history available up to time $t$, including the current global policy profile $\pi^t$, with its fresh randomness generated after conditioning on $\mathcal F_t$. Thus, this formulation allows for a general adaptive and policy-dependent oracle. It then forms the corresponding one-sample estimator
\begin{align}\label{eq:estimator-formula}
\widehat A_i^k(s,a_i)
:=
g_i^t(s,A^t)
\bigg(
\frac{\mathbf 1\{A_i^t=a_i\}}
{\pi_i^k(a_i\mid s)}-1
\bigg), \qquad a_i\in\mathcal{A}_i,
\end{align}
which is importance-weighted and centered with respect to the
current policy:
$\langle \widehat A_i^k(s),\!\pi_i^k(s)\rangle=0.$

\vspace{-0.2cm}
\begin{assumption}
\label{ass:online-one-sample-oracle}
At every global time $t=\tau_k(s)$, the one-sample advantage estimator satisfies
\begin{equation*}
\left\|
\mathbb E_{\tau_k(s)}[\widehat A_i^k(s)]
-
\bar A_i^k(s)
\right\|_\infty
\le
L_{\widehat{A}},
\end{equation*}
for some deterministic $L_{\widehat{A}}$. Moreover, the raw sample satisfies $|g_i^t(s,A)|\leq 1$ a.s. for every $i,t,s,A$.
\end{assumption}
\vspace{-0.2cm}

Assumption~\ref{ass:online-one-sample-oracle} accommodates a large class of 
feedback models, including immediate-cost feedback. In this case, 
the raw sample is $g_i^t(s,A^t):=c_i(s,A^t)$, and the conditional mean 
of the estimator equals the marginalized stage cost centered under 
$\pi_i^t(s)$. By the Bellman equation, its difference from the 
marginalized advantage is the negative of the centered continuation 
term, whose absolute value is bounded by 
$\gamma\delta_P/(1-\gamma)$ due to transition sensitivity. Thus, 
immediate-cost feedback satisfies 
Assumption~\ref{ass:online-one-sample-oracle} with 
$L_{\widehat A}=\gamma\delta_P/(1-\gamma)$, using only a single 
realized cost sample at each visit. More generally, the raw sample 
may be an adaptive or policy-dependent scalar supplied by a feedback 
oracle, including rollout- or value-based estimators, provided that 
it satisfies the boundedness and conditional bias requirements of 
Assumption~\ref{ass:online-one-sample-oracle}.

\vspace{-0.3cm}
\subsection{A Fully Online Decentralized Learning Algorithm}\label{sec:proof-sketch-result}

We are now ready to describe our fully online algorithm.
At each time $t$, after observing $S^t=s$, each player $i$
sets $k=N_t(s)$, so that $t=\tau_k(s)$, and uses
$\pi_i^t(s)=\pi_i^k(s)$ to sample its
action and construct an importance-weighted one-sample estimate $\widehat A_i^k(s)$. These estimates are recursively averaged with weight
$\omega$ to form the surrogate advantages $r_i^k(s)$. Using $r_i^k(s)$ and the current policy
$\pi_i^k(s)$, each player then performs a squared-$\ell_1$ proximal update with adaptive stepsize $\eta^k_i(s)$ over
the truncated simplex $\Delta_{i,\zeta}$ to obtain
$\pi_i^{k+1}(s)$, leaving all other state
components unchanged. More precisely, the policy update for player $i$ can be written as
\begin{align*}
\pi_i^{k+1}(s)\in
\argmin_{p\in\Delta_{i,\zeta}}
\left\{\frac{\eta_i^k(s)}{1-\gamma}
\langle p,r_i^k(s)\rangle+
\frac{1}{2}
\|p-\pi_i^k(s)\|_1^2
\right\},
\end{align*}
where the squared-$\ell_1$ proximal term controls policy movement,
while the truncated simplex maintains a uniform positive lower
bound on action probabilities, thereby controlling the importance
weights used in establishing the high-probability performance
guarantees. Moreover, the adaptive stepsize $\eta_i^k(s)$ provides
flexibility in the design of policy updates. As we will see later, a duality-gap-based stepsize rule with different parameter choices yields both time-averaged and last-iterate NE-gap guarantees.

\begin{algorithm}[h!]
\normalsize
\hrule
\smallskip
\caption{Fully Online Decentralized Learning for Player $i$}
\label{alg:fully-online-general-occupancy}
\smallskip
\hrule
\smallskip
\begin{algorithmic}[1]
\Require Uniform initial policy $\pi_i^0(s)=\boldsymbol{1}/|\mathcal A_i|$
for every $s\in\mathcal S$; truncation parameter $\zeta\in(0,1)$; aggregation parameter $\omega\in(0,\frac12)$; base stepsize $\eta>0$.
\hspace{\algorithmicindent}
\State Initialize $r_i^{-1}(s)=\boldsymbol{0}$ and $N_0(s)=0$ for all $s$.

\For{$t=0,1,2,\ldots$,}
    \State Observe $S^t=s$ and set $k=N_t(s)$, so that
    $t=\tau_k(s)$ and $\pi_i^t(s)=\pi_i^k(s)$.
    \State Independently play
    $A_i^t\sim\pi_i^k(s)$ and receive the raw sample
    $g_i^t(s,A^t)$.
    \State Form the estimator $\displaystyle
    \widehat A_i^k(s,a_i):=
    g_i^t(s,A^t)
    \Big(
    \frac{\mathbf 1\{A_i^t=a_i\}}
    {\pi_i^k(a_i\mid s)}-1
    \Big),\ a_i\in\mathcal A_i.$
    \State Update the surrogate advantage vector $\displaystyle r_i^k(s)=
    (1-\omega)r_i^{k-1}(s)+\omega\widehat A_i^k(s)$.
    \State Compute the stepsize $\eta_i^k(s)$ according to a prespecified rule \eqref{eq:adaptive-stepsize}, and update the policy
    \Statex \hspace{\algorithmicindent}$\displaystyle
    \pi_i^{k+1}(s)\in
    \argmin_{p\in\Delta_{i,\zeta}}
    \Big\{
    \frac{\eta_i^k(s)}{1-\gamma}\langle p,r_i^k(s)\rangle+
    \frac12\big\|p-\pi_i^k(s)\big\|_1^2
    \Big\}.$
    \State Set $\pi_i^{t+1}(s)=\pi_i^{k+1}(s)$
    and $\pi_i^{t+1}(s')=\pi_i^t(s')$ for $s'\neq s$.
    \State Set $N_{t+1}(s)=N_t(s)+1$, with all other counters unchanged. Sample $S^{t+1}\sim P(\cdot\mid S^t,A^t)$.
\EndFor
\end{algorithmic}
\hrule
\vspace{-0.3cm}
\end{algorithm}

\begin{figure}[hbtp!]
\centering
\includegraphics[width=0.97\textwidth]{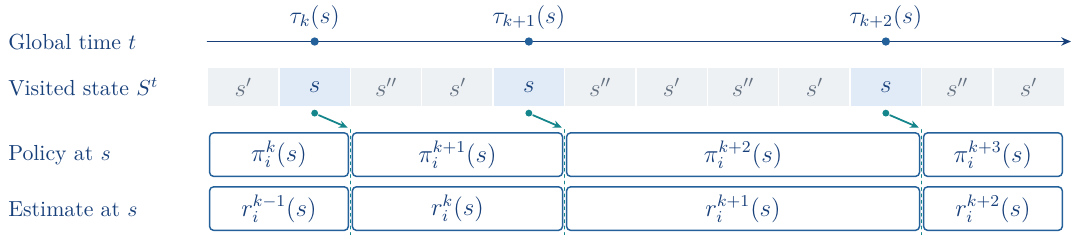}
\caption{Global time versus local visits to state $s$. At each visit to a state, a new 
sample updates the local estimate and the local policy at that state. Between visits to $s$, these quantities remain 
fixed, even as their counterparts at other states may change.}
\label{fig:local-visit-structure}
\end{figure}

The overall procedure is summarized in
Algorithm~\ref{alg:fully-online-general-occupancy}, which can
be implemented by each player in a decentralized
fashion without requiring coordination or information sharing
among the players. Importantly, the policies and estimates at
each state are updated only when that state is visited. Thus,
during the intervisit interval $\tau_k(s)<t<\tau_{k+1}(s)$,
both the stored estimate $r_i^k(s)$ and the policy component
$\pi_i^{k+1}(s)$ remain unchanged, while updates at other
visited states may continue to alter the global policy profile
$\pi^t$. We note that, although both $r_i^k(s)$ and $\pi_i^{k+1}(\cdot\mid s)$ 
remain unchanged between consecutive visits to $s$, policy updates 
at other states $x\neq s$ during the intervisit interval may influence 
the next estimator update $r_i^k(s)\rightarrow r_i^{k+1}(s)$ through 
the new oracle sample, which may depend on the history up to the 
current visit. Thus, although estimates at state $s$ are updated 
only at the local visit times $\tau_k(s),\tau_{k+1}(s),\ldots$, 
each update may depend on the evolution of the global policy 
profile. These global policy changes also affect the nonstationary 
state-transition law and, consequently, the intervisit time 
$\tau_{k+1}(s)-\tau_k(s)$. Hence, each state admits its own local 
update sequence, while the global state process and policy profile 
evolve in real time, without requiring episodes or multiple samples 
per update. This local update structure is illustrated in 
Figure~\ref{fig:local-visit-structure}.

\vspace{-0.5cm}
\subsection{A Duality-Gap-Based Stepsize Rule}

One of the main advantages of
Algorithm~\ref{alg:fully-online-general-occupancy} is its flexibility
in choosing the stepsize $\eta_i^k(s)$, allowing for a wide range of
adaptive rules tailored to the problem structure. For instance, a
natural choice is the delay-weighted stepsize
$\eta_i^k(s):=\eta(\tau_k(s)-\tau_{k-1}(s))$, which compensates for
the temporal irregularity of state visits. A similar analysis shows that the delay-weighted stepsize rule
achieves the same NE-regret rate, albeit with slightly worse
residual terms and scaling factors, but does not extend to
the last-iterate guarantee, primarily because
the delay-weighted stepsize rule compensates for irregular state
visitation rather than directly exploiting the optimality structure.

To overcome this limitation, we propose a
\emph{duality-gap-based} stepsize rule that adapts to the local
incentive for unilateral policy improvement and is thus more
naturally suited to NE computation. Specifically, at the $(k+1)$st
visit to state $s$, player $i$ sets its stepsize as follows:
\begin{align}\label{eq:adaptive-stepsize}
\eta_i^k(s)=
\begin{cases}
\eta,&
G\big(\lambda\pi_i^k(s),r_i^k(s)\big)
>C_{\mathrm{act}}\zeta\ \min\{1+H_{\mathrm{hit}}k/T,2\},\\[3mm]
\eta\frac{\min\{\omega,1/H_{\mathrm{hit}}\}}{k+2},&\text{otherwise},
\end{cases}
\end{align}
where $\lambda:=(1-\gamma)/(\eta\zeta)$ is a scaling factor, $C_{\mathrm{act}}\ge13$ is a universal activation constant, and
$$G\big(\lambda\pi_i(s),r_i(s)\big)
=\lambda\langle\pi_i(s),r_i(s)\rangle
-\min_{a_i\in\mathcal A_i}r_i(s,a_i)$$
is the duality-gap function defined in \eqref{eq:primal-dual-gap},
whose first and second terms measure complementary slackness
and dual feasibility, respectively.
Throughout the paper, we refer to the first and second cases
in \eqref{eq:adaptive-stepsize} as \emph{substantial updates}
and \emph{small updates}, respectively. Intuitively, substantial
updates promote policy improvement when the duality gap exceeds
the activation threshold, while small updates limit policy
movement and allow the advantage estimates to stabilize.

\vspace{-0.1cm}
\begin{remark}
The stepsize rule \eqref{eq:adaptive-stepsize} is motivated by the
best-response characterization in Lemma~\ref{lemm:best}, which provides
a natural criterion for adapting the stepsize based on the duality gap:
a larger gap indicates greater room for policy improvement, calling for
a more aggressive update, whereas a smaller gap motivates a more
conservative update. As the surrogate advantages $r_i^k(s)$ become
more accurate estimates of the marginalized advantages and the duality
gaps approach zero at every state, player $i$'s policy $\pi_i^k$
approaches best-response optimality, leaving less incentive for
unilateral policy improvement. Accordingly, the proposed stepsize
rule switches to a diminishing stepsize whenever the local duality
gap is sufficiently small. 
\end{remark}

\vspace{-0.1cm}
The stepsize rule \eqref{eq:adaptive-stepsize} uses only player $i$'s current local policy $\pi_i^k$,
surrogate advantage estimate $r_i^k$, and local visit count $k$, together
with the fixed parameters, including $\eta,\zeta,\omega$, and
$H_{\mathrm{hit}}$, all of which are available to player $i$ at the time
of the update.\footnote{In fact, exact knowledge of $H_{\mathrm{hit}}$
is unnecessary. Any upper bound $\widehat H_{\mathrm{hit}}\ge H_{\mathrm{hit}}$
may replace $H_{\mathrm{hit}}$ in both branches of the stepsize rule
and in the parameter tuning, with $\widehat H_{\mathrm{hit}}$ replacing
$H_{\mathrm{hit}}$ throughout the guarantees.}
Thus, the rule can be implemented in a fully decentralized manner
without any coordination or information sharing among players.
Moreover, since both stepsize choices are strictly positive and
$\sum_{k=0}^{\infty}\eta_i^k(s)=\infty$, the rule permits continued
policy adaptation without imposing any freezing periods.
The scaling factor $\lambda=\frac{1-\gamma}{\eta\zeta}$ accounts for
the squared-$\ell_1$ proximal penalty in the policy update, ensuring
that activation corresponds to sufficient proximal improvement
relative to the $O(\zeta)$ accuracy induced by the simplex truncation.
Finally, $T/H_{\mathrm{hit}}$ represents a characteristic local
visitation budget over the horizon $T$. The activation threshold
increases with the normalized local visit count $H_{\mathrm{hit}}k/T$,
up to a prescribed cap, to promote the terminal policy stability
needed to establish the last-iterate NE-gap guarantee.

\vspace{-0.1cm}
\section{Finite-Time Performance Guarantees}\label{sec:NE-regret}

In this section, we establish high-probability finite-time performance 
guarantees for Algorithm~\ref{alg:fully-online-general-occupancy} under the adaptive duality-gap stepsize rule \eqref{eq:adaptive-stepsize}. 

\vspace{-0.1cm}
\subsection{High-Probability Nash Regret Guarantee}

We first consider bounding the NE-regret. The following theorem establishes a high-probability NE regret
bound for fully online  decentralized learning in
Markov $\alpha$-potential games.

\begin{theorem}\label{thm:fully-online-general-ne-regret}
Suppose Assumptions~\ref{ass:alpha-potential-ergodicity}
and~\ref{ass:online-one-sample-oracle} hold, and the players
independently follow Algorithm~\ref{alg:fully-online-general-occupancy}
with the duality-gap-based stepsize rule in
\eqref{eq:adaptive-stepsize}.
Fix $T\ge1$ and $\rho\in(0,1)$. Define
$\Lambda_T=\log(16nA_{\max}(|\mathcal S|+2T)/\rho)$
and $L_d=\gamma\delta_P/(1-\gamma)$, where
$A_{\max}:=\max_{i\in[n]}|\mathcal A_i|$.
Then, for suitable choices of the parameters
$(\eta,\zeta,\omega)$,\footnote{Explicit parameter choices are
given in \eqref{eq:online-final-tuning}.}
with probability at least $1-\rho$,
\begin{align*}
\frac1T\sum_{t=0}^{T-1}\operatorname{Gap}(\pi^t)
&\lesssim\frac{1}{1-\gamma}\bigg[
\left(
\frac{n^2|\mathcal S|^3 H_{\mathrm{hit}} A_{\max}(1+L_d)^2}
{(1-\gamma)^2}
\frac{\Lambda_T^2}{T}
\right)^{1/5}
\!\!\!+L_{\widehat A}+\beta\bigg],
\end{align*}
where $\beta=\alpha$ for local Markov $\alpha$-potential games
and $\beta=2\min\{\alpha+nL_d,\;n\alpha(1+L_d)\}$ otherwise.
\end{theorem}
\begin{proof}{\bf Sketch:} We outline the main steps of the proof, deferring the details to
the appendices. The analysis relies on four key lemmas concerning
tracking, potential improvement, NE-gap certification, and state
visitation, which form the technical foundation of both main
theorems.

First, Lemma~\ref{lem:online-tracking} establishes high-probability
tracking bounds between the recursively aggregated estimates
$r_i^k(s)$ and the evolving marginalized advantages $\bar A_i^k(s)$,
accounting for estimation noise, oracle bias, and policy-induced
drift. It also establishes uniform boundedness of the estimates
under a small-noise condition and an exact identity linking the
complementary-slackness defect to past estimated local policy
improvements. To translate these local improvements into global progress,
Lemma~\ref{lem:online-potential-improvement} establishes a one-step
potential descent inequality using the tracking bounds and an
auxiliary potential $\widetilde\Psi$.\footnote{For general Markov $\alpha$-potential games,
Lemma~\ref{lem:auxiliary-potential-comparison} constructs an
auxiliary potential $\widetilde\Psi$ admitting a stage-potential
representation with approximation coefficient
$\beta=2\min\{\alpha+nL_d,\;n\alpha(1+L_d)\}$.
For local Markov $\alpha$-potential games, the original potential
$\Psi$ already admits such a representation, allowing us to take
$\widetilde\Psi=\Psi$ and $\beta=\alpha$
directly.} This allows us to control the interaction between policy movement
and advantage drift and to bound cumulative policy improvement
and movement independently of the visitation pattern.

Next, Lemma~\ref{lem:online-ne-gap} uses the performance-difference
identity to bound the global NE gap in terms of each player's
duality gap and tracking error at the most recent visit to each
state, together with the subsequent drift in that player's
advantage. The preceding improvement and movement bounds then
control the cumulative excess of these local certificates above
an $O(\zeta)$ tolerance, without introducing distribution-mismatch
coefficients. Finally, Lemma~\ref{lem:online-frozen-visitation} bridges the gap
between local visit counts and global time. The key insight is
that every state must be visited sufficiently often unless the
policies change substantially. By coupling the actual trajectory
with its frozen-policy counterpart over successive windows, we
bound the resulting visitation deficit in terms of cumulative
policy movement, which is already controlled by the
potential-improvement lemma. This allows us to control the
advantage drift since the most recent visit to each state and
translate the local duality-gap and tracking-error bounds into
a global NE-regret bound. The parameter choices in
\eqref{eq:online-final-tuning} then yield the claimed
high-probability $\widetilde O(T^{-1/5})$ rate, up to additive
residual terms.
\end{proof}

\vspace{-0.3cm}
In fact, using similar analysis with time-varying parameters
$\eta_t$, $\zeta_t$, and $\omega_t$, one can obtain an anytime
NE-regret bound with the same performance guarantee, without
requiring prior knowledge of the horizon length $T$.
This result is summarized in the following corollary (see \ref{app:online-anytime} for a proof).

\vspace{-0.2cm}
\begin{corollary}\label{corr:online-anytime}
Under the assumptions of Theorem~\ref{thm:fully-online-general-ne-regret},
Algorithm~\ref{alg:fully-online-general-occupancy} admits a
horizon-independent tuning. Specifically, suppose that at each visit
$t=\tau_k(s)$, player $i$ uses suitably chosen horizon-independent
parameters $(\eta_t,\zeta_t,\omega_t)$ in its estimation and proximal
updates and in \eqref{eq:adaptive-stepsize}, with $t+1$ replacing $T$
in the activation condition. Then, with probability at least $1-\rho$,
simultaneously for all $T\ge1$, the NE-regret bound in
Theorem~\ref{thm:fully-online-general-ne-regret} holds up to a universal
multiplicative constant.
\end{corollary}

\vspace{-0.2cm}
Explicit choices of the horizon-independent parameters
$(\eta_t,\zeta_t,\omega_t)$ are given in \eqref{eq:online-anytime-tuning}, which are evaluated at the actual global times. In the ideal zero-residual case (i.e., when $\beta=L_{\widehat A}=0$), one can show that, for fixed game
parameters, the parameter schedules satisfy
$\zeta_t=\widetilde\Theta((t+1)^{-1/5})$,
$\omega_t=\widetilde\Theta((t+1)^{-3/5})$, and
$\eta_t=\Theta(1)$.

\vspace{-0.2cm}
\subsection{High-Probability Last-Iterate Nash Gap Guarantee}\label{sec:adaptive-last-iterate}

The NE-regret guarantee of Theorem \ref{thm:fully-online-general-ne-regret} ensures that, after
running the learning algorithm for $T$ iterations, the best iterate
obtained so far is an $\epsilon$-NE with high probability, where $\epsilon$ is of order
$\widetilde O(T^{-1/5})$ plus the residual terms. However, it does not
guarantee that the last-iterate policy $\pi^T$ is itself an approximate
NE, nor does it rule out occasional excursions away from equilibrium.
In contrast, a last-iterate guarantee provides a direct performance
bound on the policy available at the end of the learning process,
without requiring the identification or selection of a good past
iterate. Here, we show that the same algorithm with the same adaptive
stepsize rule, but a different parameter tuning, achieves a
high-probability last-iterate NE-gap guarantee at the expense of a
slower statistical rate and slightly larger residual terms. This result is stated in the following theorem.

\vspace{-0.2cm}
\begin{theorem}\label{thm:adaptive-last-iterate}
Suppose Assumptions~\ref{ass:alpha-potential-ergodicity}
and \ref{ass:online-one-sample-oracle} hold, and the players independently follow Algorithm~\ref{alg:fully-online-general-occupancy}
with the duality-gap-based stepsize rule \eqref{eq:adaptive-stepsize}.
Fix $T\ge1$ and $\rho\in(0,1)$. Define
$\Lambda_T=\log(16nA_{\max}(|\mathcal S|+2T)/\rho)$
and $L_d=\frac{\gamma\delta_P}{1-\gamma}$, where
$A_{\max}:=\max_{i\in[n]}|\mathcal A_i|$. Then, for suitable choices of parameters $(\eta,\zeta,\omega)$,\footnote{One specific choice of these parameters is given in
\eqref{eq:adaptive-last-tuning} and \eqref{eq:adaptive-last-zeta}.} with
probability at least $1-\rho$,
\begin{align*}
\operatorname{Gap}(\pi^T)
&\lesssim\frac{1}{1-\gamma}\bigg[
\left(\frac{n^6H_{\mathrm{hit}}A_{\max}\Lambda_T^2+
n|\mathcal S|H_{\mathrm{hit}}^2}{T}\right)^{1/9}
\!\!\!\!+\beta+\big(n^2(L_{\widehat A}+L_d)\big)^{1/3}\bigg],
\end{align*}
where $\beta=\alpha$ for local Markov $\alpha$-potential games
and $\beta=2\min\{\alpha+nL_d,\;n\alpha(1+L_d)\}$ otherwise.
\end{theorem}

\begin{proof}{\bf Sketch:}
As in the proof of Theorem~\ref{thm:fully-online-general-ne-regret},
the analysis relies on the same four key lemmas, with the details
deferred to Appendix~\ref{app:adaptive-last-iterate}. Here, however,
our goal is to control the local NE-gap certificates at the terminal
time $T$, rather than their cumulative sum over the horizon.

First, we combine the one-step descent inequality in the potential
improvement lemma (Lemma~\ref{lem:online-potential-improvement})
with the performance-difference identity to cancel the occupancy
factor and telescope the stage-potential differences separately
at each state.\footnote{As before, we take $\widetilde\Psi=\Psi$
for local Markov $\alpha$-potential games and use the auxiliary
potential of Lemma~\ref{lem:auxiliary-potential-comparison} otherwise.}
Controlling the remaining continuation-value and tracking-error
terms yields statewise bounds on cumulative policy movement and
the number of substantial updates. Together with the visitation
lemma (Lemma~\ref{lem:online-frozen-visitation}), these bounds
ensure that, by time $\lfloor T/2\rfloor$, every state has
experienced a sufficiently long interval of consecutive visits
during which all players use small stepsizes.

The key additional insight is that once all players use small
stepsizes at a given state for sufficiently many consecutive
visits, they continue to do so throughout the remaining horizon,
even if substantial updates occur at other states. Indeed, the
complementary-slackness identity and the tracking bounds in the
tracking lemma (Lemma~\ref{lem:online-tracking}), together with
the small-movement bounds in the potential improvement lemma,
ensure that the complementary-slackness defect decays and the
advantage estimates stabilize during such an interval. This limits
how much the duality gap used in the stepsize activation rule can
subsequently increase. Meanwhile, the activation threshold in stepsize 
\eqref{eq:adaptive-stepsize} increases sufficiently to dominate
any such increase, thereby precluding subsequent substantial
updates. Thus, although these intervals need not coincide across
states, every player uses a small stepsize at every visited state
throughout the second half of the horizon.

Finally, the visitation lemma ensures that every state is
revisited during the second half of the horizon. The preceding
stability and tracking bounds therefore control both the local
NE-gap certificates at the most recent visit to each state and
the subsequent advantage drift. Applying the NE-gap lemma
(Lemma~\ref{lem:online-ne-gap} directly at time $T$ and
using the parameter choices in \eqref{eq:adaptive-last-tuning}
and \eqref{eq:adaptive-last-zeta} yield the claimed
high-probability $\widetilde O(T^{-1/9})$ rate, up to additive
residual terms.
\end{proof}

Comparing the last-iterate NE-gap bound in
Theorem~\ref{thm:adaptive-last-iterate} with the NE-regret bound in
Theorem~\ref{thm:fully-online-general-ne-regret}, we observe a slower
statistical rate of $\widetilde O(T^{-1/9})$ instead of
$\widetilde O(T^{-1/5})$ and a larger residual term
$\big(n^2(L_{\widehat A}+L_d)\big)^{1/3}$ in place of
$L_{\widehat A}$. This cube-root term ensures statewise stability
under the general adaptive oracle in
Assumption~\ref{ass:online-one-sample-oracle}. While we conjecture
that this term can be eliminated even under the general oracle,
we establish this improvement for fixed bounded feedback,
including immediate-cost feedback. In this case, the conditional
mean depends only on the local policies, allowing us to eliminate
the additional stability residual by adopting the smaller base
stepsize $\eta$.   

\vspace{-0.1cm}
\begin{corollary}\label{corr:fixed-last-iterate}
Suppose the assumptions of Theorem~\ref{thm:adaptive-last-iterate}
hold and the raw feedback is given by a fixed function
$g_i:\mathcal S\times\mathcal A\to[-1,1]$ with conditional bias
bounded by $L_{\widehat A}$. Let
$\eta=\frac{c_\eta(1-\gamma)^2}{2n|\mathcal S|^2(1+L_d)^2}$,
where $c_\eta>0$ is a sufficiently small universal constant.
Then, for suitable choices of $(\zeta,\omega)$, with probability
at least $1-\rho$,
\begin{align*}
\operatorname{Gap}(\pi^T)
\lesssim\frac{1}{1-\gamma}\bigg[
\left(\frac{n^3H_{\mathrm{hit}}A_{\max}\Lambda_T^2}{\eta^3T}
+\frac{n|\mathcal S|H_{\mathrm{hit}}^2}{(1-\gamma)T}\right)^{1/9}
\!\!\!\!+\beta+L_{\widehat A}\bigg],
\end{align*}
where $\beta=\alpha$ for local Markov $\alpha$-potential games
and $\beta=2\min\{\alpha+nL_d,\;n\alpha(1+L_d)\}$ otherwise.
In particular, for immediate-cost feedback, i.e.,
$g_i(s,a)=c_i(s,a)$, one may take $L_{\widehat A}=L_d$.
\end{corollary}

\vspace{-0.1cm}
Theorems~\ref{thm:fully-online-general-ne-regret} and
\ref{thm:adaptive-last-iterate} and their corollaries are particularly
relevant to large-scale, weakly coupled multi-agent systems, where
unilateral action changes have little effect on state transitions,
i.e., $\delta_P\ll 1$. When $\alpha$ and $L_{\widehat A}$ are
$O(\delta_P)$, as in Markov congestion games with independent
resource chains~\citep{etesami2026high}, both the NE-regret and
last-iterate NE-gap bounds decay at polynomial rates toward small
residual errors as $T$ increases. More generally, for local Markov
$\alpha$-potential games, the residual terms in the NE-regret bound
and the last-iterate NE-gap bound under fixed bounded feedback
depend only on $\alpha$ and $L_{\widehat A}$, with no explicit
dependence on $\delta_P$. Thus, these guarantees remain meaningful
far beyond the weakly coupled regime whenever the potential approximation
error $\alpha$ and oracle bias $L_{\hat{A}}$ are sufficiently small.  

\vspace{-0.1cm}
\section{Conclusions}\label{sec:conclusions}

This paper developed a finite-time framework for decentralized learning
in structured Markov games under bandit feedback. For Markov
$\alpha$-potential games, we established high-probability NE-regret
and last-iterate NE-gap bounds with statistical rates of
$\widetilde O(T^{-1/5})$ and $\widetilde O(T^{-1/9})$, respectively,
using the same fully online squared-$\ell_1$ proximal learning algorithm
with an adaptive duality-gap-based stepsize rule. Both guarantees explicitly account for potential
approximation errors, estimation-oracle bias, and transition sensitivity,
without relying on distribution-mismatch coefficients. Moreover, the
NE-regret guarantee extends to a horizon-independent parameter tuning
without sacrificing the convergence rate. Importantly, these guarantees hold even though players learn
independently along a single continuing trajectory, using only
one sample per time step and updating their policies only at
visited states, without coordination or system resets.

Several directions remain for future research, including improving the
statistical rates and residual terms and establishing an anytime
last-iterate NE-gap guarantee analogous to
Corollary~\ref{corr:online-anytime}. Another interesting direction
is to extend our framework beyond finite-state discounted Markov games,
for example, to settings involving partial observability. More broadly, our results demonstrate the effectiveness of exploiting
approximate potential structures to obtain finite-time guarantees for
independent learning. It is interesting to further leverage such structures in more general large-scale
stochastic multi-agent systems, where centralized learning and strong oracle access are impractical.

\subsection*{Generative AI Use}

The core ideas and technical contributions of this work, including
the key technical lemmas in Appendix~\ref{appx:main}, originated
with the author and appeared in part in a preliminary version of
this work and a preceding research proposal. Generative AI
(GPT-6.2 Sol) assisted in refining these lemmas, completing and
refining proof steps in the standard auxiliary lemmas in
Appendix~\ref{app:3}, and carefully tuning parameters in the proofs
of the main theorems in Appendix~\ref{app:main-theorems}. AI also
assisted with the literature review, exposition, and editing.
The author independently verified all AI-assisted material. 

\bibliography{thesisrefs}



\newpage
\appendix
\setcounter{section}{0}
\setcounter{equation}{0}
\setcounter{theorem}{0}
\setcounter{algocf}{0}
\setcounter{figure}{0}
\renewcommand{\thesection}{\Alph{section}}
\renewcommand{\thesubsection}{\thesection.\arabic{subsection}}
\renewcommand{\theequation}{\arabic{equation}}
\renewcommand{\thetheorem}{\arabic{theorem}}
\renewcommand{\thealgocf}{S.\arabic{algocf}}
\renewcommand{\thefigure}{S.\arabic{figure}}
\renewcommand{\theHequation}{supp.\arabic{equation}}
\renewcommand{\theHtheorem}{supp.\arabic{theorem}}
\renewcommand{\theHalgocf}{supp.\arabic{algocf}}
\renewcommand{\theHfigure}{supp.\arabic{figure}}
\renewcommand{\theHsection}{supp.\arabic{section}}

\raggedbottom
\allowdisplaybreaks[3]
\setlength{\emergencystretch}{3em}

\addcontentsline{toc}{section}{Supplementary Material}

\section{Auxiliary Lemmas}\label{app:3}

In this appendix, we establish several auxiliary lemmas concerning the geometry of the squared-$\ell_1$ proximal update rule and the sensitivity of transition kernels, state-visitation occupancy measures, and marginalized advantage functions. These lemmas will be used in the proofs of the main results. We begin with the following lemma that provides several geometric properties of the squared-$\ell_1$ proximal update in Algorithm~\ref{alg:fully-online-general-occupancy}.

\begin{lemma}
\label{lem:kl-projected-local-geometry}
Consider the update rule of Algorithm~\ref{alg:fully-online-general-occupancy}
at a generic time $t$ and state $s$, with $\eta>0$, $r_i(s)\in\mathbb R^{|\mathcal A_i|}$, and
$\pi_i^t(s)\in\Delta_{i,\zeta}$, given by
\[
\pi_i^{t+1}(s)\in
\argmin_{p\in\Delta_{i,\zeta}}
\left\{
\langle p,r_i(s)\rangle+
\frac{1-\gamma}{2\eta}
\|p-\pi_i^t(s)\|_1^2
\right\},
\]
and let
\begin{align*}
\Delta_i^t(s):=\pi_i^t(s)-\pi_i^{t+1}(s).
\end{align*}
Then the following properties hold:
\begin{itemize}
\item[(i)]
$\displaystyle
\left\langle r_i(s),\Delta_i^t(s)\right\rangle
\ge \frac{1-\gamma}{\eta}\|\Delta_i^t(s)\|_1^2.
$

\item[(ii)] If $\|r_i(s)\|_\infty\le M$, then
$\displaystyle
\|\Delta_i^t(s)\|_1
\le\frac{\eta M}{1-\gamma}.$

\item[(iii)]
$\displaystyle
\langle r_i(s),\pi_i^{t+1}(s)-q\rangle
\le\frac{2(1-\gamma)}{\eta}
\|\Delta_i^t(s)\|_1,
\quad \forall q\in\Delta_{i,\zeta}.
$
\end{itemize}
\end{lemma}

\begin{proof}
(i) Fix any state $s$. By the first-order optimality condition
of the convex proximal update, there exists a subgradient
$g$ of the objective function $p\mapsto \langle p,r_i(s)\rangle+
\frac{1-\gamma}{2\eta}
\|p-\pi_i^t(s)\|_1^2$ at the point $p=\pi_i^{t+1}(s)$ such that
\begin{align}\label{eq:l-1-optimality}
\left\langle g,\,
q-\pi_i^{t+1}(s)\right\rangle\ge0,
\qquad \forall q\in\Delta_{i,\zeta}.
\end{align}
Taking $q=\pi_i^t(s)$ in the above optimality condition,
we obtain $\langle g,\Delta_i^t(s)\rangle\ge 0$. To evaluate this inner product, note that
\begin{align}\label{eq:subgradient-g}
g=r_i(s)+\frac{1-\gamma}{\eta} \|\Delta_i^t(s)\|_1\ \! z , 
\end{align}
where $z$ is a subgradient of the $\ell_1$ norm at
$-\Delta_i^t(s)$ and must satisfy
$\langle z,\Delta_i^t(s)\rangle
=-\|\Delta_i^t(s)\|_1$ by a direct subgradient calculation. Hence,
\begin{align*}
0
\le \langle g,\Delta_i^t(s)\rangle=\langle r_i(s),\Delta_i^t(s)\rangle
-\frac{1-\gamma}{\eta}
\|\Delta_i^t(s)\|_1^2.
\end{align*}

\noindent 
(ii) Since $\|r_i\|_\infty\le M$,
H\"older's inequality and (i) imply
\[
\frac{1-\gamma}{\eta}
\|\Delta_i^t(s)\|_1^2
\le
\left\langle r_i(s),\Delta_i^t(s)\right\rangle
\le
M\|\Delta_i^t(s)\|_1.
\]
If $\|\Delta_i^t(s)\|_1=0$, the desired bound is
immediate. Otherwise, dividing both sides by
$\|\Delta_i^t(s)\|_1$ yields $\|\Delta_i^t(s)\|_1
\le\frac{\eta M}{1-\gamma}$. The other inequality simply follows from $\|\Delta_i^t(s)\|_{\mathrm{TV}}
=\frac12\|\Delta_i^t(s)\|_1$.
 
\smallskip
\noindent
(iii) For any $q\in\Delta_{i,\zeta}$, substituting the expression for the subgradient $g$ from \eqref{eq:subgradient-g} into the first-order
optimality condition \eqref{eq:l-1-optimality} and rearranging, gives
\begin{align*}
\langle r_i(s),\pi_i^{t+1}(s)-q\rangle
&\le
\frac{1-\gamma}{\eta}
\|\Delta_i^t(s)\|_1
\langle z,q-\pi_i^{t+1}(s)\rangle\\
&\le
\frac{1-\gamma}{\eta}
\|\Delta_i^t(s)\|_1
\|z\|_\infty
\|q-\pi_i^{t+1}(s)\|_1\\
&\le
\frac{2(1-\gamma)}{\eta}
\|\Delta_i^t(s)\|_1,
\end{align*}
where the second inequality follows from H\"older's inequality,
and the third uses $\|z\|_\infty\le1$, since $z$ is a
subgradient of the $\ell_1$ norm, and
$\|q-\pi_i^{t+1}(s)\|_1\le2$, since both
vectors $q$ and $\pi_i^{t+1}(s)$ are probability distributions.
\end{proof}

\begin{corollary}\label{corr:local-geometry}
As noted earlier in the description of Algorithm~\ref{alg:fully-online-general-occupancy}, successive visits to a fixed state $s$ generate a local squared-$\ell_1$ proximal sequence indexed by $k=0,1,2,\ldots$, which is given by $\pi_i^{k+1}(s)\in
\argmin_{p\in\Delta_{i,\zeta}}
\big\{
\frac{\eta_i^k(s)}{1-\gamma}\langle p,r_i^k(s)\rangle+
\frac12\|p-\pi_i^k(s)\|_1^2
\big\}$. The first-order optimality condition can therefore be applied to each local update with positive stepsize. In particular, the preceding lemma applies at such visits with $r_i(s):=r_i^k(s)$ and the positive stepsize $\eta:=\eta_i^k(s)$, where we use the local-time notation $\Delta_i^k(s):=\pi_i^k(s)-\pi_i^{k+1}(s)$.
\end{corollary}


\begin{lemma}\label{lemm:occupancy-sensitivity}
Let $\delta_P$ be the unilateral transition sensitivity as in Definition \ref{def:transition-sensitivity} and $L_d:=\frac{\gamma\delta_P}{1-\gamma}$. Then:

\begin{itemize}
\item[(i)] For any two policy profiles $\pi$ and $\pi'$,
\begin{align}
\label{eq:online-localized-transition-sensitivity}
&\big\|
\bar{P}^{\pi'}(\cdot\mid s)-\bar{P}^\pi(\cdot\mid s)
\big\|_{\mathrm{TV}}
\le
\delta_P
\sum_{j=1}^n
\|\pi_j'(s)-\pi_j(s)\|_{\mathrm{TV}} \ \ \ \forall s\in \mathcal{S}.
\end{align}
\item[(ii)] For arbitrary stationary policy profiles $\pi,\pi'$,
\begin{align}\label{eq:contraction-tv-visitation}
\|d_\mu^{\pi'}-d_\mu^\pi\|_{\mathrm{TV}}
&\le\frac{\gamma}{1-\gamma}\sum_{s\in\mathcal S}d_\mu^\pi(s)
\|\bar P^{\pi'}(\cdot\mid s)-\bar P^\pi(\cdot\mid s)\|_{\mathrm{TV}}.
\end{align}
Moreover, if $\pi$ and $\pi'$ differ only at a single state $x\in\mathcal S$,
\begin{align}
\label{eq:online-localized-occupancy-sensitivity}
&\|d_\mu^{\pi'}-d_\mu^\pi\|_{\mathrm{TV}}
\le
L_d\ d_\mu^\pi(x)
\sum_{j=1}^n
\|\pi_j'(x)-\pi_j(x)\|_{\mathrm{TV}}.
\end{align}
\end{itemize}
\end{lemma}
\begin{proof}
(i) First consider two policies $\pi=(\pi_i,\pi_{-i})$ and
$\pi'=(\pi_i',\pi_{-i})$ differing only in player $i$'s policy. For
$\pi=(\pi_i,\pi_{-i})$,
$\bar P^\pi(s'\mid s)=\sum_{a_i\in\mathcal A_i}
\pi_i(a_i\mid s)\bar P_i^{\pi_{-i}}(s'\mid s,a_i)$. Hence
\[
\bar P^\pi(\cdot\mid s)-\bar P^{\pi'}(\cdot\mid s)
=
\sum_{a_i\in\mathcal A_i}
\bigl(\pi_i(a_i\mid s)-\pi_i'(a_i\mid s)\bigr)
\bar P_i^{\pi_{-i}}(\cdot\mid s,a_i).
\]
Let $\mathcal A_i^+:=\{a_i:\pi_i(a_i\mid s)\ge\pi_i'(a_i\mid s)\}$
and $\mathcal A_i^-:=\mathcal A_i\setminus\mathcal A_i^+$. Since both
policies sum to one,
\[
D:=
\sum_{a_i\in\mathcal A_i^+}(\pi_i(a_i\mid s)-\pi_i'(a_i\mid s))
=
\sum_{a_i'\in\mathcal A_i^-}(\pi_i'(a_i'\mid s)-\pi_i(a_i'\mid s))
=
\|\pi_i(s)-\pi_i'(s)\|_{\TV}.
\]
If $D=0$, the two transition rows coincide. Otherwise, set
$p_{a_i}:=(\pi_i(a_i\mid s)-\pi_i'(a_i\mid s))/D$ on $\mathcal A_i^+$ and
$q_{a_i'}:=(\pi'_i(a_i\mid s)-\pi_i(a_i\mid s))/D$ on $\mathcal A_i^-$.
Then $\sum_{a_i\in\mathcal A_i^+}p_{a_i}
=\sum_{a_i'\in\mathcal A_i^-}q_{a_i'}=1$, and hence we can write
\begin{align*}
\|\bar P^\pi(\cdot\mid s)-\bar P^{\pi'}(\cdot\mid s)\|_{\TV}
&=
D\Big\|
\sum_{a_i\in\mathcal A_i^+}
p_{a_i}\bar P_i^{\pi_{-i}}(\cdot\mid s,a_i)
-
\sum_{a_i'\in\mathcal A_i^-}
q_{a_i'}\bar P_i^{\pi_{-i}}(\cdot\mid s,a_i')
\Big\|_{\TV}\\
&=
D\Big\|
\sum_{\substack{a_i\in\mathcal A_i^+\\a_i'\in\mathcal A_i^-}}
p_{a_i}q_{a_i'}
\bigl(
\bar P_i^{\pi_{-i}}(\cdot\mid s,a_i)
-
\bar P_i^{\pi_{-i}}(\cdot\mid s,a_i')
\bigr)
\Big\|_{\TV}\\
&\le
D
\sum_{\substack{a_i\in\mathcal A_i^+\\a_i'\in\mathcal A_i^-}}
p_{a_i}q_{a_i'}
\big\|
\bar P_i^{\pi_{-i}}(\cdot\mid s,a_i)
-
\bar P_i^{\pi_{-i}}(\cdot\mid s,a_i')
\big\|_{\TV}\\
&\le
D
\sup_{a_i,a_i'\in\mathcal A_i}
\big\|
\bar P_i^{\pi_{-i}}(\cdot\mid s,a_i)
-
\bar P_i^{\pi_{-i}}(\cdot\mid s,a_i')
\big\|_{\TV}\\
&\le
\delta_P
\|\pi_i(s)-\pi_i'(s)\|_{\TV}.
\end{align*}
Indeed, the second equality follows from
$\sum_{a_i}p_{a_i}=\sum_{a_i'}q_{a_i'}=1$. The first inequality then follows from the triangle
inequality, while the second uses
$\sum_{a_i,a_i'}p_{a_i}q_{a_i'}=1$. Now, for any two policy profiles $\pi$ and $\pi'$, replacing the players'
policies one at a time and applying the unilateral bound to each
consecutive pair yields \eqref{eq:online-localized-transition-sensitivity}.

(ii) To compare the discounted occupancy measures, we use
\eqref{eq:occupancy-identity} to obtain
\begin{align*}
\|d_\mu^{\pi'}-d_\mu^\pi\|_{\mathrm{TV}}
&=\gamma\|d_\mu^{\pi'}\bar P^{\pi'}
-d_\mu^\pi\bar P^\pi\|_{\mathrm{TV}}\\
&=\gamma\|d_\mu^\pi(\bar P^{\pi'}-\bar P^\pi)
+(d_\mu^{\pi'}-d_\mu^\pi)\bar P^{\pi'}\|_{\mathrm{TV}}\\
&\le\gamma\|d_\mu^\pi(\bar P^{\pi'}-\bar P^\pi)\|_{\mathrm{TV}}
+\gamma\|(d_\mu^{\pi'}-d_\mu^\pi)\bar P^{\pi'}\|_{\mathrm{TV}}\\
&\le\gamma\sum_{s\in\mathcal S}d_\mu^\pi(s)
\|\bar P^{\pi'}(\cdot\mid s)-\bar P^\pi(\cdot\mid s)\|_{\mathrm{TV}}
+\gamma\|d_\mu^{\pi'}-d_\mu^\pi\|_{\mathrm{TV}},
\end{align*}
where the second equality follows by adding and subtracting
$d_\mu^\pi\bar P^{\pi'}$ inside the norm, the first inequality
follows from the triangle inequality, and the last inequality
follows from the convexity of the total variation norm and its
nonexpansiveness under multiplication by the stochastic matrix
$\bar P^{\pi'}$. Rearranging the above inequality proves
\eqref{eq:contraction-tv-visitation}.

Finally, if the two policy profiles differ only at state $x$, then
$\bar P^{\pi'}(\cdot\mid s)=\bar P^\pi(\cdot\mid s)$ for all $s\neq x$.
Thus, the sum in \eqref{eq:contraction-tv-visitation} reduces to
the single term corresponding to state $x$. Applying
\eqref{eq:online-localized-transition-sensitivity} to this term
proves \eqref{eq:online-localized-occupancy-sensitivity}.
\end{proof}

Next, we state the following lemma, which will be used to obtain sharper bounds on the inner product of the marginalized advantage with the difference of two probability vectors.

\begin{lemma}\label{lem:span-inner-product}
For any vector $v\in\mathbb R^m$ and any two probability vectors
$p,q\in\mathbb{R}_+^m$, we have
\begin{equation}\label{eq:advantage-span-policy-difference}
\left|\left\langle p-q,v\right\rangle\right|
\le \operatorname{span}(v)\|p-q\|_{\mathrm{TV}}.
\end{equation}
Moreover, for every player $i$, state $s$, and stationary policy
profile $\pi$, we have
\begin{align}\label{eq:A-delta-span}
\|\bar A_i^\pi(s)\|_\infty\leq
\operatorname{span}\big(\bar A_i^\pi(s)\big)
\leq 1+\frac{\gamma\delta_P}{1-\gamma}=1+L_d.
\end{align}
\end{lemma}
\begin{proof}
Let $u:=\frac12\left(\max_a v(a)+\min_a v(a)\right)$.
Since for any vector $x\in\mathbb R^m$ such that $\sum_a x(a)=0$,
we have $\langle x,v\rangle=\langle x,v-u\mathbf 1\rangle$,
by H\"older's inequality, we get
\begin{align}\label{eq:span-x}
|\langle x,v\rangle|
\le
\|x\|_1\|v-u\mathbf 1\|_\infty
=
\frac12\|x\|_1\operatorname{span}(v).
\end{align}
Taking $x=p-q$ and noting that
$\frac12\|p-q\|_1=\|p-q\|_{\mathrm{TV}}$
proves \eqref{eq:advantage-span-policy-difference}.

Since $\bar A_i^\pi(s,a_i)=\bar Q_i^\pi(s,a_i)-V_i^\pi(s)$ and
$V_i^\pi(s)$ is independent of $a_i$, we have
$\operatorname{span}\!\big(\bar A_i^\pi(s)\big)
=\operatorname{span}\!\big(\bar Q_i^\pi(s)\big)$.
For any $a_i,a_i'\in\mathcal A_i$,
\begin{align*}
\left|
\bar Q_i^\pi(s,a_i)-\bar Q_i^\pi(s,a_i')
\right|
&\le
\left|
\bar c_i^{\pi_{-i}}(s,a_i)
-
\bar c_i^{\pi_{-i}}(s,a_i')
\right|+
\gamma
\left|
\left\langle
\bar P_i^{\pi_{-i}}(\cdot\mid s,a_i)
-
\bar P_i^{\pi_{-i}}(\cdot\mid s,a_i'),
V_i^\pi
\right\rangle
\right|
\\
&\le
1+
\gamma\delta_P\operatorname{span}(V_i^\pi)
\le
1+\frac{\gamma\delta_P}{1-\gamma},
\end{align*}
where the second inequality uses
$\bar c_i^{\pi_{-i}}(s,a_i)\in[0,1]$, relation \eqref{eq:span-x}, and 
Definition~\ref{def:transition-sensitivity},
while the last inequality follows from
$0\le V_i^\pi(s)\le1/(1-\gamma)$. Taking the maximum over
$a_i,a_i'$ proves
$\operatorname{span}(\bar{A}^{\pi}_i(s))
\leq 1+\frac{\gamma\delta_P}{1-\gamma}$. Finally, by the definition of the marginalized advantage function,
$\sum_{a_i\in\mathcal A_i}
\pi_i(a_i\mid s)\bar A_i^\pi(s,a_i)
=
0$. Hence, $\min_{a_i\in\mathcal A_i}\bar A_i^\pi(s,a_i)
\le
0
\le
\max_{a_i\in\mathcal A_i}\bar A_i^\pi(s,a_i)$, which shows $\|\bar A_i^\pi(s)\|_\infty\leq
\operatorname{span}\big(\bar A_i^\pi(s)\big)$.
\end{proof}

The following lemma quantifies the sensitivity of marginalized
advantages to policy changes. The first bound establishes a
general Lipschitz property related to the standard
performance-difference framework \citep{KakadeLangford2002}.
The second exploits the Markov $\alpha$-potential structure
to show that, up to an $\alpha$-dependent error and a quadratic
remainder, the effect of a policy update at one state on the
advantages at all other states is controlled by the individual
first-order improvements at the updated state.

\begin{lemma}\label{lem:online-sensitivity-consequences}
Let $L_{\bar A}:=2(1+L_d)^2$. Then for any two stationary policy profiles
$\pi,\pi'$, we have
\begin{equation}
\label{eq:online-advantage-sensitivity}
\max_{i,s}
\big\|
\bar A_{i}^{\pi'}(s)
-
\bar A_{i}^{\pi}(s)
\big\|_{\infty}
\le
L_{\bar A}
\max_{x\in\mathcal S}
\sum_{j=1}^n
\|\pi_j'(x)-\pi_j(x)\|_{\mathrm{TV}}.
\end{equation}
Moreover, if the game is a Markov $\alpha$-potential game and
$\pi,\pi'$ differ only at a single state $x$, then,
\begin{align}\label{eq:online-nonlocal-advantage-sensitivity}
&\max_{i,\,s\neq x}
\big\|\bar A_i^{\pi'}(s)-\bar A_i^\pi(s)\big\|_\infty
\le L_d\sum_j
\big|\langle\pi'_j(x)-\pi_j(x),\bar A_j^\pi(x)\rangle\big|
\notag\\
&\qquad+8\alpha(1+L_d)\sum_j\|\pi'_j(x)-\pi_j(x)\|_1
+\frac{L_dL_{\bar A}}4
\bigg(\sum_j\|\pi'_j(x)-\pi_j(x)\|_1\bigg)^2.
\end{align}
\end{lemma}

\begin{proof}
Since $c_i\in[0,1]$, the Bellman equations and the resolvent bound
$\|(I-\gamma\bar P^\pi)^{-1}\|_{\infty\to\infty}\le(1-\gamma)^{-1}$
imply that the value, $Q$-, and marginalized advantage functions
are Lipschitz continuous in the policy profile.
Using the Bellman equation \eqref{eq:belman-compact-vector}, we have
\begin{align}\label{eq:Belman-resolvant}
V_i^{\pi'}-V_i^\pi
=
(I-\gamma \bar{P}^{\pi'})^{-1}
\left[
\bar c_i^{\pi'}-\bar c_i^\pi
+
\gamma(\bar{P}^{\pi'}-\bar{P}^\pi)V_i^\pi
\right].
\end{align}
To bound \eqref{eq:Belman-resolvant}, we note that since
$\bar c_i^\pi(s):=
\sum_{a\in\mathcal A}
c_i(s,a)\prod_{j=1}^n\pi_j(a_j\mid s)$
is a multilinear function of the players' policies, telescoping
over the players one at a time and using $c_i(s,a)\in[0,1]$ gives
\begin{align}\label{eq:bar-c-telescop}
\|\bar c_i^{\pi'}-\bar c_i^\pi\|_\infty
\le
\max_{x\in\mathcal S}
\sum_{j=1}^n
\|\pi_j'(x)-\pi_j(x)\|_{\mathrm{TV}}.
\end{align}
Moreover, applying the span bound
\eqref{eq:advantage-span-policy-difference} to each row of
$\bar P^{\pi'}-\bar P^\pi$, we have
\begin{align}\label{eq:transition-A-global}
\bigl\|(\bar{P}^{\pi'}-\bar{P}^\pi)V_i^\pi\bigr\|_\infty
&\le
\operatorname{span}(V_i^\pi)
\max_x
\|\bar{P}^{\pi'}(\cdot\mid x)
-\bar{P}^\pi(\cdot\mid x)\|_{\mathrm{TV}}\cr
&\le
\operatorname{span}(V_i^\pi)\delta_P
\max_x
\sum_{j=1}^n
\|\pi_j'(x)-\pi_j(x)\|_{\mathrm{TV}},
\end{align}
where the second inequality follows from
Lemma~\ref{lemm:occupancy-sensitivity}(i).
By substituting \eqref{eq:bar-c-telescop} and
\eqref{eq:transition-A-global} into \eqref{eq:Belman-resolvant}
and using $\operatorname{span}(V_i^\pi)\le(1-\gamma)^{-1}$ and
$\|(I-\gamma \bar{P}^{\pi'})^{-1}\|_{\infty\to\infty}
\le(1-\gamma)^{-1}$, we obtain
\begin{align}\label{eq:value-sensitivity-proof}
\|V_i^{\pi'}-V_i^\pi\|_\infty
&\le
\left(\frac{1}{1-\gamma}
+\frac{\gamma\delta_P}{(1-\gamma)^2}\right)
\max_{x\in\mathcal S}
\sum_{j=1}^n
\|\pi_j'(x)-\pi_j(x)\|_{\mathrm{TV}}\cr
&=
\frac{1+L_d}{1-\gamma}
\max_{x\in\mathcal S}
\sum_{j=1}^n
\|\pi_j'(x)-\pi_j(x)\|_{\mathrm{TV}}.
\end{align}
Similarly, using the Bellman equations, we can express the
marginalized advantage functions in terms of their centered
stage-cost and continuation-value terms as
\begin{align*}
\bar A_i^\pi(s,a_i)
=\bar c_i^{\pi_{-i}}(s,a_i)-\bar c_i^\pi(s)+\gamma
\left\langle
\bar P_i^{\pi_{-i}}(\cdot\mid s,a_i)
-\bar P^\pi(\cdot\mid s),V_i^\pi
\right\rangle.
\end{align*}
Consequently, subtracting the advantage expressions under
$\pi'$ and $\pi$, we obtain
\begin{align*}
\bar A_i^{\pi'}(s,a_i)-\bar A_i^\pi(s,a_i)&=\bar c_i^{\pi'_{-i}}(s,a_i)-\bar c_i^{\pi_{-i}}(s,a_i)
-\big(\bar c_i^{\pi'}(s)-\bar c_i^\pi(s)\big)\cr
&\quad+\gamma\left\langle
\bar P_i^{\pi'_{-i}}(\cdot\mid s,a_i)
-\bar P_i^{\pi_{-i}}(\cdot\mid s,a_i)
-\big(\bar P^{\pi'}(\cdot\mid s)
-\bar P^\pi(\cdot\mid s)\big),V_i^\pi
\right\rangle\cr
&\quad+\gamma\left\langle
\bar P_i^{\pi'_{-i}}(\cdot\mid s,a_i)
-\bar P^{\pi'}(\cdot\mid s),
V_i^{\pi'}-V_i^\pi
\right\rangle.
\end{align*}
Applying the preceding mixture bounds at state $s$ to the
stage-cost and transition-kernel differences, using
$\|\bar P_i^{\pi'_{-i}}(\cdot\mid s,a_i)
-\bar P^{\pi'}(\cdot\mid s)\|_{\mathrm{TV}}\le\delta_P$
and the span bound \eqref{eq:advantage-span-policy-difference}
for the inner products, we get
\begin{align}
\|\bar A_i^{\pi'}(s)-\bar A_i^\pi(s)\|_\infty&\le
\sum_{j\ne i}\|\pi_j'(s)-\pi_j(s)\|_{\mathrm{TV}}
+\!\sum_j\|\pi_j'(s)-\pi_j(s)\|_{\mathrm{TV}}+
\gamma\delta_P\operatorname{span}(V_i^{\pi'}\!-V_i^\pi)\notag\\
&\qquad+
\gamma\delta_P\operatorname{span}(V_i^\pi)
\bigg(
\sum_{j\ne i}\|\pi_j'(s)-\pi_j(s)\|_{\mathrm{TV}}
+\sum_j\|\pi_j'(s)-\pi_j(s)\|_{\mathrm{TV}}
\bigg)\notag\\
&\quad\le
\big(2+2\gamma\delta_P\operatorname{span}(V_i^\pi)\big)
\sum_j\|\pi_j'(s)-\pi_j(s)\|_{\mathrm{TV}}
+\gamma\delta_P\operatorname{span}(V_i^{\pi'}-V_i^\pi)
\notag\\
&\quad\le
\big(2+2L_d+2L_d(1+L_d)\big)
\max_{x\in\mathcal S}
\sum_j\|\pi_j'(x)-\pi_j(x)\|_{\mathrm{TV}}\notag\\
&\quad=
2(1+L_d)^2
\max_{x\in\mathcal S}
\sum_j\|\pi_j'(x)-\pi_j(x)\|_{\mathrm{TV}},
\label{eq:intermediate-advantage-sensitivity}
\end{align}
where the third inequality follows from
\eqref{eq:value-sensitivity-proof},
$\operatorname{span}(V_i^\pi)\le(1-\gamma)^{-1}$, and
$\operatorname{span}(V_i^{\pi'}-V_i^\pi)
\le2\|V_i^{\pi'}-V_i^\pi\|_\infty$.
Taking the maximum over $i$ and $s$ proves
\eqref{eq:online-advantage-sensitivity} with
$L_{\bar A}=2(1+L_d)^2$.

To prove \eqref{eq:online-nonlocal-advantage-sensitivity},
fix a policy profile $\pi$, two distinct states $s$ and
$x$, $i\in[n]$, and $a_i\in\mathcal A_i$.
First, consider an arbitrary unilateral deviation
$\rho=(\rho_j,\pi_{-j})$ of player $j$ from $\pi$
at the state $x$. Let
\begin{align*}
D:=(V_i^\rho-V_i^\pi)-(V_j^\rho-V_j^\pi).
\end{align*}
Then, we have
\begin{align}\label{eq:advantage-D}
\!\!\!\!\!\!\!\!\!\!|\bar A_i^\rho(s,a_i)-\bar A_i^\pi(s,a_i)|&=\gamma\big|\big\langle
\bar P_i^{\pi_{-i}}(\cdot\mid s,a_i)-\bar P^\pi(\cdot\mid s),
V_i^\rho-V_i^\pi\big\rangle\big|\cr
&\le\gamma\delta_P\operatorname{span}(V_j^\rho-V_j^\pi)
+\gamma\big|\big\langle
\bar P_i^{\pi_{-i}}(\cdot\mid s,a_i)
-\bar P^\pi(\cdot\mid s),D
\big\rangle\big|\cr
&\le L_d
|\langle\rho_j(x)-\pi_j(x),\bar A_j^\pi(x)\rangle|
+\gamma\big|\big\langle
\bar P_i^{\pi_{-i}}(\cdot\mid s,a_i)
-\bar P^\pi(\cdot\mid s),D
\big\rangle\big|,
\end{align}
where the equality follows from the preceding advantage
decomposition since $\pi$ and $\rho$ coincide at $s$.
The first inequality follows from the definition of $D$,
the triangle inequality,
\eqref{eq:advantage-span-policy-difference}, and transition
sensitivity. The last inequality follows from
Lemma~\ref{lemm:performance-difference}, since the deviation
occurs only at $x$ and discounted occupancies lie in $[0,1]$.

It remains to bound the second term. Let $\pi^{s,a_i}$
and $\rho^{s,a_i}$ be the profiles obtained from $\pi$
and $\rho$, respectively, by fixing player $i$'s action
at $s$ to $a_i$, and define
\begin{align*}
D':=(V_i^{\rho^{s,a_i}}-V_i^{\pi^{s,a_i}})
-(V_j^{\rho^{s,a_i}}-V_j^{\pi^{s,a_i}}).
\end{align*}
Applying the $\alpha$-potential property around these four
profiles gives $\|D-D'\|_\infty\le4\alpha$.
Moreover, since the immediate costs and transition kernels
coincide outside $x$ within each pair of profiles,
subtracting the corresponding Bellman equations gives,
for every $y\ne x$,
\begin{align*}
D(y)&=\gamma\langle\bar P^\pi(\cdot\mid y),D\rangle,
\qquad
D'(y)=\gamma\langle
\bar P^{\pi^{s,a_i}}(\cdot\mid y),D'\rangle.
\end{align*}
Consequently, evaluating these identities at $y=s$
and using the triangle inequality, we have
\begin{align}\label{eq:nonlocal-potential-error}
\gamma\big|\big\langle
\bar P_i^{\pi_{-i}}(\cdot\mid s,a_i)
-\bar P^\pi(\cdot\mid s),D
\big\rangle\big|
&=\big|\gamma\langle
\bar P_i^{\pi_{-i}}(\cdot\mid s,a_i),D-D'\rangle
+D'(s)-D(s)\big|\notag\\
&\le(1+\gamma)\|D-D'\|_\infty\le8\alpha.
\end{align}

To recover the dependence on the policy change, let
$\mu=\delta_x$ be the initial distribution concentrated
at $x$. Since $\rho$ and $\pi$ coincide outside $x$,
by \eqref{eq:Belman-resolvant}, we have
\begin{align*}
\frac{(1-\gamma)D(x)}{d_\mu^\rho(x)}
=\bar c_i^\rho(x)-\bar c_i^\pi(x)
-\bar c_j^\rho(x)+\bar c_j^\pi(x)+\gamma\langle
\bar P^\rho(\cdot\mid x)-\bar P^\pi(\cdot\mid x),
V_i^\pi-V_j^\pi\rangle.
\end{align*}
Since the right-hand side is linear in $\rho_j(x)-\pi_j(x)$,
so is $D(x)/d_\mu^\rho(x)$. By the Bellman equations
outside $x$, which uniquely determine $D$ given $D(x)$,
this linearity extends to the entire vector
$D/d_\mu^\rho(x)$. Thus, letting $D^{a_j}$ denote $D$
under $\rho=\pi^{x,a_j}$, using the linearity of $D(x)/d_\mu^\rho(x)$ we have
\begin{align}\label{eq:D-Da}
\frac{D}{d_\mu^\rho(x)}
=\sum_{a_j\in\mathcal A_j}
(\rho_j(a_j\mid x)-\pi_j(a_j\mid x))
\frac{D^{a_j}}{d_\mu^{\pi^{x,a_j}}(x)},
\end{align}
where we used the fact that
$\sum_{a_j}(\rho_j(a_j\mid x)-\pi_j(a_j\mid x))=0$. Using this relation, we can write
\begin{align}\label{eq:second-term-D}
&\gamma\big|\big\langle
\bar P_i^{\pi_{-i}}(\cdot\mid s,a_i)
-\bar P^\pi(\cdot\mid s),D
\big\rangle\big|\cr
&\qquad=\gamma 
\bigg|\sum_{a_j\in\mathcal A_j}
\frac{d_\mu^\rho(x)}
{d_\mu^{\pi^{x,a_j}}(x)}\big(\rho_j(a_j\mid x)-\pi_j(a_j\mid x)\big)
\big\langle
\bar P_i^{\pi_{-i}}(\cdot\mid s,a_i)
-\bar P^\pi(\cdot\mid s),D^{a_j}
\big\rangle\bigg|\cr
&\qquad\le8\alpha\sum_{a_j\in\mathcal A_j}
\frac{d_\mu^\rho(x)}{d_\mu^{\pi^{x,a_j}}(x)}\big|\rho_j(a_j\mid x)-\pi_j(a_j\mid x)\big|\le8\alpha(1+L_d)\|\rho_j(x)-\pi_j(x)\|_1,
\end{align}
where the equality follows from \eqref{eq:D-Da} and
$d_\mu^\rho(x)\ge1-\gamma>0$ since $\mu=\delta_x$. The first inequality
follows from the triangle inequality and
\eqref{eq:nonlocal-potential-error} applied to each pure
deviation $\rho=\pi^{x,a_j}$, and the second from
\eqref{eq:online-localized-occupancy-sensitivity}, which
gives $d_\mu^\rho(x)\le(1+L_d)d_\mu^{\pi^{x,a_j}}(x)$
for every $a_j\in\mathcal A_j$.

Combining \eqref{eq:second-term-D} into \eqref{eq:advantage-D} and maximizing over $a_i$
yields
\begin{align*}
\|\bar A_i^\rho(s)-\bar A_i^\pi(s)\|_\infty
&\le L_d
|\langle\rho_j(x)-\pi_j(x),\bar A_j^\pi(x)\rangle|
+8\alpha(1+L_d)\|\rho_j(x)-\pi_j(x)\|_1.
\end{align*}

Finally, let $\pi'$ coincide with $\pi$ everywhere outside $x$. Let
$\pi^{(j)}:=(\pi'_1,\ldots,\pi'_{j-1},\pi_j,\ldots,\pi_n)$
denote the policy profile immediately before the $j$th
replacement, so that $\pi^{(1)}=\pi$ and $\pi^{(n+1)}=\pi'$.
By the triangle inequality and the preceding unilateral bound,
we obtain
\begin{align*}
\|\bar A_i^{\pi'}(s)-\bar A_i^\pi(s)\|_\infty
&\le\sum_j\|\bar A_i^{\pi^{(j+1)}}(s)
-\bar A_i^{\pi^{(j)}}(s)\|_\infty\\
&\le L_d\sum_j
\big|\big\langle\pi'_j(x)-\pi_j(x),
\bar A_j^{\pi^{(j)}}(x)\big\rangle\big|+8\alpha(1+L_d)
\sum_j\|\pi'_j(x)-\pi_j(x)\|_1.
\end{align*}
Finally, by H\"older's inequality, replacing each intermediate
advantage $\bar A_j^{\pi^{(j)}}(x)$ by $\bar A_j^\pi(x)$
incurs an additional error of at most
\begin{align*}
L_d\sum_j&\|\pi'_j(x)-\pi_j(x)\|_1
\big\|\bar A_j^{\pi^{(j)}}(x)-\bar A_j^\pi(x)\big\|_\infty\cr 
&\le\frac{L_dL_{\bar A}}2
\sum_j\|\pi'_j(x)-\pi_j(x)\|_1
\sum_{h<j}\|\pi'_h(x)-\pi_h(x)\|_1\\
&\le\frac{L_dL_{\bar A}}4
\bigg(\sum_j\|\pi'_j(x)-\pi_j(x)\|_1\bigg)^2,
\end{align*}
where the first inequality follows from
\eqref{eq:online-advantage-sensitivity} since $\pi^{(j)}$
and $\pi$ differ only in the policies of players $h<j$
at $x$, and the last inequality follows by expanding
the squared sum.
Taking the maximum over $i$ and $s\ne x$ proves
\eqref{eq:online-nonlocal-advantage-sensitivity}.
\end{proof}

The following lemma provides an approximate value-based potential function for the general Markov $\alpha$-potential class. Specifically, the original $\alpha$-potential need not be a discounted value
function. The following lemma constructs a bounded stage potential whose discounted value has almost the same unilateral advantages as the
players' cost values. 

\begin{lemma}\label{lem:auxiliary-potential-comparison}
Suppose Assumption~\ref{ass:alpha-potential-ergodicity} holds.
Let $$\beta:=2\min\left\{\alpha+nL_d,\;n\alpha(1+L_d)\right\}.$$ Then there exists a bounded stage potential $\Phi(s,a)$ whose
discounted value
\[
\widetilde\Psi^\pi(\mu):=
\mathbb E_\pi\bigg[
\sum_{t=0}^\infty\gamma^t\Phi(S^t,A^t)
\,\bigg|\,S^0\sim\mu
\bigg]
\]
satisfies $\operatorname{range}(\widetilde\Psi)\le 2n/(1-\gamma)$.
Moreover, for any two stationary policy profiles $\pi,\pi'$ differing
only in player $i$'s policy, we have
\begin{align*}
\left|
\big(\widetilde\Psi^{\pi'}(\mu)-\widetilde\Psi^\pi(\mu)\big)
-\big(V_i^{\pi'}(\mu)-V_i^\pi(\mu)\big)
\right|\le
\frac{\beta}{1-\gamma}
\sum_{s\in\mathcal S}
d_\mu^{\pi'}(s)\|\pi_i'(s)-\pi_i(s)\|_1.
\end{align*}
\end{lemma}

\begin{proof}
Let $\Psi^\pi=(\Psi^\pi(s))_{s\in\mathcal S}$ and
$\widetilde\Psi^\pi=(\widetilde\Psi^\pi(s))_{s\in\mathcal S}$
denote the vectors of potential values starting from each state,
and let $\bar A_{\Phi,i}^\pi$ denote the marginalized advantage
associated with the value function $\widetilde\Psi^\pi$ induced
by the stage potential $\Phi$. For any two policy profiles
$\pi,\pi'$ differing only in player $i$'s policy, the performance
difference lemma (Lemma~\ref{lemm:performance-difference}) gives
\begin{align*}
&\left|
\widetilde\Psi^{\pi'}(\mu)-\widetilde\Psi^\pi(\mu)
-\big(V_i^{\pi'}(\mu)-V_i^\pi(\mu)\big)
\right|\\
&\qquad=\bigg|\frac{1}{1-\gamma}\sum_{s\in\mathcal S}
d_\mu^{\pi'}(s)
\big\langle\pi_i'(s)-\pi_i(s),
\bar A_{\Phi,i}^\pi(s)-\bar A_i^\pi(s)\big\rangle\bigg|\\
&\qquad\leq \frac{1}{2(1-\gamma)}\sum_{s\in\mathcal S}
d_\mu^{\pi'}(s)\|\pi_i'(s)-\pi_i(s)\|_1
\operatorname{span}\big(
\bar A_{\Phi,i}^\pi(s)-\bar A_i^\pi(s)
\big),
\end{align*}
where the inequality follows from \eqref{eq:span-x}.
Thus, it suffices to construct the stage potential $\Phi$ such that
$\operatorname{range}(\widetilde\Psi)\leq 2n/(1-\gamma)$
and, for every $\pi,i,s$,
\footnote{If $n=1$, taking $\Phi(s,a)=c_1(s,a)$ gives the result.
Moreover, if $\beta\ge (1+L_d)/2$, taking $\Phi\equiv0$ gives the result
since $\operatorname{span}(\bar A_i^\pi(s))\le1+L_d\le2\beta$.
Henceforth, we suppose $n\ge2$ and $\beta<(1+L_d)/2$. In particular, since $\min\{\alpha,1\}(1+L_d)
\le \min\{\alpha+nL_d,n\alpha(1+L_d)\}
=\frac{\beta}{2}<\frac{1+L_d}{4}$, we also have $\alpha<1/4$.}
\begin{align}\label{eq:potential-advantage-span}
\frac{1}{2}\operatorname{span}\big(
\bar A_{\Phi,i}^\pi(s)-\bar A_i^\pi(s)
\big)\leq \beta.
\end{align}

To that end, for any stationary policy profile $\pi$, let $\pi^{s,a}$
denote the policy profile obtained from $\pi$ by replacing
its action distribution at state $s$ with the deterministic
joint action $a$. Similarly, let $\pi_i^{s,a_i}$ denote the
policy obtained from $\pi_i$ by replacing its action distribution
at state $s$ with the pure action $a_i$, and write
$\pi^{s,a_i}=(\pi_i^{s,a_i},\pi_{-i})$.
Fix an arbitrary stationary reference policy profile
$\widehat\pi$ and, without loss of generality, normalize
$\Psi^{\widehat\pi}=\boldsymbol{0}$. Define the stage potential
$\Phi(s,a)$ to be the immediate potential contribution
of the test policy $\widehat\pi^{s,a}$ by removing its discounted
continuation potential, i.e.,
\begin{align}\label{eq:stage-potential-construction}
\Phi(s,a):=\Psi^{\widehat\pi^{s,a}}(s)
-\gamma\sum_{s'\in\mathcal S}
P(s'|s,a)\Psi^{\widehat\pi^{s,a}}(s')=\big[(I-\gamma\bar P^{\widehat\pi^{s,a}})
\Psi^{\widehat\pi^{s,a}}\big](s)\quad \forall s, a.
\end{align}
One consequence of such definition is that by the Bellman
equation for the discounted value function induced by $\Phi$,
$\Phi(s,a)=\big[(I-\gamma\bar P^{\widehat\pi^{s,a}})
\widetilde\Psi^{\widehat\pi^{s,a}}\big](s)$.
Subtracting \eqref{eq:stage-potential-construction} from
this identity yields
\begin{align}\label{eq:termina-zero}
\big[(I-\gamma\bar P^{\widehat\pi^{s,a}})
(\widetilde\Psi^{\widehat\pi^{s,a}}
-\Psi^{\widehat\pi^{s,a}})\big](s)=0,
\qquad \forall s\in\mathcal S,\ a\in\mathcal A.
\end{align}
which is why $\Phi$ is defined in that way.

Fix an arbitrary stationary policy profile $\pi$, state $s$,
player $i$, and action $a_i$. By the definition of the
marginalized $Q$-function and the Bellman equation for
$V_i^{\pi^{s,a_i}}$, we have
\begin{align*}
\bar A_i^\pi(s,a_i)
&=\bar Q_i^\pi(s,a_i)-V_i^\pi(s)\\
&=\mathbb E_{A\sim\pi^{s,a_i}(s)}
\Big[c_i(s,A)+\gamma\sum_{s'\in\mathcal S}
P(s'|s,A)V_i^\pi(s')\Big]-V_i^\pi(s)\\
&=\big[(I-\gamma\bar P^{\pi^{s,a_i}})
V_i^{\pi^{s,a_i}}+\gamma\bar P^{\pi^{s,a_i}}V_i^\pi\big](s)
-V_i^\pi(s)\\
&=\big[(I-\gamma\bar P^{\pi^{s,a_i}})
(V_i^{\pi^{s,a_i}}-V_i^\pi)\big](s).
\end{align*}
Applying the same identity to $\widetilde\Psi^\pi$ in place
of $V_i^\pi$, we obtain 
\begin{align*}
\bar A_{\Phi,i}^\pi(s,a_i)=\big[(I-\gamma\bar P^{\pi^{s,a_i}})
(\widetilde\Psi^{\pi^{s,a_i}}-\widetilde\Psi^\pi)\big](s).  
\end{align*}
Subtracting these two identities, and letting
$\pi':=(\widehat\pi_i^{s,a_i},\pi_{-i})$, we obtain
\begin{align}\label{eq:potential-error-decomposition}
\bar A_{\Phi,i}^\pi(s,a_i)-\bar A_i^\pi(s,a_i)&=\Big[(I-\gamma\bar P^{\pi^{s,a_i}})
\Big((\widetilde\Psi^{\pi^{s,a_i}}-\widetilde\Psi^\pi)
-(V_i^{\pi^{s,a_i}}-V_i^\pi)\Big)\Big](s)
\nonumber\\
&=\Big[(I-\gamma\bar P^{\pi'})
\Big((\widetilde\Psi^{\pi'}-\widetilde\Psi^\pi)
-(V_i^{\pi'}-V_i^\pi)\Big)\Big](s)
\nonumber\\
&=\big[(I-\gamma\bar P^{\pi'})
(\widetilde\Psi^{\pi'}-\Psi^{\pi'})\big](s)
-\big[(I-\gamma\bar P^{\pi'})
(\widetilde\Psi^\pi-\Psi^\pi)\big](s)
\nonumber\\
&+\Big[(I-\gamma\bar P^{\pi'})
\Big((\Psi^{\pi'}-V_i^{\pi'})
-(\Psi^\pi-V_i^\pi)\Big)\Big](s),
\end{align}
where the second equality follows because $\pi':=(\widehat\pi_i^{s,a_i},\pi_{-i})$ and
$\pi^{s,a_i}=(\pi_i^{s,a_i},\pi_{-i})$ coincide at state $s$ and hence induce
the same expected stage costs and transition row at $s$,
which, by the Bellman equations, implies $\big[(I-\gamma\bar P^{\pi'})V_i^{\pi'}\big](s)
=
\big[(I-\gamma\bar P^{\pi^{s,a_i}})
V_i^{\pi^{s,a_i}}\big](s)$, and similarly for $\widetilde\Psi$.
Moreover, the last equality in \eqref{eq:potential-error-decomposition} follows by adding and subtracting
$\Psi^{\pi'}$ and $\Psi^\pi$.

The third term in \eqref{eq:potential-error-decomposition} can be bounded by the $\alpha$-potential property. Specifically, for any two policy profiles $\pi,\pi'$ differing only in
player $i$'s policy, we have
\begin{align}\label{eq:potential-bellman-comparison}
\big\|(I-\gamma\bar P^{\pi'})
\big((\Psi^{\pi'}-V_i^{\pi'})
-(\Psi^\pi-V_i^\pi)\big)\big\|_\infty&\le (1+\gamma)
\big\|(\Psi^{\pi'}-V_i^{\pi'})
-(\Psi^\pi-V_i^\pi)\big\|_\infty\cr 
&\le (1+\gamma)\alpha.
\end{align}

To control the approximation errors, take the inner product
of both sides of \eqref{eq:potential-error-decomposition}
with $\pi_i(s)$ over $a_i$. The left-hand side then vanishes
because both marginalized advantages have zero mean under
$\pi_i(s)$. Moreover, by the affinity of the transition row
at state $s$ in player $i$'s action distribution, we have
$\sum_{a_i}\pi_i(a_i\mid s)\bar P^{\pi'}(\cdot\mid s)
=\bar P^\pi(\cdot\mid s)$.
Since $\widetilde\Psi^\pi-\Psi^\pi$ is independent of $a_i$,
the second term on the right-hand side reduces to
$-[(I-\gamma\bar P^\pi)
(\widetilde\Psi^\pi-\Psi^\pi)](s)$.
Rearranging, we obtain
\begin{align*}
&\big[(I-\gamma\bar P^\pi)
(\widetilde\Psi^\pi-\Psi^\pi)\big](s)\cr 
&\qquad\qquad=\bigg\langle\pi_i(s),
\Big[(I-\gamma\bar P^{\pi'})
\Big(\widetilde\Psi^{\pi'}-\Psi^{\pi'}+(\Psi^{\pi'}-V_i^{\pi'})
-(\Psi^\pi-V_i^\pi)\Big)\Big](s)
\bigg\rangle,
\end{align*}
where $\pi'=(\widehat\pi_i^{s,a_i},\pi_{-i})$ varies
with $a_i$. Hence, by H\"older's inequality,
$\|\pi_i(s)\|_1=1$, and
\eqref{eq:potential-bellman-comparison},
\begin{align}\label{eq:potential-telescoping}
\big|\big[(I-\gamma\bar P^\pi)
(\widetilde\Psi^\pi-\Psi^\pi)\big](s)\big|\le \max_{a_i}
\big|\big[(I-\gamma\bar P^{\pi'})
(\widetilde\Psi^{\pi'}-\Psi^{\pi'})\big](s)\big|
+(1+\gamma)\alpha.
\end{align}

Since \eqref{eq:potential-telescoping} holds for every
policy profile and every player, applying it successively
to each player while keeping the previously replaced
policies fixed yields
\begin{align}\label{eq:potential-bellman-error}
\big|\big[(I-\gamma\bar P^\pi)
(\widetilde\Psi^\pi-\Psi^\pi)\big](s)\big|
&\le \max_{a\in\mathcal A}
\big|\big[(I-\gamma\bar P^{\widehat\pi^{s,a}})
(\widetilde\Psi^{\widehat\pi^{s,a}}
-\Psi^{\widehat\pi^{s,a}})\big](s)\big|+n(1+\gamma)\alpha
\nonumber\\
&=n(1+\gamma)\alpha,
\end{align}
where the equality follows from \eqref{eq:termina-zero}. Similarly, starting from $\pi'=(\widehat\pi_i^{s,a_i},\pi_{-i})$, one can obtain $\widehat\pi^{s,a}$ using
only $n-1$ unilateral replacements. Thus 
\begin{align}\label{eq:potential-bellman-error-reduced}
\big|\big[(I-\gamma\bar P^{\pi'})
(\widetilde\Psi^{\pi'}-\Psi^{\pi'})\big](s)\big|
\le (n-1)(1+\gamma)\alpha.
\end{align}
Since $s$ is arbitrary, \eqref{eq:potential-bellman-error}
and the stochasticity of $\bar P^\pi$ give the self-bounding
inequality
\begin{align*}
\|\widetilde\Psi^\pi-\Psi^\pi\|_\infty
&\le \|(I-\gamma\bar P^\pi)
(\widetilde\Psi^\pi-\Psi^\pi)\|_\infty+\gamma\|\widetilde\Psi^\pi-\Psi^\pi\|_\infty\le n(1+\gamma)\alpha
+\gamma\|\widetilde\Psi^\pi-\Psi^\pi\|_\infty.
\end{align*}
Rearranging yields
\begin{align}\label{eq:potential-value-comparison}
\|\widetilde\Psi^\pi-\Psi^\pi\|_\infty
\le \frac{n(1+\gamma)\alpha}{1-\gamma}.
\end{align}

Returning to the last equality of
\eqref{eq:potential-error-decomposition},
\eqref{eq:potential-bellman-error-reduced} and
\eqref{eq:potential-bellman-comparison} bound the first
and third terms in absolute value by
$(n-1)(1+\gamma)\alpha$ and $(1+\gamma)\alpha$,
respectively. Moreover, when taking the span over $a_i$ of the second
term, the identity component of $I-\gamma\bar P^{\pi'}$
cancels because $\widetilde\Psi^\pi-\Psi^\pi$ is independent
of $a_i$. Hence, by unilateral transition sensitivity
and \eqref{eq:span-x},
\begin{align*}
\operatorname{span}_{a_i}\Big(
\big[(I-\gamma\bar P^{\pi'})
(\widetilde\Psi^\pi-\Psi^\pi)\big](s)\Big)=\gamma\operatorname{span}_{a_i}\Big(
\big[\bar P^{\pi'}
(\widetilde\Psi^\pi-\Psi^\pi)\big](s)\Big)\le \gamma\delta_P
\operatorname{span}(\widetilde\Psi^\pi-\Psi^\pi).
\end{align*} 
Thus, we can write
\begin{align}\label{eq:potential-action-comparison}
\frac12\operatorname{span}\big(
\bar A_{\Phi,i}^\pi(s)-\bar A_i^\pi(s)\big)&\le n(1+\gamma)\alpha
+\frac{\gamma\delta_P}{2}
\operatorname{span}(\widetilde\Psi^\pi-\Psi^\pi)
\nonumber\\
&\le n(1+\gamma)\alpha
+\gamma\delta_P\|\widetilde\Psi^\pi-\Psi^\pi\|_\infty\cr 
&\le n(1+\gamma)\alpha(1+L_d),
\end{align}
where the last inequality follows from
\eqref{eq:potential-value-comparison}.

Next, to obtain a complementary bound that exploits small
transition sensitivity, note that by
\eqref{eq:stage-potential-construction} and the Bellman
equation for $V_i^{\widehat\pi^{s,a}}$, we have
\begin{align}\label{eq:potential-test-representation}
&\Phi(s,a)-c_i(s,a)
-\big[(I-\gamma\bar P^{\widehat\pi^{s,a}})
(\widetilde\Psi^\pi-V_i^\pi)\big](s)
\nonumber\\
&\qquad=\Big[(I-\gamma\bar P^{\widehat\pi^{s,a}})
\Big((\Psi^{\widehat\pi^{s,a}}-V_i^{\widehat\pi^{s,a}})
-(\widetilde\Psi^\pi-V_i^\pi)\Big)\Big](s).
\end{align}
For any $a_i,a_i'$ and $a_{-i}$, write
$a=(a_i,a_{-i})$ and $a'=(a_i',a_{-i})$, so that the
corresponding test policies $\widehat\pi^{s,a}$ and
$\widehat\pi^{s,a'}$ differ only in player $i$'s action
at state $s$. Since these policies take deterministic
joint actions at state $s$, we have
$\bar P^{\widehat\pi^{s,a}}(s,s')=P(s'|s,a)$ and
$\bar P^{\widehat\pi^{s,a'}}(s,s')=P(s'|s,a')$
for every $s'\in\mathcal S$. Thus, by the definition
of the marginalized advantages and
\eqref{eq:potential-test-representation}, we obtain
\begin{align}\label{eq:joint-advantage-span}
\operatorname{span}\big(
\bar A_{\Phi,i}^\pi(s)&-\bar A_i^\pi(s)\big)=\max_{a_i,a_i'}
\Big|
\big(\bar A_{\Phi,i}^\pi(s,a_i')
-\bar A_i^\pi(s,a_i')\big)
-\big(\bar A_{\Phi,i}^\pi(s,a_i)
-\bar A_i^\pi(s,a_i)\big)
\Big|\cr
&\le \max_{a_i,a_i',a_{-i}}
\bigg|\Phi(s,a')-\Phi(s,a)
-\big(c_i(s,a')-c_i(s,a)\big)\cr
&\qquad+\gamma\sum_{s'\in\mathcal S}
\big(P(s'|s,a')-P(s'|s,a)\big)
(\widetilde\Psi^\pi-V_i^\pi)(s')\bigg|\cr
&=\max_{a_i,a_i',a_{-i}}
\bigg|
\Big[(I-\gamma\bar P^{\widehat\pi^{s,a'}})
\Big((\Psi^{\widehat\pi^{s,a'}}-V_i^{\widehat\pi^{s,a'}})
-(\Psi^{\widehat\pi^{s,a}}-V_i^{\widehat\pi^{s,a}})\Big)
\Big](s)\cr
&\qquad-\gamma\Big[
(\bar P^{\widehat\pi^{s,a'}}-\bar P^{\widehat\pi^{s,a}})
\Big((\Psi^{\widehat\pi^{s,a}}-V_i^{\widehat\pi^{s,a}})
-(\widetilde\Psi^\pi-V_i^\pi)\Big)
\Big](s)
\bigg|\cr
&\le \max_{a_i,a_i',a_{-i}}
\bigg\{(1+\gamma)
\big\|(\Psi^{\widehat\pi^{s,a'}}-V_i^{\widehat\pi^{s,a'}})
-(\Psi^{\widehat\pi^{s,a}}-V_i^{\widehat\pi^{s,a}})\big\|_\infty\cr
&\qquad+\frac{\gamma}{2}
\big\|P(\cdot|s,a')-P(\cdot|s,a)\big\|_1
\operatorname{span}\Big(
(\Psi^{\widehat\pi^{s,a}}-V_i^{\widehat\pi^{s,a}})
-(\widetilde\Psi^\pi-V_i^\pi)\Big)\bigg\}\cr
&\le (1+\gamma)\alpha
+\gamma\delta_P\max_{a\in\mathcal A}
\operatorname{span}\Big(
(\Psi^{\widehat\pi^{s,a}}-V_i^{\widehat\pi^{s,a}})
-(\widetilde\Psi^\pi-V_i^\pi)\Big).
\end{align}
Here, the first inequality follows by expanding the
marginalized advantages and using the fact that averaging
with respect to $\pi_{-i}(s)$ cannot increase the maximum
absolute difference. The second equality follows by subtracting the two instances of
\eqref{eq:potential-test-representation} and rearranging the terms. The second inequality
follows from the triangle inequality, the stochasticity
of $\bar P^{\widehat\pi^{s,a'}}$, and \eqref{eq:span-x}.
Finally, the last inequality follows from the
$\alpha$-potential property and unilateral transition
sensitivity, since the test policies differ only in
player $i$'s action at state $s$.

To bound the remaining span in \eqref{eq:joint-advantage-span}, note that the $\alpha$-potential
property and boundedness of the value functions imply that
whenever $\pi,\pi'$ differ only in player $i$'s policy, $\|\Psi^{\pi'}-\Psi^\pi\|_\infty
\le \|V_i^{\pi'}-V_i^\pi\|_\infty+\alpha
\le \frac{1}{1-\gamma}+\alpha$.
Since any two policy profiles can be connected by at most
$n$ unilateral replacements, it follows that for any two
stationary policy profiles $\pi,\pi'$,
\begin{align}\label{eq:potential-range-comparison}
\|\Psi^{\pi'}-\Psi^\pi\|_\infty
\le \frac{n}{1-\gamma}+n\alpha.
\end{align}
Consequently, adding and subtracting $\Psi^\pi$ and using
\eqref{eq:potential-value-comparison} and
\eqref{eq:potential-range-comparison}, we obtain
\begin{align}\label{eq:potential-cost-span}
&\operatorname{span}\Big(
(\Psi^{\widehat\pi^{s,a}}-V_i^{\widehat\pi^{s,a}})
-(\widetilde\Psi^\pi-V_i^\pi)\Big)
\nonumber\\
&\qquad\le 2\|\Psi^{\widehat\pi^{s,a}}-\Psi^\pi\|_\infty
+2\|\widetilde\Psi^\pi-\Psi^\pi\|_\infty
+2\|V_i^{\widehat\pi^{s,a}}-V_i^\pi\|_\infty
\nonumber\\
&\qquad\le \frac{2(n+1+2n\alpha)}{1-\gamma}.
\end{align}
Since this bound holds over all $a\in\mathcal A$,
substituting \eqref{eq:potential-cost-span} into \eqref{eq:joint-advantage-span} and combining with
\eqref{eq:potential-action-comparison} gives
\begin{align*}
\frac12\operatorname{span}\big(
\bar A_{\Phi,i}^\pi(s)-\bar A_i^\pi(s)\big)
&\le \min\Big\{
n(1+\gamma)\alpha(1+L_d),\,
\frac{1+\gamma}{2}\alpha+(n+1+2n\alpha)L_d
\Big\}\leq \beta,
\end{align*}
where the last inequality follows from $n\ge2$,
$\alpha<1/4$, and definition of $\beta$. This establishes \eqref{eq:potential-advantage-span}.

Finally, \eqref{eq:potential-range-comparison} implies
$\operatorname{range}(\Psi)\le n/(1-\gamma)+n\alpha$
for the fixed initial distribution $\mu$.
Together with \eqref{eq:potential-value-comparison},
this yields
\begin{align*}
\operatorname{range}(\widetilde\Psi)
\le \operatorname{range}(\Psi)
+2\sup_\pi\|\widetilde\Psi^\pi-\Psi^\pi\|_\infty\le \frac{n}{1-\gamma}
+n\alpha+\frac{2n(1+\gamma)\alpha}{1-\gamma}\le \frac{2n}{1-\gamma},
\end{align*}
where the last inequality follows from $\alpha<1/4$.
This completes the proof.
\end{proof}

We conclude this section by providing a short proof of
Lemma~\ref{lemm:best}.

\smallskip
\begin{proof} \!\!{\bf of Lemma \ref{lemm:best}:} 
For any $V_i\in\mathbb R^{|\mathcal S|}$, the definition of the
Bellman optimality operator gives
\[
(\mathcal T_i^{\pi_{-i}}V_i)(s)-V_i(s)
=\min_{a_i\in\mathcal A_i}r_i(s,a_i)
=\min_{p\in\Delta(\mathcal A_i)}\langle p,r_i(s)\rangle.
\]
The dual of the latter linear program is
$\max_{q\in\mathbb R}\{q:q\le r_i(s,a_i),\ \forall a_i\in\mathcal A_i\}$,
whose optimal value is $q^*=\min_{a_i}r_i(s,a_i)$.
Thus, by strong duality, the suboptimality of the primal
feasible solution $\pi_i(s)$ is precisely the primal--dual
gap in \eqref{eq:primal-dual-gap}, proving the first claim.

For the second claim, setting $V_i:=V_i^\pi$ in the definition
of $r_i(s)$ yields $r_i(s)=\bar A_i^\pi(s)$.
Since $\langle\pi_i(s),\bar A_i^\pi(s)\rangle=0$ for any
stationary policy profile $\pi$ and state $s\in\mathcal S$,
the primal--dual gap in \eqref{eq:primal-dual-gap} vanishes
if and only if $\min_{a_i}\bar A_i^\pi(s,a_i)=0$.
Therefore, the primal--dual gap vanishes at every state if
and only if $\bar A_i^\pi(s)\ge\boldsymbol{0}$ and
$\langle\pi_i(s),\bar A_i^\pi(s)\rangle=0$ for all
$s\in\mathcal S$. In particular, this is equivalent to
the optimal value of the LP being $q^*=0$ at every state,
or, equivalently,
$(\mathcal T_i^{\pi_{-i}}V_i^\pi)(s)=V_i^\pi(s)$
for all $s\in\mathcal S$. By the uniqueness of the fixed
point of the Bellman optimality operator, this holds if
and only if $\pi_i$ is a best response to $\pi_{-i}$
from every initial state $s\in \mathcal{S}$.
\end{proof}

\section{Key Technical Lemmas}\label{appx:main}

In this appendix, we provide the key underlying lemmas that will be used to prove our main results.

\subsection{Magnitude and Conditional Variance of Estimation Noise}

We begin with the following lemma, which provides almost-sure bounds on the conditional variance and magnitude of the coordinatewise estimation noise.

\begin{lemma}\label{lemm:conditional-variance-online}
At each visit $t=\tau_k(s)$ to the state $s$, define $\xi_i^k(s)
:=
\widehat A_i^k(s)
-
\mathbb E_{\tau_k(s)}[\widehat A_i^k(s)]$, which denotes the centered estimation noise vector generated at the $(k+1)$st visit
to state $s$. Assume $\pi_i^k(s)\in\Delta_{i,\zeta}$. Then, for every coordinate
$a_i\in\mathcal{A}_i$, the following inequalities hold almost surely:
\begin{equation}\nonumber
\mathbb E_{\tau_k(s)}[\xi_i^k(s,a_i)^2]\le A_{\max}/\zeta,\qquad |\xi_i^k(s,a_i)|\le4A_{\max}/\zeta, \qquad |\widehat A_i^k(s,a_i)|\le 2A_{\max}/\zeta.
\end{equation}
\end{lemma}
\begin{proof}
At an actual visit $t=\tau_k(s)$, for any fixed action
$a_i\in\mathcal A_i$, we have
\begin{align*}
\mathbb E_{\tau_k(s)}[\xi_i^k(s,a_i)^2]
&=\mathbb E_{\tau_k(s)}[\widehat A_i^k(s,a_i)^2]
-\Big(\mathbb E_{\tau_k(s)}[\widehat A_i^k(s,a_i)]\Big)^2\cr 
&\le\mathbb E_{\tau_k(s)}[\widehat A_i^k(s,a_i)^2]\le\mathbb E_{\tau_k(s)}
\bigg[\Big(
\frac{\mathbf1\{A_i^t=a_i\}}
{\pi_i^k(a_i\mid s)}-1\Big)^2\bigg]\cr
&=\frac{1}{\pi_i^k(a_i\mid s)}-1\le\frac{A_{\max}}{\zeta},
\end{align*}
where the first equality follows from the definition of
$\xi_i^k(s,a_i)$, the second inequality uses the estimator formula
\eqref{eq:estimator-formula} and $|g_i^t(s,A^t)|\le1$,
the second equality is obtained by averaging over
$A_i^t\sim\pi_i^k(s)$ conditional on $\mathcal F_{\tau_k(s)}$,
and the last inequality follows from
$\pi_i^k(a_i\mid s)\ge\zeta/|\mathcal A_i|$ and
$|\mathcal A_i|\le A_{\max}$.

Moreover, the estimator formula \eqref{eq:estimator-formula},
together with $|g_i^t(s,A^t)|\le1$, implies that, almost surely,
\begin{align*}
|\widehat A_i^k(s,a_i)|
&\le\bigg|
\frac{\mathbf1\{A_i^t=a_i\}}
{\pi_i^k(a_i\mid s)}-1\bigg|\le\frac{1}{\pi_i^k(a_i\mid s)}+1\le\frac{A_{\max}}{\zeta}+1
\le\frac{2A_{\max}}{\zeta},
\end{align*}
where the last two inequalities follow from
$\pi_i^k(a_i\mid s)\ge\zeta/|\mathcal A_i|$,
$|\mathcal A_i|\le A_{\max}$, and $\zeta\le1$.

Finally, combining the above relation with the triangle inequality and Jensen's inequality gives
\begin{align*}
|\xi_i^k(s,a_i)|
&\le|\widehat A_i^k(s,a_i)|
+\big|\mathbb E_{\tau_k(s)}[\widehat A_i^k(s,a_i)]\big|\le|\widehat A_i^k(s,a_i)|
+\mathbb E_{\tau_k(s)}[|\widehat A_i^k(s,a_i)|]\le\frac{4A_{\max}}{\zeta},
\end{align*}
which completes the proof.
\end{proof}

\vspace{-0.3cm}
\subsection{High-Probability Dynamic Tracking Bounds}

Fix a time horizon $T\ge1$ and $\rho\in(0,1)$. For the analysis, define the parameters 
\begin{align*}
\Lambda_T :&= \log\!\left(16nA_{\max}(|\mathcal S|+2T)/\rho\right),\cr 
M :&= 4+L_{\widehat A},\cr 
L_e :&= L_{\widehat A}+64\sqrt{\omega A_{\max}\Lambda_T/\zeta}.
\end{align*}
At the $(k+1)$st visit to state $s$, define the tracking error with respect to the true marginalized advantage vector as
\begin{align*}
e_i^k(s):=r_i^k(s)-\bar A_i^k(s).
\end{align*}


The following lemma characterizes how well the recursively aggregated
estimates track the marginalized advantages as the players' policies
evolve. In particular, it separates the tracking error into three
components: the geometrically decaying effect of initialization,
the stochastic estimation noise, and the drift of the underlying
advantage estimates. It further establishes uniform boundedness
of the estimates under sufficiently small estimation noise, as well as
an exact representation of the complementary-slackness defect as a
geometrically weighted sum of past estimated improvements. This identity will play
a key role in our potential-improvement and NE-gap analyses.

\begin{lemma}\label{lem:online-tracking}
Suppose Assumption~\ref{ass:online-one-sample-oracle} holds and the players
follow Algorithm~\ref{alg:fully-online-general-occupancy}. Then there exists
an event $\mathcal T_T$ with probability at least $1-\rho/2$ on which,
simultaneously for every player $i$, state $s\in\mathcal S$, pair of indices
$0\le l\le k<N_T(s)$, and vector $v\in\mathbb R^{|\mathcal A_i|}$ with
$\|v\|_\infty\le M$,
\begin{align}\label{eq:tracking-general-window}
\|r_i^k(s)-v\|_\infty
&\le 2M(1-\omega)^{k-l+1}
+32\Big(\sqrt{\omega A_{\max}\Lambda_T/\zeta}
+\omega A_{\max}\Lambda_T/\zeta\Big)\notag\\
&\quad+\omega\sum_{\ell=l}^k(1-\omega)^{k-\ell}
\big\|\mathbb E_{\tau_\ell(s)}[\widehat A_i^\ell(s)]-v\big\|_\infty.
\end{align}
Moreover, letting $\Delta_i^{\ell}(s)=\pi_i^{\ell}(s)-\pi_i^{\ell+1}(s)$,
at every visit to $s$, independently of $\mathcal T_T$, we have
\begin{align}\label{eq:online-complementarity-identity}
\langle\pi_i^k(s),r_i^k(s)\rangle
=-\sum_{\ell<k}(1-\omega)^{k-\ell}
\langle\Delta_i^\ell(s),r_i^\ell(s)\rangle\le0.
\end{align}
Finally, suppose that $\omega A_{\max}\Lambda_T/\zeta\le c_1$ for a sufficiently small universal constant $c_1\in(0,1)$.\footnote{We often refer to this condition as the small-noise condition. For instance, $c_1\le 1/128^2$ suffices.} Then on $\mathcal T_T$, simultaneously for every $i,s$ and
$0\le l\le k<N_T(s)$, we have
\begin{align}
&\|r_i^k(s)\|_\infty\le M,\qquad
\|e_i^k(s)\|_\infty\le2M,\label{eq:e-E-infinity}\\
\|e_i^k(s)\|_\infty
&\le L_e+2M(1-\omega)^{k-l+1}
+\omega\sum_{\ell=l}^k(1-\omega)^{k-\ell}
\|\bar A_i^k(s)-\bar A_i^\ell(s)\|_\infty.\label{eq:online-endpoint-tracking}
\end{align}
\end{lemma}

\begin{proof}
Our goal is to control the tracking error between the recursively
aggregated estimates and the marginalized advantages. In Step~1,
we separate the estimation noise through an auxiliary mean recursion. Step~2 controls martingale noise and establishes boundedness of the tracking variables;
Step~3 proves the general tracking bound and the complementary-slackness
identity; and Step~4 bounds the advantage-target drift over visit intervals.

\noindent
\emph{Step 1: Tracking recursion.} Fix $s$ and $k\ge0$, and let $t=\tau_k(s)$. Recall that
$\mathcal F_{\tau_k(s)}$ contains the complete history up to the
beginning of this visit, including the current state $S^t=s$
and the stored policies and estimates, but not the fresh actions
or oracle sample generated at time $t$.
To separate the estimation noise from the drifting advantage target,
let $z_i^{-1}(s)=\boldsymbol{0}$ and, solely for the analysis, define
the auxiliary mean recursion
\begin{align}\label{eq:online-noise-recursion}
z_i^k(s)&=(1-\omega)z_i^{k-1}(s)
+\omega\mathbb E_{\tau_k(s)}[\widehat A_i^k(s)].
\end{align}
This recursion is identical to that of the recursively aggregated
estimator $r_i^k(s)$, except that the fresh sample is replaced by its conditional
mean along the actual policy trajectory. In particular, $z_i^k(s)$
is $\mathcal F_{\tau_k(s)}$-measurable. As before, let
$\xi_i^k(s)=\widehat A_i^k(s)-
\mathbb E_{\tau_k(s)}[\widehat A_i^k(s)]$.
Since $\mathbb E_{\tau_k(s)}[\xi_i^k(s)]=\boldsymbol{0}$ and
$\xi_i^k(s)$ is $\mathcal F_{\tau_{k+1}(s)}$-measurable,
the sequence $\{\xi_i^k(s)\}_k$ forms a martingale difference
sequence.

Subtracting the two recursions, we obtain
\begin{align}\label{eq:online-noise-corrected-recursion}
r_i^k(s)-z_i^k(s)
&=(1-\omega)(r_i^{k-1}(s)-z_i^{k-1}(s))
+\omega\xi_i^k(s).
\end{align}
Since $r_i^{-1}(s)=z_i^{-1}(s)=\boldsymbol{0}$, unrolling
\eqref{eq:online-noise-corrected-recursion} gives
\begin{align}\label{eq:key-tracking}
r_i^k(s)-z_i^k(s)
=\omega\sum_{\ell=0}^k(1-\omega)^{k-\ell}\xi_i^\ell(s).
\end{align}
Thus, the difference between the
two recursions is controlled by geometrically weighted sums of
martingale differences, thereby allowing us to apply martingale
concentration inequalities.

\smallskip
\noindent
\emph{Step 2: Martingale concentration.} We bound the local weighted sums in \eqref{eq:key-tracking}.
Fix $i,s$ and a deterministic local index $0\le k<T$.
Since the truncated visit times $\tau_\ell(s)\wedge T:=\min \{\tau_{\ell}(s), T\}$ are
nondecreasing stopping times,
$(\mathcal F_{\tau_\ell(s)\wedge T})_{\ell\ge0}$ is a  filtration.
On the event $\{\tau_k(s)<T\}$, we have
\begin{align*}
\omega\sum_{\ell=0}^k(1-\omega)^{k-\ell}\xi_i^\ell(s)
&=\sum_{\ell=0}^k
\underbrace{\mathbf1\{\tau_\ell(s)<T\}
\omega(1-\omega)^{k-\ell}\xi_i^\ell(s)}
_{=:Y_i^\ell(s)},
\end{align*}
where the summand $Y_i^\ell(s)$ is interpreted as zero whenever
$\tau_\ell(s)\ge T$. Since $\{\tau_\ell(s)<T\}$ is
$\mathcal F_{\tau_\ell(s)\wedge T}$-measurable and $\tau_\ell(s)+1\le\tau_{\ell+1}(s)\wedge T$ on $\{\tau_\ell(s)<T\}$, the increment $Y_i^\ell(s)$ is
$\mathcal F_{\tau_{\ell+1}(s)\wedge T}$-measurable.
Moreover, on $\{\tau_\ell(s)<T\}$, conditioning on
$\mathcal F_{\tau_\ell(s)\wedge T}$ coincides with conditioning
on $\mathcal F_{\tau_\ell(s)}$, under which $\xi_i^\ell(s)$
has conditional mean zero. Since $Y_i^\ell(s)$ is zero
otherwise, we have $\mathbb E_{\tau_\ell(s)\wedge T}[Y_i^\ell(s)]=\boldsymbol{0}$. Consequently, the local-time increments
$\{Y_i^\ell(s)\}_{\ell=0}^k$ form a martingale difference
sequence, and we can apply martingale concentration directly
over the deterministic local interval $[0,k]$ without
conditioning on the event $\{\tau_k(s)<T\}$.

By Lemma~\ref{lemm:conditional-variance-online}, we have
$\|Y_i^\ell(s)\|_\infty\le 4\omega A_{\max}/\zeta$. Moreover, the predictable quadratic variation
satisfies the following almost-sure bound:
\vspace{-0.1cm}
\begin{align*}
\sum_{\ell=0}^k
\mathbb E_{\tau_\ell(s)\wedge T}[(Y_i^\ell(s,a_i))^2]
&=\omega^2\sum_{\ell=0}^k
\mathbf1\{\tau_\ell(s)<T\}
(1-\omega)^{2(k-\ell)}
\mathbb E_{\tau_\ell(s)}[(\xi_i^\ell(s,a_i))^2]\\
&\!\!\!\!\!\!\!\!\!\le\omega^2\frac{A_{\max}}{\zeta}
\sum_{\ell=0}^k(1-\omega)^{2(k-\ell)}
\le\frac{\omega^2 A_{\max}}
{\zeta(1-(1-\omega)^2)}
\le\frac{\omega A_{\max}}{\zeta},
\quad \forall a_i\in\mathcal A_i.
\end{align*}

Applying the standard Freedman inequality\footnote{For a
scalar martingale difference sequence $(X_t)_{t=1}^m$ with respect
to a filtration $(\mathcal F_t)_{t=0}^m$, if $X_t\le b$ and
$\sum_{t=1}^m\mathbb E_{t-1}[X_t^2]\le v$
almost surely, then, for any $u>0$,
$\mathbb P\big(\sum_{t=1}^m X_t\ge
\sqrt{2vu}+2bu/3\big)\le e^{-u}$.}
coordinatewise to both signs of $\sum_{\ell=0}^kY_i^\ell(s)$, with logarithmic
factor $u=4\Lambda_T$, and taking a union bound over the
coordinates $a_i\in \mathcal{A}_i$, we obtain
\vspace{-0.1cm}
\begin{align*}
\Big\|\sum_{\ell=0}^kY_i^\ell(s)\Big\|_\infty
&\le\sqrt{8\omega A_{\max}\Lambda_T/\zeta}
+32\omega A_{\max}\Lambda_T/(3\zeta),
\end{align*}
except on an event of probability at most
$2A_{\max}e^{-4\Lambda_T}$. Taking a further union bound over at most
$n|\mathcal S|T$ choices of players, states, and terminal local
indices $k$ defines an event $\mathcal T_T$ of probability
at least $1-\rho/2$, since
$2nA_{\max}|\mathcal S|Te^{-4\Lambda_T}\le\rho/2$.
On $\mathcal T_T$, the above bound applies to all local
weighted sums with $\tau_k(s)<T$. Consequently, by
\eqref{eq:key-tracking}, for all $i,s$ and $0\le k<N_T(s)$, we have
\begin{align}\label{eq:online-uniform-noise}
\|r_i^k(s)-z_i^k(s)\|_\infty
&\le 32\Big(
\sqrt{\omega A_{\max}\Lambda_T/\zeta}
+\omega A_{\max}\Lambda_T/\zeta\Big).
\end{align} 

\smallskip
\noindent
\emph{Boundedness:} By \eqref{eq:estimator-formula} and $|g_i^t|\le1$, the conditional
mean of every estimator coordinate has absolute value at most two:
it is the difference of the conditional mean of $g_i^t$ given the
player's action and the unconditional mean of $g_i^t$ given
$\mathcal F_{\tau_k(s)}$. Hence, by induction in
\eqref{eq:online-noise-recursion}, $\|z_i^k(s)\|_\infty\le2$. By the oracle-bias assumption (Assumption~\ref{ass:online-one-sample-oracle}),
$\|\bar A_i^k(s)\|_\infty\le2+L_{\widehat A}\le M$.
On $\mathcal T_T$, under the small-noise condition
$\omega A_{\max}\Lambda_T/\zeta\le c_1$, with $c_1$ sufficiently
small so that $32(\sqrt{c_1}+c_1)\le1/2$,
\eqref{eq:online-uniform-noise} gives
\[
\|r_i^k(s)\|_\infty\le\|z_i^k(s)\|_\infty
+\|r_i^k(s)-z_i^k(s)\|_\infty\le5/2<M.
\]
Thus, by the triangle inequality, $\|e_i^k(s)\|_\infty\le2M$, which,
along with $\|r_i^k(s)\|_\infty\le M$, yields \eqref{eq:e-E-infinity}.

\smallskip\noindent
\emph{Step 3: General tracking and complementary-slackness identity.} 
Next, we use the auxiliary recursion \eqref{eq:online-noise-recursion}
to bound the tracking error over any local visit interval $[l,k]$ with
$0\le l\le k<N_T(s)$. Fix any $v\in\mathbb R^{|\mathcal A_i|}$
with $\|v\|_\infty\le M$. By \eqref{eq:online-noise-recursion}
and the triangle inequality, for $l\le\ell\le k$, we have
\begin{align}\label{eq:tracking-window-recursion}
\|z_i^\ell(s)-v\|_\infty
&\le(1-\omega)\|z_i^{\ell-1}(s)-v\|_\infty+\omega\|\mathbb E_{\tau_\ell(s)}[\widehat A_i^\ell(s)]-v\|_\infty.
\end{align}
Multiplying \eqref{eq:tracking-window-recursion} by
$(1-\omega)^{k-\ell}$ and summing over $\ell$, all intermediate
terms telescope, yielding 
\begin{align}\label{eq:recursive-z-v}
\|z_i^k(s)-v\|_\infty
&\le(1-\omega)^{k-l+1}\|z_i^{l-1}(s)-v\|_\infty+\omega\sum_{\ell=l}^k(1-\omega)^{k-\ell}
\|\mathbb E_{\tau_\ell(s)}[\widehat A_i^\ell(s)]-v\|_\infty\cr
&\le2M(1-\omega)^{k-l+1}+\omega\sum_{\ell=l}^k(1-\omega)^{k-\ell}
\|\mathbb E_{\tau_\ell(s)}[\widehat A_i^\ell(s)]-v\|_\infty.
\end{align}
where the second inequality follows from
$\|z_i^{l-1}(s)-v\|_\infty\le2+M\le2M$,
since $\|z_i^{l-1}(s)\|_\infty\le2$ and $\|v\|_\infty\le M$.
Now, by the triangle inequality, we have
\begin{align*}
&\|r_i^k(s)-v\|_\infty
\le\|r_i^k(s)-z_i^k(s)\|_\infty
+\|z_i^k(s)-v\|_\infty.
\end{align*}
Substituting the martingale bound \eqref{eq:online-uniform-noise}
and the bound \eqref{eq:recursive-z-v} into the above inequality
yields \eqref{eq:tracking-general-window}.

Regardless of the event $\mathcal T_T$ and the small-noise condition, the
estimator $\widehat A_i^k(s)$ always satisfies $\langle\pi_i^k(s),\widehat A_i^k(s)\rangle=0$. Thus, by the linear recursion for $r_i^k(s)$, we have
\begin{align*}
\langle\pi_i^k(s),r_i^k(s)\rangle
&=(1-\omega)\langle\pi_i^k(s),r_i^{k-1}(s)\rangle\\
&=(1-\omega)\big[
\langle\pi_i^{k-1}(s),r_i^{k-1}(s)\rangle
-\langle\Delta_i^{k-1}(s),r_i^{k-1}(s)\rangle
\big]
\end{align*}
for $k\ge1$, while the left-hand side is zero for $k=0$.
Iterating the above identity establishes
\eqref{eq:online-complementarity-identity}, with nonpositivity
following from proximal descent
(Lemma~\ref{lem:kl-projected-local-geometry}(ii)).

\smallskip\noindent
\emph{Step 4: Advantage-target drift over visit intervals.} If $\omega A_{\max}\Lambda_T/\zeta\le c_1<1$, the statistical
term in \eqref{eq:tracking-general-window} is bounded by
$64\sqrt{\omega A_{\max}\Lambda_T/\zeta}$. Now, on $\mathcal T_T$,
fix $s$ and $0\le l\le k<N_T(s)$. Since
$\|\bar A_i^k(s)\|_\infty\le2+L_{\widehat A}\le M$, we may set
$v=\bar A_i^k(s)$ in \eqref{eq:tracking-general-window}
and use the definition $e_i^k(s)=r_i^k(s)-\bar A_i^k(s)$ to obtain\vspace{-0.1cm}
\begin{align}\nonumber
\|e_i^k(s)\|_\infty
&\le 2M(1-\omega)^{k-l+1}
+64\sqrt{\omega A_{\max}\Lambda_T/\zeta}
+\omega\sum_{\ell=l}^k(1-\omega)^{k-\ell}
\|\mathbb E_{\tau_\ell(s)}[\widehat A_i^\ell(s)]
-\bar A_i^k(s)\|_\infty\cr 
&\le L_{\widehat A}+2M(1-\omega)^{k-l+1}
+64\sqrt{\omega A_{\max}\Lambda_T/\zeta}
+\omega\sum_{\ell=l}^k(1-\omega)^{k-\ell}
\|\bar A_i^\ell(s)-\bar A_i^k(s)\|_\infty,
\end{align}
where the second inequality follows from the oracle-bias assumption
and the fact that $\omega\sum_{\ell=l}^k(1-\omega)^{k-\ell}\le1$. This proves \eqref{eq:online-endpoint-tracking}.
\end{proof}

\subsection{Potential improvement under online state visits}

The following lemma establishes a lower bound on the potential improvement at each visit in terms of the policy movements, estimated advantages, and tracking errors. It further characterizes the policy updates under substantial and small stepsizes and shows how the adaptive stepsize rule, together with the dynamic control of advantage-tracking errors, allows us to establish uniform bounds on both the cumulative improvement with respect to the estimated advantages and the cumulative policy movement over any global time interval, independently of the underlying state visitations.

\begin{lemma}\label{lem:online-potential-improvement}
\noindent\textbf{(i)} Suppose Assumption~\ref{ass:alpha-potential-ergodicity} holds. Fix an arbitrary initial distribution $\mu$ and let $\beta<M$ be as in
Lemma~\ref{lem:auxiliary-potential-comparison}. Suppose
$0<\eta_i^k(s)\le\eta$ at every visit and
\begin{align}\label{eq:online-potential-absorption}
\frac{n\eta(L_{\bar A}+L_dM)}{1-\gamma}\le c_0,
\end{align}
for a sufficiently small universal constant $c_0>0$. Then, at every visit $t=\tau_k(s)$,
\begin{align}\label{eq:adaptive-score-descent}
\!\!\!\widetilde\Psi^{\pi^t}\!(\mu)-\widetilde\Psi^{\pi^{t+1}}\!(\mu) \ge\frac{d_\mu^k(s)}{2(1-\gamma)}\sum_i\langle\Delta_i^k(s),r_i^k(s)\rangle-\frac{d_\mu^k(s)}{1-\gamma}\sum_i
\left(\beta+\|e_i^k(s)\|_\infty\right)
\|\Delta_i^k(s)\|_1.
\end{align}

\smallskip\noindent
\textbf{(ii)} Suppose, in addition, that the players use the stepsize rule \eqref{eq:adaptive-stepsize}, and $L_{\widehat A}<1$. Then, on $\mathcal T_T$,
provided that $\omega A_{\max}\Lambda_T/\zeta\le c_1$,
the following inequalities hold simultaneously.
\begin{itemize}
\item At every substantial update ($\eta_i^k(s)=\eta$),
\begin{align}\label{eq:online-substantial-improvement}
\langle\Delta_i^k(s),r_i^k(s)\rangle
&\gtrsim\zeta\|\Delta_i^k(s)\|_1
+\frac{\eta\zeta^2}{1-\gamma}.
\end{align}
\item At every small update ($\eta_i^k(s)<\eta$),
\begin{align}
\|\Delta_i^k(s)\|_1
&\le\frac{\eta M\omega}{(1-\gamma)(k+2)},
&\langle\Delta_i^k(s),r_i^k(s)\rangle
&\le\frac{\eta M^2\omega}{(1-\gamma)(k+2)}.
\label{eq:online-small-movement}
\end{align}
\item Suppose that the stepsize $\eta$ satisfies
\begingroup
\let\BudgetLabel\label
\begin{equation}\label{eq:online-cumulative-absorption}
\BudgetLabel{eq:online-unified-absorption}
\frac{n\eta|\mathcal S|^2L_{\bar A}}{(1-\gamma)^2}\le c,
\end{equation}\endgroup
for a sufficiently small constant $c>0$.
Then there exist universal constants $C_0, K>0$ such that
either $\zeta\le C_0(\beta+L_e)$ or, for every initial
distribution $\mu$ and every interval   $[a,b)\!\subseteq\![0,T)$,
\begin{align}
\!\!\!\!\sum_{\substack{(s,k)\\a\le\tau_k(s)<b}}
d_\mu^k(s)\sum_i\langle\Delta_i^k(s),r_i^k(s)\rangle
&\le Kn,\qquad
\sum_{\substack{(s,k)\\a\le\tau_k(s)<b}}
d_\mu^k(s)\sum_i\|\Delta_i^k(s)\|_1\le\frac{Kn}{\zeta}.
\label{eq:online-linear-budget}
\end{align}
\end{itemize}
\end{lemma}

\begin{proof}
\emph{Part (i).} Fix an arbitrary global time $t$, and write $S^t=s$
and $N_t(s)=k$. By the definition of the visit time
$\tau_k(s)$, we have $t=\tau_k(s)$.
Moreover, by the conventions introduced
in Subsection~\ref{sec:online-notations},
$\pi_j^t(x)=\pi_j^{N_t(x)}(x)$ for every $j$ and
$x\in\mathcal S$, and hence, at the currently visited
state $s$,
\begin{equation}\label{eq:online-local-global-identification}
\pi_j^t(s)=\pi_j^k(s)\ \ \forall j,
\qquad
d_\mu^{\pi^t}(s)=d_\mu^k(s),
\qquad
\bar A_j^{\pi^t}(s)=\bar A_j^k(s)\ \ \forall j.
\end{equation}
Algorithm~\ref{alg:fully-online-general-occupancy}
updates only the policy components at $s$.
Thus, for any $j\in[n]$,
\begin{equation}\label{eq:online-global-update-identification}
\pi_j^{t+1}(s)=\pi_j^{k+1}(s),
\qquad
\pi_j^{t+1}(x)=\pi_j^t(x),
\quad x\neq s.
\end{equation}

Let $\widetilde\Psi$ be the discounted value potential
constructed in Lemma~\ref{lem:auxiliary-potential-comparison}. For each $i=0,\ldots,n$, let the intermediate global
policy profile $\widetilde\pi^{t,i}$ be obtained from
$\pi^t$ by replacing, \emph{only} at state $s$,
the policies of players $1,\ldots,i$ by their updated
policies, i.e.,
\begin{align*}
\widetilde\pi_j^{t,i}(x)
:=
\begin{cases}
\pi_j^{k+1}(s),
& x=s,\ j\le i,\\
\pi_j^k(s),
& x=s,\ j>i,\\
\pi_j^t(x),
& x\neq s,
\end{cases}
\end{align*}
where, in view of
\eqref{eq:online-local-global-identification}--%
\eqref{eq:online-global-update-identification}, we have
$\widetilde\pi^{t,0}=\pi^t$ and
$\widetilde\pi^{t,n}=\pi^{t+1}$.
Recalling the global- and local-time policy differences in
Lemma~\ref{lem:kl-projected-local-geometry} and
Corollary~\ref{corr:local-geometry}, respectively, we have
$\Delta_i^t(s)=\Delta_i^k(s)$ and $\Delta_i^t(x)=0$ for $x\ne s$. Thus, we obtain
\begin{align}
\widetilde\Psi^{\pi^t}(\mu)-\widetilde\Psi^{\pi^{t+1}}(\mu)
&=
\sum_{i=1}^n
\left[
\widetilde\Psi^{\widetilde\pi^{t,i-1}}(\mu)
-\widetilde\Psi^{\widetilde\pi^{t,i}}(\mu)
\right]\notag\\
&\ge
\sum_{i=1}^n
\left[
V_i^{\widetilde\pi^{t,i-1}}(\mu)
-V_i^{\widetilde\pi^{t,i}}(\mu)
\right]
-\frac{\beta}{1-\gamma}
\sum_{i=1}^n d_\mu^{\widetilde\pi^{t,i}}(s)
\|\Delta_i^k(s)\|_1\notag\\
&\ge
\sum_{i=1}^n
\left[
V_i^{\widetilde\pi^{t,i-1}}(\mu)
-V_i^{\widetilde\pi^{t,i}}(\mu)
\right]
-\frac{\beta}{1-\gamma}
d_\mu^k(s)\sum_{i=1}^n\|\Delta_i^k(s)\|_1\notag\\
&\quad-\frac{\beta L_d}{2(1-\gamma)}d_\mu^k(s)
\sum_{i=1}^n\|\Delta_i^k(s)\|_1
\sum_{j\le i}\|\Delta_j^k(s)\|_1\notag\\
&\ge
\sum_{i=1}^n
\left[
V_i^{\widetilde\pi^{t,i-1}}(\mu)
-V_i^{\widetilde\pi^{t,i}}(\mu)
\right]
-\frac{\beta}{1-\gamma}
d_\mu^k(s)\sum_{i=1}^n\|\Delta_i^k(s)\|_1\notag\\
&\quad-\frac{\beta L_d}{2(1-\gamma)}d_\mu^k(s)
\Big(\sum_{i=1}^n\|\Delta_i^k(s)\|_1\Big)^2,
\label{eq:online-potential-telescoping}
\end{align}
where the first inequality
follows from applying the movement-proportional comparison in Lemma~\ref{lem:auxiliary-potential-comparison}
to each pair $\widetilde\pi^{t,i-1},\widetilde\pi^{t,i}$.
The second inequality follows from the localized occupancy-sensitivity
bound \eqref{eq:online-localized-occupancy-sensitivity}, which, since
$\widetilde\pi^{t,i}$ differs from $\pi^t$ only in the policies of
players $1,\ldots,i$ at state $s$, gives
$d_\mu^{\widetilde\pi^{t,i}}(s)
\le\big(1+\frac{L_d}{2}\sum_{j\le i}\|\Delta_j^k(s)\|_1\big)d_\mu^k(s)$.
Finally, the last inequality follows by extending the inner summation
from $j\le i$ to all $j\in[n]$.

We next lower bound each unilateral value improvement in \eqref{eq:online-potential-telescoping}. By construction, $\widetilde\pi^{t,i-1}$ and $\widetilde\pi^{t,i}$
differ only in player $i$'s policy at state $s$. Hence, using the performance-difference
Lemma~\ref{lemm:performance-difference},
\begin{align}
&(1-\gamma)\left[V_i^{\widetilde\pi^{t,i-1}}(\mu)
-V_i^{\widetilde\pi^{t,i}}(\mu)\right]=d_\mu^{\widetilde\pi^{t,i}}(s)
\left\langle\Delta_i^k(s),\bar A_i^{\widetilde\pi^{t,i-1}}(s)\right\rangle\notag\\
&\quad=d_\mu^k(s)\langle\Delta_i^k(s),\bar A_i^k(s)\rangle
+d_\mu^k(s)\left\langle\Delta_i^k(s),
\bar A_i^{\widetilde\pi^{t,i-1}}(s)-\bar A_i^k(s)\right\rangle\notag\\
&\qquad+\left(d_\mu^{\widetilde\pi^{t,i}}(s)-d_\mu^k(s)\right)
\left\langle\Delta_i^k(s),
\bar A_i^{\widetilde\pi^{t,i-1}}(s)\right\rangle\notag\\
&\quad\ge d_\mu^k(s)\langle\Delta_i^k(s),\bar A_i^k(s)\rangle
-\frac{L_d(1+L_d)\!+\!L_{\bar A}}{2}\ d_\mu^k(s)
\|\Delta_i^k(s)\|_1\sum_{j\le i}\|\Delta_j^k(s)\|_1,
\label{eq:performance-shift-of-measure}
\end{align}
where the second equality follows
by expressing the occupancy measure and marginalized advantage in
terms of their values under the reference policy $\pi^t$, and the last inequality follows from H\"older's inequality applied
to the two inner products, the bound $\|\bar A_i^{\widetilde\pi^{t,i-1}}(s)\|_\infty\le 1+L_d$ in Lemma~\ref{lem:span-inner-product}, and the following two
sensitivity bounds:
\begin{align*}
&\left|d_\mu^{\widetilde\pi^{t,i}}(s)-d_\mu^k(s)\right|
\le \frac{L_d}{2}d_\mu^k(s)\sum_{j\le i}\|\Delta_j^k(s)\|_1,\qquad\left\|\bar A_i^{\widetilde\pi^{t,i-1}}(s)-\bar A_i^k(s)\right\|_\infty
\le\frac{L_{\bar A}}{2}\sum_{j<i}\|\Delta_j^k(s)\|_1,
\end{align*}
which follow from \eqref{eq:online-localized-occupancy-sensitivity}
and \eqref{eq:online-advantage-sensitivity}, respectively, since
all intermediate policy profiles differ from $\pi^t$ only at
state $s$.

Finally, by the definition of $e_i^k(s)$ and H\"older's inequality,
we have
\begin{align}\label{eq:online-advantage-inner-product}
\!\!\!\!\langle\bar A_i^k(s),\Delta_i^k(s)\rangle
=\langle\Delta_i^k(s),r_i^k(s)\rangle
-\langle\Delta_i^k(s),e_i^k(s)\rangle\ge\langle\Delta_i^k(s),r_i^k(s)\rangle
-\|e_i^k(s)\|_\infty\|\Delta_i^k(s)\|_1.
\end{align}
Combining \eqref{eq:online-potential-telescoping},
\eqref{eq:performance-shift-of-measure}, and
\eqref{eq:online-advantage-inner-product}, we obtain
\begin{align*}
&(1-\gamma)\big[\widetilde\Psi^{\pi^t}(\mu)-\widetilde\Psi^{\pi^{t+1}}(\mu)\big]\\
&\quad\ge d_\mu^k(s)\sum_i\langle\Delta_i^k(s),r_i^k(s)\rangle
-d_\mu^k(s)\sum_i
\left(\beta+\|e_i^k(s)\|_\infty\right)\|\Delta_i^k(s)\|_1\\
&\qquad-\frac{L_{\bar A}+L_d(1+L_d+\beta)}{2}
d_\mu^k(s)\Big(\sum_i\|\Delta_i^k(s)\|_1\Big)^2\\
&\quad\ge d_\mu^k(s)\sum_i\langle\Delta_i^k(s),r_i^k(s)\rangle
-d_\mu^k(s)\sum_i
\left(\beta+\|e_i^k(s)\|_\infty\right)\|\Delta_i^k(s)\|_1\\
&\qquad-n(L_{\bar A}+L_dM)d_\mu^k(s)
\sum_i\|\Delta_i^k(s)\|_1^2\\
&\quad\ge
\Big(1-\frac{n\eta(L_{\bar A}+L_dM)}{1-\gamma}\Big)
d_\mu^k(s)\sum_i\langle\Delta_i^k(s),r_i^k(s)\rangle-d_\mu^k(s)\sum_i
\left(\beta+\|e_i^k(s)\|_\infty\right)\|\Delta_i^k(s)\|_1\\
&\quad\ge\frac{d_\mu^k(s)}{2}
\sum_i\langle\Delta_i^k(s),r_i^k(s)\rangle
-d_\mu^k(s)\sum_i
\left(\beta+\|e_i^k(s)\|_\infty\right)\|\Delta_i^k(s)\|_1,
\end{align*}
where the second inequality follows from $\beta<M$,
$L_d(1+L_d)\le L_{\bar A}/2$, and Cauchy--Schwarz, the third inequality follows from Lemma~\ref{lem:kl-projected-local-geometry}(i) and
$\eta_i^k(s)\le\eta$, and the last inequality follows from
\eqref{eq:online-potential-absorption}.

\medskip\noindent
\emph{Part (ii).} Work on the event $\mathcal T_T$ under the small-noise condition
$\omega A_{\max}\Lambda_T/\zeta\le c_1$, so that
\eqref{eq:e-E-infinity} and \eqref{eq:online-endpoint-tracking} hold. Since $L_{\widehat A}<1$, we have $M<5$. Moreover, using
$L_{\bar A}=2(1+L_d)^2\ge2$, the condition
\eqref{eq:online-potential-absorption} implies
$\frac{n\eta}{1-\gamma}\le\frac{c_0}{2}$.
We next establish the three conclusions of Part (ii) in turn.

\smallskip\noindent
\emph{Step 1: Substantial updates.}
At a substantial update, we have $\eta_i^k(s)=\eta$.
Let $p=(1-\zeta)\mathbf{1}_{a_i^*}
+\frac{\zeta}{|\mathcal A_i|}\boldsymbol{1}$, where
$a_i^*\in\argmin_{a_i}r_i^k(s,a_i)$ and $\mathbf{1}_{a_i^*}$
is the unit vector corresponding to action $a_i^*$.
Then $p\in\Delta_{i,\zeta}$, and the stepsize rule
\eqref{eq:adaptive-stepsize} implies
$r_i^k(s,a_i^*)<\lambda\langle\pi_i^k(s),r_i^k(s)\rangle-C_{\mathrm{act}}\zeta$.
Thus, by the definition of $p$,
\begin{align}
\langle p,r_i^k(s)\rangle
&=(1-\zeta)r_i^k(s,a_i^*)
+\frac{\zeta}{|\mathcal A_i|}
\sum_{a_i\in\mathcal A_i}r_i^k(s,a_i)\notag\\
&=r_i^k(s,a_i^*)+\frac{\zeta}{|\mathcal A_i|}
\sum_{a_i\in\mathcal A_i}
\big(r_i^k(s,a_i)-r_i^k(s,a_i^*)\big)\notag\\
&\le r_i^k(s,a_i^*)+2M\zeta<\lambda\langle\pi_i^k(s),r_i^k(s)\rangle-(C_{\mathrm{act}}-2M)\zeta,
\label{eq:upper-bound-p}
\end{align}
where the first inequality follows from
$\|r_i^k(s)\|_\infty\le M$, and the second follows from
the stepsize rule \eqref{eq:adaptive-stepsize}.
Since $\lambda^{-1}=\eta\zeta/(1-\gamma)\le1/2$, the policy
$(1-\lambda^{-1})\pi_i^k(s)+\lambda^{-1}p$ belongs to
$\Delta_{i,\zeta}$ and is therefore feasible.
Hence, by optimality of $\pi_i^{k+1}(s)$ in
\eqref{eq:kl-projected-npg-update}, we have
\begin{align*}
&\frac{\eta}{1-\gamma}
\langle\pi_i^{k+1}(s),r_i^k(s)\rangle
+\frac12\|\Delta_i^k(s)\|_1^2\\
&\quad\le\frac{\eta}{1-\gamma}
\left\langle(1-\lambda^{-1})\pi_i^k(s)
+\lambda^{-1}p,r_i^k(s)\right\rangle
+\frac{1}{2\lambda^2}\|p-\pi_i^k(s)\|_1^2.
\end{align*}
Dropping the nonnegative proximal penalty on the left-hand side
and rearranging, we obtain
\begin{align*}
\langle\Delta_i^k(s),r_i^k(s)\rangle
&\ge\frac{1}{\lambda}
\langle\pi_i^k(s)-p,r_i^k(s)\rangle
-\frac{1-\gamma}{2\eta\lambda^2}
\|p-\pi_i^k(s)\|_1^2\\
&\ge\frac{1}{\lambda}
\left[\langle\pi_i^k(s)-p,r_i^k(s)\rangle-2\zeta\right]\\
&\ge-(1-\lambda^{-1})
\langle\pi_i^k(s),r_i^k(s)\rangle
+\frac{(C_{\mathrm{act}}-2M-2)\zeta}{\lambda},
\end{align*}
where the second inequality uses
$\lambda^{-1}=\eta\zeta/(1-\gamma)$ and
$\|p-\pi_i^k(s)\|_1\le2$, and the last one follows
from \eqref{eq:upper-bound-p}. Since $M<5$, $\lambda^{-1}\le1/2$, and
$\langle\pi_i^k(s),r_i^k(s)\rangle\le0$ by
\eqref{eq:online-complementarity-identity}, $C_{\mathrm{act}}\ge13$ gives $C_{\mathrm{act}}-2M-2\ge1$, and hence
\begin{align}\label{eq:online-substantial-complementarity}
\langle\Delta_i^k(s),r_i^k(s)\rangle
&\ge-\frac12\langle\pi_i^k(s),r_i^k(s)\rangle
+\frac{\eta\zeta^2}{1-\gamma},
\end{align}
which also implies $\langle\Delta_i^k(s),r_i^k(s)\rangle
\gtrsim\eta\zeta^2/(1-\gamma)$. On the other hand, Lemma~\ref{lem:kl-projected-local-geometry}(i)
gives $\langle\Delta_i^k(s),r_i^k(s)\rangle
\ge\|\Delta_i^k(s)\|_1^2 (1-\gamma)/\eta$.
Taking the geometric mean of these two inequalities{\color{red},} gives
$\langle\Delta_i^k(s),r_i^k(s)\rangle
\gtrsim\zeta\|\Delta_i^k(s)\|_1$. Combining these two lower bounds
establishes \eqref{eq:online-substantial-improvement}.

\smallskip\noindent
\emph{Step 2: Small updates.} Since $\eta_i^k(s)\le\eta\omega/(k+2)$ at every small update,
Lemma~\ref{lem:kl-projected-local-geometry}(ii) gives
\begin{align*}
\|\Delta_i^k(s)\|_1
&\le\frac{\eta_i^k(s)M}{1-\gamma}
\mathrel\le\frac{\eta M\omega}{(1-\gamma)(k+2)},\\
\langle\Delta_i^k(s),r_i^k(s)\rangle
&\le M\|\Delta_i^k(s)\|_1
\le\frac{\eta M^2\omega}{(1-\gamma)(k+2)},
\end{align*}
where the first inequality in the second line follows from
H\"older's inequality and $\|r_i^k(s)\|_\infty\le M$.

\smallskip\noindent
\emph{Step 3: Cumulative improvement and policy movement.}
Suppose \eqref{eq:online-cumulative-absorption} holds. If
$\zeta\le C_0(\beta+L_e)$, the first alternative in the lemma
statement holds. Henceforth, assume otherwise.
Without loss of generality, we also assume that
$\mu(s)\ge1/(2|\mathcal S|)$ for every $s$, so that
$d_\mu^k(s)\ge(1-\gamma)/(2|\mathcal S|)$.\footnote{Otherwise,
we may replace $\mu$ by $(\mu+\nu)/2$, where $\nu$ is uniform
over $\mathcal S$. By linearity of the occupancy measure in
the initial distribution, $d_\mu^k(s)\le2d_{(\mu+\nu)/2}^k(s)$,
so \eqref{eq:online-linear-budget} follows for arbitrary $\mu$
up to a factor of two.}
Fix an arbitrary global interval $[a,b)\subseteq[0,T)$ and,
unless otherwise specified, restrict all global sums over
state--visit pairs $(s,k)$ to $a\le\tau_k(s)<b$.
Summing \eqref{eq:adaptive-score-descent} over $[a,b)$ and
using the potential range bound in
Lemma~\ref{lem:auxiliary-potential-comparison} gives
\begin{align}
&2n\ge(1-\gamma)
[\widetilde\Psi^{\pi^a}(\mu)-\widetilde\Psi^{\pi^b}(\mu)]\notag\\
&\quad\ge\frac12\sum_{s,k}d_\mu^k(s)\sum_i
\langle\Delta_i^k(s),r_i^k(s)\rangle
-\sum_{s,k}d_\mu^k(s)\sum_i
(\beta+\|e_i^k(s)\|_\infty)\|\Delta_i^k(s)\|_1.
\label{eq:online-cumulative-potential-improvement}
\end{align}
We will show that, for a sufficiently large universal constant $K_0$,
\begin{align}\label{eq:online-error-movement-target}
\sum_{s,k}d_\mu^k(s)\sum_i
(\beta+\|e_i^k(s)\|_\infty)\|\Delta_i^k(s)\|_1
\le K_0 n.
\end{align}
In fact, \eqref{eq:online-error-movement-target} and
\eqref{eq:online-cumulative-potential-improvement}
directly imply the first bound in
\eqref{eq:online-linear-budget}.
To establish the second bound, we split the policy movement
into substantial and small updates and apply
\eqref{eq:online-substantial-improvement} and
\eqref{eq:online-small-movement}, respectively, to get
\begin{align}
\zeta\sum_{s,k}d_\mu^k(s)\sum_i\|\Delta_i^k(s)\|_1&=\zeta\sum_{s,k}d_\mu^k(s)
\sum_{i:\eta_i^k(s)=\eta}\|\Delta_i^k(s)\|_1
+\zeta\sum_{s,k}d_\mu^k(s)
\sum_{i:\eta_i^k(s)<\eta}\|\Delta_i^k(s)\|_1
\notag\\
&\lesssim\sum_{s,k}d_\mu^k(s)
\sum_{i:\eta_i^k(s)=\eta}
\langle\Delta_i^k(s),r_i^k(s)\rangle
+\frac{n\eta M\omega\zeta}{1-\gamma}
\sum_{s,k}\frac1{k+2}
\notag\\
&\le\sum_{s,k}d_\mu^k(s)\sum_i
\langle\Delta_i^k(s),r_i^k(s)\rangle
+\frac{n\eta M\zeta|\mathcal S|}{1-\gamma}
\notag\\
&\lesssim1+\sum_{s,k}d_\mu^k(s)\sum_i
\langle\Delta_i^k(s),r_i^k(s)\rangle,
\label{eq:online-weighted-movement}
\end{align}
where the first inequality uses $d_\mu^k(s)\le1$ for
the small updates, the second uses the nonnegativity
of the inner products
(Lemma~\ref{lem:kl-projected-local-geometry}(i))
and $\omega\sum_{k=0}^{T-1}(k+2)^{-1}
\le\omega\Lambda_T\le1$, and the last follows from
\eqref{eq:online-cumulative-absorption}, $\zeta\le1$,
and $M<5$. Together with the first bound in
\eqref{eq:online-linear-budget}, this implies the second.

The remainder of the proof is therefore devoted to establishing
\eqref{eq:online-error-movement-target}. Since $\beta+L_e<\zeta/C_0$,
applying \eqref{eq:online-endpoint-tracking} on the full local
visit interval $[l,m]$ of each state $s$ in $[a,b)$ gives
\begin{align}
\sum_{s,k}d_\mu^k(s)\sum_i
(\beta&+\|e_i^k(s)\|_\infty)\|\Delta_i^k(s)\|_1\le\frac{\zeta}{C_0}\sum_{s,k}d_\mu^k(s)x_k
+2M\sum_{s,k}d_\mu^k(s)(1-\omega)^{k-l+1}x_k\notag\\
&\qquad+\omega\sum_{s,k}d_\mu^k(s)\sum_i\|\Delta_i^k(s)\|_1
\sum_{\ell=l}^k(1-\omega)^{k-\ell}
\|\bar A_i^k(s)-\bar A_i^\ell(s)\|_\infty,
\label{eq:three-terms-potential}
\end{align}
where $x_k:=\sum_i\|\Delta_i^k(s)\|_1$ (extending $x_k=0$ for $k>m$), $l:=N_a(s)$,
and $m:=N_b(s)-1$ are defined for each corresponding
state $s$. We bound the three terms in \eqref{eq:three-terms-potential} separately below.

\smallskip\noindent
\emph{First term.} By \eqref{eq:online-weighted-movement}, we have
\begin{align}
\frac{\zeta}{C_0}\sum_{s,k}d_\mu^k(s)x_k
\lesssim\frac1{C_0}\bigg[1+\sum_{s,k}d_\mu^k(s)
\sum_i\langle\Delta_i^k(s),r_i^k(s)\rangle\bigg].
\label{eq:online-first-term}
\end{align}

\smallskip\noindent
\emph{Second term.}
At every substantial update, by
\eqref{eq:online-substantial-complementarity} and
\eqref{eq:online-complementarity-identity},
\begin{align}\label{eq:online-improvement-history}
\sum_{h<k}(1-\omega)^{k-h}
\langle\Delta_i^h(s),r_i^h(s)\rangle
=-\langle\pi_i^k(s),r_i^k(s)\rangle
\le2\langle\Delta_i^k(s),r_i^k(s)\rangle.
\end{align}
Fix $i$ and $k\in[l,m]$, and define
$a_h=(1-\omega)^{2(k-h)}
\langle\Delta_i^h(s),r_i^h(s)\rangle\ge0$
for $l\le h\le k$.
By \eqref{eq:online-improvement-history} and
$(1-\omega)^{2(h-v)}\le(1-\omega)^{h-v}$,
at every substantial update $h$ we have
$\sum_{v=l}^{h-1}a_v\le2a_h$, which implies
\[
\sqrt{a_h}\le5\Big(
\sqrt{\textstyle\sum_{v=l}^h a_v}
-\sqrt{\textstyle\sum_{v=l}^{h-1}a_v}
\Big).
\]
To exploit this telescoping inequality, we use
Lemma~\ref{lem:kl-projected-local-geometry}(i) and split
the resulting sum according to substantial and small stepsizes:
\begin{align*}
&\sum_{h=l}^k(1-\omega)^{k-h}\|\Delta_i^h(s)\|_1
\le\frac1{\sqrt{1-\gamma}}
\sum_{h=l}^k\sqrt{\eta_i^h(s)a_h}\\
&\qquad=\frac1{\sqrt{1-\gamma}}
\bigg(\sqrt{\eta}
\sum_{\substack{l\le h\le k\\\eta_i^h(s)=\eta}}\sqrt{a_h}
+\sum_{\substack{l\le h\le k\\\eta_i^h(s)<\eta}}
\sqrt{\eta_i^h(s)a_h}\bigg)
\le6\bigg(\frac{\eta}{1-\gamma}
\sum_{h=l}^k a_h\bigg)^{1/2},
\end{align*}
where the first inequality follows from
Lemma~\ref{lem:kl-projected-local-geometry}(i), and the last
inequality uses the preceding telescoping bound for the sum
over substantial stepsizes and Cauchy--Schwarz for the sum
over small stepsizes, together with
$\sum_{h=l}^k\eta_i^h(s)\mathbf1\{\eta_i^h(s)<\eta\}
\le\eta\omega\Lambda_T\le\eta$.
Summing over players and applying Cauchy--Schwarz yields
\begin{align}
\bigg(\sum_{h=l}^k(1-\omega)^{k-h}x_h\bigg)^2
&\lesssim\frac{n\eta}{1-\gamma}
\sum_{h=l}^k(1-\omega)^{2(k-h)}
\sum_i\langle\Delta_i^h(s),r_i^h(s)\rangle\cr
&\le\frac{n\eta M}{1-\gamma}
\sum_{h=l}^k(1-\omega)^{k-h}x_h,
\label{eq:online-discounted-movement-square}
\end{align}
where the second inequality follows from H\"older's inequality,
$\|r_i^h(s)\|_\infty\le M$, and
$(1-\omega)^{2(k-h)}\le(1-\omega)^{k-h}$.
Canceling the common term when nonzero gives
$\sum_{h=l}^k(1-\omega)^{k-h}x_h
\lesssim n\eta M/(1-\gamma)$. Consequently, rearranging the geometric sums gives
\begin{align}
2M\sum_{k=l}^m(1-\omega)^{k-l}x_k
&\le4M\sum_{k=l}^{\infty}\omega(1-\omega)^{k-l}
\sum_{h=l}^k(1-\omega)^{k-h}x_h\notag\\
&\le4M\max_{l\le k\le m}
\sum_{h=l}^k(1-\omega)^{k-h}x_h
\lesssim\frac{n\eta M^2}{1-\gamma},
\label{eq:online-forward-movement}
\end{align}
where the second inequality follows because the outer weights
sum to one and the inner sum is nonincreasing for $k\ge m$.
Using $d_\mu^k(s)\le1$ and summing over states gives
\begin{align}
2M\sum_{s,k}d_\mu^k(s)(1-\omega)^{k-l+1}x_k
\lesssim\frac{n\eta M^2|\mathcal S|}{1-\gamma}
\lesssim c,
\label{eq:online-second-term}
\end{align}
where the last inequality follows from
\eqref{eq:online-cumulative-absorption} and $M<5$.

\smallskip\noindent
\emph{Third term.}
Telescoping the endpoint advantage differences, we obtain
\begin{align}
&\omega\sum_{s,k}d_\mu^k(s)
\sum_i\|\Delta_i^k(s)\|_1
\sum_{\ell=l}^k(1-\omega)^{k-\ell}
\|\bar A_i^k(s)-\bar A_i^\ell(s)\|_\infty
\notag\\
&\qquad\le\omega\sum_{s,k}x_k
\sum_{\ell=l}^k(1-\omega)^{k-\ell}
\sum_{t=\tau_\ell(s)}^{\tau_k(s)-1}
\max_i\|\bar A_i^{\pi^{t+1}}(s)
-\bar A_i^{\pi^t}(s)\|_\infty
\notag\\
&\qquad\le\sum_{s,k}x_k
\sum_{h=l}^{k-1}(1-\omega)^{k-h}
\sum_{t=\tau_h(s)}^{\tau_{h+1}(s)-1}
\max_i\|\bar A_i^{\pi^{t+1}}(s)
-\bar A_i^{\pi^t}(s)\|_\infty,
\label{eq:online-weighted-endpoint-drift}
\end{align}
where the first inequality uses $d_\mu^k(s)\le1$, and
the second follows by grouping the updates into intervisit
intervals, interchanging the sums, and using
$\omega\sum_{\ell=l}^h(1-\omega)^{k-\ell}
\le(1-\omega)^{k-h}$. By extracting the initial summand $t=\tau_h(s)$ from each
intervisit interval and applying
\eqref{eq:online-advantage-sensitivity} to it, we obtain
\begin{align}
&\sum_{s,k}x_k
\sum_{h=l}^{k-1}(1-\omega)^{k-h}
\sum_{t=\tau_h(s)}^{\tau_{h+1}(s)-1}
\max_i\|\bar A_i^{\pi^{t+1}}(s)
-\bar A_i^{\pi^t}(s)\|_\infty
\notag\\
&\le\frac{L_{\bar A}}2
\sum_{s,k}x_k\sum_{h=l}^{k-1}(1-\omega)^{k-h}x_h
\notag\\
&\quad+
\sum_s\sum_{h=l}^{m-1}
\bigg(\sum_{k=h+1}^m(1-\omega)^{k-h}x_k\bigg)
\sum_{t=\tau_h(s)+1}^{\tau_{h+1}(s)-1}
\max_i\|\bar A_i^{\pi^{t+1}}(s)
-\bar A_i^{\pi^t}(s)\|_\infty
\notag\\
&\lesssim\frac{n\eta L_{\bar A}}{1-\gamma}
\sum_{s,k}\sum_i
\langle\Delta_i^k(s),r_i^k(s)\rangle+\frac{n\eta M}{1-\gamma}
\sum_s\sum_{h=l}^{m-1}
\sum_{t=\tau_h(s)+1}^{\tau_{h+1}(s)-1}
\max_i\|\bar A_i^{\pi^{t+1}}(s)
-\bar A_i^{\pi^t}(s)\|_\infty,
\label{eq:online-cross-state-tracking}
\end{align}
where the first inequality also interchanges the sums
over $k$ and $h$ in the remaining contribution.
For the second inequality, expanding consecutive discounted
squares and applying \eqref{eq:online-discounted-movement-square}
gives
\begin{align}\label{eq:x-delta-x}
\sum_{k=l}^m x_k
\sum_{h=l}^{k-1}(1-\omega)^{k-h}x_h&\le\frac{\omega(2-\omega)}2
\sum_{k=l}^{\infty}
\bigg(\sum_{h=l}^k(1-\omega)^{k-h}x_h\bigg)^2\cr 
&\lesssim\frac{n\eta}{1-\gamma}
\sum_{k=l}^m\sum_i
\langle\Delta_i^k(s),r_i^k(s)\rangle,
\end{align}
while the second term uses
$\sum_{k=h+1}^m(1-\omega)^{k-h}x_k
\lesssim n\eta M/(1-\gamma)$ by
\eqref{eq:online-forward-movement} applied on $[h+1,m]$.

Finally, reindexing the intervening updates as
$t=\tau_k(x)$ and applying
\eqref{eq:online-nonlocal-advantage-sensitivity} gives
\begin{align}
&\sum_s\sum_{h=l}^{m-1}
\sum_{t=\tau_h(s)+1}^{\tau_{h+1}(s)-1}
\max_i\|\bar A_i^{\pi^{t+1}}(s)
-\bar A_i^{\pi^t}(s)\|_\infty
\le\sum_{x,k}\sum_{s\ne x}
\max_i\|\bar A_i^{\pi^{\tau_k(x)+1}}(s)
-\bar A_i^{\pi^{\tau_k(x)}}(s)\|_\infty
\notag\\
&\le(|\mathcal S|-1)\sum_{x,k}\bigg[
L_d\sum_i\big|\langle\Delta_i^k(x),\bar A_i^k(x)\rangle\big|
+8\alpha(1+L_d)x_k+\frac{L_dL_{\bar A}}4x_k^2
\bigg]
\notag\\
&\lesssim(|\mathcal S|-1)(1+L_d)
\sum_{x,k}\sum_i\Big[
\langle\Delta_i^k(x),r_i^k(x)\rangle
+(\beta+\|e_i^k(x)\|_\infty)
\|\Delta_i^k(x)\|_1\Big].
\label{eq:online-nonlocal-sum}
\end{align}
The first inequality follows since, for each fixed $s$,
the intervisit intervals are disjoint and their interiors
contain only updates at states $x\ne s$.
The second follows from
\eqref{eq:online-nonlocal-advantage-sensitivity},
whose right-hand side is independent of $s$.
The last inequality follows from
\eqref{eq:online-advantage-inner-product}, $\alpha\le\beta$, the nonnegativity of
$\langle\Delta_i^k(s),r_i^k(s)\rangle$, and
$L_{\bar A}x_k^2\le c_0\sum_i
\langle\Delta_i^k(x),r_i^k(x)\rangle$, which follows by Lemma~\ref{lem:kl-projected-local-geometry}(i)
and \eqref{eq:online-potential-absorption}.

Substituting \eqref{eq:online-nonlocal-sum} into
\eqref{eq:online-cross-state-tracking} and the resulting
bound into \eqref{eq:online-weighted-endpoint-drift},
and using $d_\mu^k(s)\ge(1-\gamma)/(2|\mathcal S|)$,
$M<5$, $L_{\bar A}=2(1+L_d)^2$, and
\eqref{eq:online-cumulative-absorption}, we obtain
\begin{align}
&\omega\sum_{s,k}d_\mu^k(s)
\sum_i\|\Delta_i^k(s)\|_1
\sum_{\ell=l}^k(1-\omega)^{k-\ell}
\|\bar A_i^k(s)-\bar A_i^\ell(s)\|_\infty
\notag\\
&\quad\lesssim c\sum_{s,k}d_\mu^k(s)\sum_i\Big[
\langle\Delta_i^k(s),r_i^k(s)\rangle
+(\beta+\|e_i^k(s)\|_\infty)
\|\Delta_i^k(s)\|_1\Big].
\label{eq:online-third-term}
\end{align}

\smallskip\noindent
\emph{Putting everything together.}
Substituting \eqref{eq:online-first-term},
\eqref{eq:online-second-term}, and
\eqref{eq:online-third-term} into
\eqref{eq:three-terms-potential} and using
\eqref{eq:online-cumulative-potential-improvement},
we obtain
\begin{align*}
\sum_{s,k}d_\mu^k(s)\sum_i
(\beta+\|e_i^k(s)\|_\infty)\|\Delta_i^k(s)\|_1\lesssim n+(C_0^{-1}\!+\!c)\!
\sum_{s,k}d_\mu^k(s)\sum_i
(\beta+\|e_i^k(s)\|_\infty)\|\Delta_i^k(s)\|_1.
\end{align*}
Choosing $C_0$ sufficiently large and $c$ sufficiently
small, we absorb the second term into the left-hand side,
establishing \eqref{eq:online-error-movement-target}
and hence \eqref{eq:online-linear-budget}, completing
the proof.
\end{proof}

\subsection{A delayed NE-gap certificate}

The following lemma connects the global NE gap to quantities
that can be controlled locally at each state. Specifically, we
bound the NE gap in terms of each player's duality gap and
tracking error at the most recent visit to each state, together
with the subsequent drift in that player's advantage. The latter
term accounts for the fact that, although the policy at a given
state remains unchanged between consecutive visits, its
advantage may vary as players update their policies at other
states. Moreover, by exploiting the cumulative improvement and
policy movement bounds established in
Lemma~\ref{lem:online-potential-improvement}, we show that the
cumulative contribution of the local certificates, summed over
all players and states, beyond an $O(\zeta)$ tolerance is
uniformly bounded over any global time interval. This tolerance
accounts for the approximation error introduced by enforcing
exploration through policy truncation.

\begin{lemma}\label{lem:online-ne-gap}
At every visit $t=\tau_k(s)$, define for each player $i$
\begin{align*}
f_i^k(s):=G\big(\pi_i^k(s),r_i^k(s)\big)
+2\|e_i^k(s)\|_\infty.
\end{align*}

\noindent\textbf{(i)} At every global time $t$ with
$N_t(s)\ge1$ for all $s\in\mathcal S$, we have
\begin{equation*}
(1-\gamma)\operatorname{Gap}(\pi^t)
\le\max_{i,s}\left\{
f_i^{N_t(s)-1}(s)+2
\|\bar A_i^{\pi^t}(s)
-\bar A_i^{N_t(s)-1}(s)\|_\infty
\right\}.
\end{equation*}

\smallskip\noindent
\textbf{(ii)} Suppose the conditions of
Lemma~\ref{lem:online-potential-improvement}(ii) hold,
including \eqref{eq:online-cumulative-absorption}, and
$\zeta>C_0(\beta+L_e)$, where $C_0$ is as in that lemma.
Then, on $\mathcal T_T$, for a sufficiently large
universal constant $C>0$,
\begin{align}\label{eq:online-certificate-budget}
\sum_{s,k}\sum_i\big(f_i^k(s)-C\zeta\big)_+
&\lesssim\frac{n|\mathcal S|}{\eta\omega\zeta}.
\end{align}
\end{lemma}
\begin{proof}
\emph{Part (i).}
By the performance-difference lemma, we have
\begin{align*}
(1-\gamma)&\operatorname{Gap}(\pi^t)
=\max_i\sup_{\pi_i'\in\Pi_i}
\sum_s d_\mu^{(\pi_i',\pi_{-i}^t)}(s)
\big\langle\pi_i^t(s)-\pi_i'(s),
\bar A_i^{\pi^t}(s)\big\rangle\\
&\le\max_{i,s}\max_{p\in\Delta_i}
\big\langle\pi_i^t(s)-p,\bar A_i^{\pi^t}(s)\big\rangle=\max_{i,s}G\big(\pi_i^t(s),\bar A_i^{\pi^t}(s)\big)\\
&\le\max_{i,s}\Big\{
G\big(\pi_i^{N_t(s)}(s),r_i^{N_t(s)-1}(s)\big)
+2\|\bar A_i^{\pi^t}(s)-r_i^{N_t(s)-1}(s)\|_\infty
\Big\}\\
&\le\max_{i,s}\Big\{
G\big(\pi_i^{N_t(s)-1}(s),r_i^{N_t(s)-1}(s)\big)
+2\|e_i^{N_t(s)-1}(s)\|_\infty+2\|\bar A_i^{\pi^t}(s)
-\bar A_i^{N_t(s)-1}(s)\|_\infty
\Big\}\\
&=\max_{i,s}\Big\{
f_i^{N_t(s)-1}(s)
+2\|\bar A_i^{\pi^t}(s)
-\bar A_i^{N_t(s)-1}(s)\|_\infty
\Big\}.
\end{align*}
The first inequality follows since the discounted occupancy
measure under any unilateral deviation is a probability
distribution, and the subsequent equality follows from
the definition of $G$ in \eqref{eq:primal-dual-gap}. The second inequality uses $\pi_i^t(s)=\pi_i^{N_t(s)}(s)$
and the fact that, for any $q\in\Delta_i$ and score vectors
$r_i,r'_i$, we have $G(q,r_i)-G(q,r'_i)
\le\max_{p\in\Delta_i}\langle q-p,r_i-r'_i\rangle
\le2\|r_i-r'_i\|_\infty$. Finally, the last inequality follows from the
triangle inequality, the definition of $e_i^k(s)$, and
Lemma~\ref{lem:kl-projected-local-geometry}(i), which gives
\begin{align*}
G\big(\pi_i^{k+1}(s),r_i^k(s)\big)
&=G\big(\pi_i^k(s),r_i^k(s)\big)
-\langle\Delta_i^k(s),r_i^k(s)\rangle
\le G\big(\pi_i^k(s),r_i^k(s)\big).
\end{align*}

\smallskip\noindent
\emph{Part (ii).}
Work on the event $\mathcal T_T$. At substantial updates, we have
\begin{align*}
G\big(\pi_i^k(s),r_i^k(s)\big)
&=\max_{p\in\Delta_i}
\langle\pi_i^k(s)-p,r_i^k(s)\rangle\cr 
&\le 2M\zeta+
\max_{p\in\Delta_{i,\zeta}}
\langle\pi_i^k(s)-p,r_i^k(s)\rangle\\
&=2M\zeta+
\max_{p\in\Delta_{i,\zeta}}
\langle\pi_i^{k+1}(s)-p,r_i^k(s)\rangle+\langle\Delta_i^k(s),r_i^k(s)\rangle\\
&\le 2M\zeta+
\Big(\frac{2(1-\gamma)}{\eta}+M\Big)
\|\Delta_i^k(s)\|_1\cr 
&\le 2M\zeta+
\frac{3(1-\gamma)}{\eta}\|\Delta_i^k(s)\|_1,
\end{align*}
where the first inequality follows from $\|r_i^k(s)\|_\infty\le M$
by \eqref{eq:e-E-infinity} and the fact that mixing any
$p\in\Delta_i$ with the uniform policy with weight $\zeta$
makes it feasible in $\Delta_{i,\zeta}$ while changing its
score by at most $2M\zeta$. The second inequality follows from
Lemma~\ref{lem:kl-projected-local-geometry}(iii) and
H\"older's inequality with $\|r_i^k(s)\|_\infty\le M$.
The last inequality follows from
\eqref{eq:online-potential-absorption} and $M<5$.

At small updates, we have
\begin{align}\nonumber
G\big(\pi_i^k(s),r_i^k(s)\big)
&\le-\min_{a_i}r_i^k(s,a_i)
=G\big(\lambda\pi_i^k(s),r_i^k(s)\big)
-\lambda\langle\pi_i^k(s),r_i^k(s)\rangle\cr
&\le C_{\mathrm{act}}\zeta
\Big(1+\min\big\{H_{\mathrm{hit}}k/T,1\big\}\Big)
-\lambda\langle\pi_i^k(s),r_i^k(s)\rangle\cr
&\le 2C_{\mathrm{act}}\zeta
-\frac{1-\gamma}{\eta\zeta}
\langle\pi_i^k(s),r_i^k(s)\rangle,
\end{align}
where the first inequality follows from
\eqref{eq:online-complementarity-identity} and the second from
the stepsize rule \eqref{eq:adaptive-stepsize}.
Combining both cases and using $C_{\mathrm{act}}\ge M$
and $\langle\pi_i^k(s),r_i^k(s)\rangle\le0$, we obtain,
at \emph{every} update,
\begin{align}\label{eq:online-local-score}
G\big(\pi_i^k(s),r_i^k(s)\big)
&\le 2C_{\mathrm{act}}\zeta
+\frac{3(1-\gamma)}{\eta}\|\Delta_i^k(s)\|_1
-\frac{1-\gamma}{\eta\zeta}
\langle\pi_i^k(s),r_i^k(s)\rangle.
\end{align}

Since $L_e<\zeta/C_0$, choosing
$C\ge2C_{\mathrm{act}}+2/C_0$ ensures that
$C\zeta\ge2C_{\mathrm{act}}\zeta+2L_e$.
Thus, by the definition of $f_i^k(s)$ and
\eqref{eq:online-local-score}, we have
\begin{align}\label{eq:online-local-certificate}
\big(f_i^k(s)-C\zeta\big)_+
&\le\big(G(\pi_i^k(s),r_i^k(s))
-2C_{\mathrm{act}}\zeta\big)_+
+2\big(\|e_i^k(s)\|_\infty-L_e\big)_+\notag\\
&\le\frac{3(1-\gamma)}{\eta}
\|\Delta_i^k(s)\|_1
-\frac{1-\gamma}{\eta\zeta}
\langle\pi_i^k(s),r_i^k(s)\rangle
+2\big(\|e_i^k(s)\|_\infty-L_e\big)_+,
\end{align}
where the first inequality uses $(a+b)_+\le (a)_++(b)_+$
and the second uses
$\langle\pi_i^k(s),r_i^k(s)\rangle\le0$.

Now, to bound the cumulative contributions of the three terms in \eqref{eq:online-local-certificate},
taking $\mu$ to be the uniform distribution over $\mathcal S$
in \eqref{eq:online-linear-budget} and using
$d_\mu^k(s)\ge(1-\gamma)/|\mathcal S|$, we obtain
\begin{align}\label{eq:online-unweighted-movement}
\sum_{s,k}\sum_i\langle\Delta_i^k(s),r_i^k(s)\rangle
&\lesssim\frac{n|\mathcal S|}{1-\gamma},
\qquad
\sum_{s,k}\sum_i\|\Delta_i^k(s)\|_1
\lesssim\frac{n|\mathcal S|}{(1-\gamma)\zeta}.
\end{align}
Moreover, summing \eqref{eq:online-complementarity-identity}
and interchanging the order of summation gives
\begin{align}\label{eq:inner-product-NE-gap}
-\sum_{s,k}\sum_i\langle\pi_i^k(s),r_i^k(s)\rangle
&=\sum_{s,k}\sum_{\ell<k}(1-\omega)^{k-\ell}
\sum_i\langle\Delta_i^\ell(s),r_i^\ell(s)\rangle\cr
&=\sum_{s,\ell}
\bigg(\sum_{k=\ell+1}^{N_T(s)-1}(1-\omega)^{k-\ell}\bigg)
\sum_i\langle\Delta_i^\ell(s),r_i^\ell(s)\rangle\cr
&\le\frac1\omega\sum_{s,k}\sum_i
\langle\Delta_i^k(s),r_i^k(s)\rangle
\lesssim\frac{n|\mathcal S|}{(1-\gamma)\omega},
\end{align}
where the first inequality follows from the nonnegativity
of the inner products and geometric summation,
$\sum_{k=\ell+1}^{N_T(s)-1}(1-\omega)^{k-\ell}
\le(1-\omega)/\omega\le1/\omega$,
and the last follows from
\eqref{eq:online-unweighted-movement}.

Finally, applying \eqref{eq:online-endpoint-tracking} with
$l=0$, telescoping the endpoint advantage differences as in
\eqref{eq:online-weighted-endpoint-drift}, and interchanging
the sums gives
\begin{align}
&\sum_{s,k}\sum_i\big(\|e_i^k(s)\|_\infty-L_e\big)_+\notag\\
&\le\frac{2Mn|\mathcal S|}{\omega}
+\sum_s\sum_i\sum_{h=0}^{N_T(s)-2}
\bigg(\sum_{k=h+1}^{N_T(s)-1}(1-\omega)^{k-h}\bigg)
\sum_{t=\tau_h(s)}^{\tau_{h+1}(s)-1}\|\bar A_i^{\pi^{t+1}}(s)
-\bar A_i^{\pi^t}(s)\|_\infty\notag\\
&\le\frac{2Mn|\mathcal S|}{\omega}
+\frac1\omega\sum_s\sum_i \sum_{t=0}^{T-1}
\|\bar A_i^{\pi^{t+1}}(s)
-\bar A_i^{\pi^t}(s)\|_\infty\notag\\
&\le\frac{2Mn|\mathcal S|}{\omega}
+\frac{L_{\bar A}}{2\omega}
\sum_s\sum_i\sum_{x,k}\sum_j
\|\Delta_j^k(x)\|_1\notag\\
&=\frac{2Mn|\mathcal S|}{\omega}
+\frac{n|\mathcal S|L_{\bar A}}{2\omega}
\sum_{x,k}\sum_j\|\Delta_j^k(x)\|_1
\lesssim\frac{n|\mathcal S|}{\eta\omega\zeta},
\label{eq:online-tracking-excess-sum}
\end{align}
where the second inequality follows from geometric summation
and the disjointness of the intervisit intervals for each
fixed state $s$. The third follows from
\eqref{eq:online-advantage-sensitivity} and the one-to-one
correspondence between global times $t$ and state--visit
pairs $(x,k)$, noting that only the policy at $x$ changes
at $t=\tau_k(x)$. The subsequent equality holds because
the summand is independent of $s$ and $i$. Finally, the
last inequality follows from \eqref{eq:online-unweighted-movement}
and the bound $n\eta|\mathcal S|L_{\bar A}/(1-\gamma)\le c$
implied by \eqref{eq:online-cumulative-absorption}.

Summing \eqref{eq:online-local-certificate} over all
players and state--visit pairs and substituting the bounds \eqref{eq:online-unweighted-movement}, \eqref{eq:inner-product-NE-gap}, and \eqref{eq:online-tracking-excess-sum},
we obtain
\begin{align*}
\sum_{s,k}\sum_i\big(f_i^k(s)-C\zeta\big)_+
\lesssim
\frac{1-\gamma}{\eta}
\frac{n|\mathcal S|}{(1-\gamma)\zeta}
+\frac{1-\gamma}{\eta\zeta}
\frac{n|\mathcal S|}{(1-\gamma)\omega}
+\frac{n|\mathcal S|}{\eta\omega\zeta}\lesssim\frac{n|\mathcal S|}{\eta\omega\zeta},
\end{align*}
establishing \eqref{eq:online-certificate-budget} and
completing the proof.
\end{proof}

\subsection{Frozen-policy visitation}

The preceding lemmas establish cumulative improvement and tracking guarantees in terms of local state visits. To translate these guarantees into global-time convergence bounds, we need to ensure that every state is visited sufficiently often. However, Assumption~\ref{ass:alpha-potential-ergodicity} guarantees accessibility from the current state under a policy profile that may arise only later in the window, whereas the policies generated by Algorithm~\ref{alg:fully-online-general-occupancy} evolve along the continuing trajectory. The key insight is that every state must be visited sufficiently often unless the policy changes substantially. By coupling the actual trajectory with its frozen-policy counterpart over successive windows, we show that, with  constant conditional probability, each window either contains a visit to the target state or incurs substantial policy movement. Thus, Lemma~\ref{lem:online-potential-improvement} controls the resulting visitation deficit.

\begin{lemma}\label{lem:online-frozen-visitation}
Suppose Assumption~\ref{ass:alpha-potential-ergodicity} holds.
Fix a global interval $[a,b)\subseteq[0,T)$ and
$\varepsilon\in(0,1)$. Then, conditionally on $\mathcal F_a$,
with probability at least $1-\varepsilon$, simultaneously
for every $s\in\mathcal S$, we have
\begin{align}\label{eq:online-interval-visitation}
N_b(s)-N_a(s)
&\ge\frac{b-a}{16H_{\mathrm{hit}}}
-\log\frac{4|\mathcal S|}{\varepsilon}-8\delta_P H_{\mathrm{hit}}
\sum_{t=a}^{b-1}\sum_i
\|\pi_i^{t+1}(S^t)-\pi_i^t(S^t)\|_1.
\end{align}
\end{lemma}
\begin{proof} \emph{Step 1: Frozen-policy coupling.}
If the policy is fixed, the state process evolves as a
time-homogeneous Markov chain. Fix a target state $s$ and write
$B:=\lfloor2H_{\mathrm{hit}}\rfloor$. By
Assumption~\ref{ass:alpha-potential-ergodicity}, for every $t$,
there exists $u\in[t,t+B)$ such that, by Markov's inequality,
the time-homogeneous Markov chain with transition kernel
$\bar P^{\pi^u}$ starting from $S^t$ misses $s$ at times
$0,\ldots,B$ with probability at most
$H_{\mathrm{hit}}/(B+1)\leq 1/2$.
However, since $\pi^u$ may depend on future observations, it
need not be $\mathcal F_t$-measurable, which prevents us from
applying the conditional coupling argument below directly
to $\pi^u$. Instead, we first transfer the above guarantee
to the $\mathcal F_t$-measurable policy $\pi^t$.
To this end, let $q_t$ denote the probability that the Markov
chain with transition kernel $\bar P^{\pi^t}$ starting from
$S^t$ misses $s$ at times $0,\ldots,B$.
For each realization of $\pi^t$ and $\pi^u$, maximally
coupling the two corresponding time-homogeneous Markov chains
until separation gives
\begin{align}\label{eq:online-frozen-policy-comparison}
q_t
&\le \mathbb P\left(
\bar P^{\pi^u}\text{ misses }s\text{ at times }0,\ldots,B
\,\middle|\,\text{initial state }S^t
\right)\notag\\
&\quad+\mathbb P\left(
\bar P^{\pi^t}\text{ and }\bar P^{\pi^u}
\text{ separate within }B\text{ steps}
\,\middle|\,\text{initial state }S^t
\right)\notag\\
&\le \frac{H_{\mathrm{hit}}}{B+1}
+B\max_x\left\|
\bar P^{\pi^u}(\cdot\mid x)
-\bar P^{\pi^t}(\cdot\mid x)
\right\|_{\mathrm{TV}},
\end{align}
where the second inequality follows from Markov's inequality
and a union bound over the $B$ possible first separation
times under maximal coupling.

Next, observe that the policies generated by
Algorithm~\ref{alg:fully-online-general-occupancy} are
time-varying and adapted to the history, so the hitting-time
assumption cannot be applied directly to the actual trajectory. To transfer this guarantee to the actual dynamics, fix a
global time $t$ and condition on $\mathcal F_t$. Couple
the actual trajectory during the next
$B$ steps with an auxiliary
trajectory that starts from the same state $S^t$ but evolves
under the policy profile $\pi^t$ frozen at time $t$.
The coupling is constructed recursively as follows.
Whenever the two trajectories have followed the same state
sequence through time $t+r$ and their common state is $x$ at that time,
we maximally couple their conditional next-state distributions
$\bar P^{\pi^{t+r}}(\cdot\mid x)$ and
$\bar P^{\pi^t}(\cdot\mid x)$, respectively. Hence, by maximal
coupling, the conditional probability of separation at the
next step is exactly
$\|\bar P^{\pi^{t+r}}(\cdot\mid x)
-\bar P^{\pi^t}(\cdot\mid x)\|_{\mathrm{TV}}$.
After the first separation, the two trajectories may evolve
independently according to their respective dynamics.

\smallskip\noindent
\emph{Step 2: Controlling the separation probability.}
To bound the conditional probability of separation at the next
step, note that for any $x\in\mathcal S$,
\eqref{eq:online-localized-transition-sensitivity} gives
\begin{align}\label{eq:online-coupled-transition-tv}
\Big\|
\bar P^{\pi^{t+r}}(\cdot\mid x)
-\bar P^{\pi^t}(\cdot\mid x)
\Big\|_{\mathrm{TV}}
&\le\delta_P\sum_i
\|\pi_i^{t+r}(x)-\pi_i^t(x)\|_{\mathrm{TV}}\notag\\
&\le\frac{\delta_P}{2}
\sum_{\tau=t}^{t+r-1}\sum_i
\|\pi_i^{\tau+1}(x)-\pi_i^\tau(x)\|_1\cr 
&\le\frac{\delta_P}{2}
\sum_{\tau=t}^{t+r-1}\sum_i
\|\pi_i^{\tau+1}(S^\tau)-\pi_i^\tau(S^\tau)\|_1,
\end{align}
where the second inequality follows from the triangle inequality,
and the third follows since the policy changes only at the
visited state, i.e., $\pi_i^{\tau+1}(x)=\pi_i^\tau(x)$
unless $S^\tau=x$. Thus, to control the probability of separation in terms of the actual policy movement, for
$0\le r\le B+1$, define
\begin{align*}
Z_{t,r}:=\delta_P H_{\mathrm{hit}}
\sum_{\tau=t}^{t+r-1}\sum_i
\|\pi_i^{\tau+1}(S^\tau)-\pi_i^\tau(S^\tau)\|_1.
\end{align*}
By \eqref{eq:online-coupled-transition-tv}, whenever
$Z_{t,r}\le 1/8$, the conditional probability of separation
at the next step is at most
$Z_{t,r}/B
\le 1/(8B)$. Therefore, summing over the possible first separation times
and using the tower property together with the maximal-coupling
identity, we can write
\begin{align}
&\mathbb P_t
\Bigg(
\begin{array}{c}
\text{the actual and frozen state trajectories separate}\\
\text{within the next }B
\text{ steps and }Z_{t,B}\le1/8
\end{array}
\Bigg)\notag\\
&\qquad=\sum_{r=0}^{B-1}
\mathbb P_t
\Bigg(
\begin{array}{c}
\text{the two state trajectories agree through time }t+r\\
\text{and separate at time }t+r+1,\text{ and }
Z_{t,B}\le1/8
\end{array}
\Bigg)\notag\\
&\qquad\le\sum_{r=0}^{B-1}
\mathbb P_t
\Bigg(
\begin{array}{c}
\text{the two state trajectories agree through time }t+r\\
\text{and separate at time }t+r+1,\text{ and }Z_{t,r}\le1/8
\end{array}
\Bigg)\notag\\
&\qquad=\sum_{r=0}^{B-1}
\mathbb E_t\!\Bigg[
\mathbf1\!\left\{
\begin{array}{@{}c@{}}
\text{the two state trajectories agree}\\
\text{through time }t+r \text{ and }Z_{t,r}\le1/8
\end{array}
\right\}\!
\left\|
\bar P^{\pi^{t+r}}(\cdot\mid S^{t+r})
-\bar P^{\pi^t}(\cdot\mid S^{t+r})
\right\|_{\mathrm{TV}}
\Bigg]\notag\\
&\qquad\le\sum_{r=0}^{B-1}
\mathbb E_t
\Bigg[
\mathbf1
\left\{
\begin{array}{c}
\text{the two state trajectories agree}\\
\text{through time $t+r$ and }Z_{t,r}\le1/8
\end{array}
\right\}\frac{Z_{t,r}}{B}
\Bigg]\le\sum_{r=0}^{B-1}\frac1{8B}
\le\frac18,
\label{eq:online-coupling-separation-window}
\end{align}
where the first equality partitions the separation event
according to the first separation time, and the first
inequality follows from the monotonicity of $Z_{t,r}$ in $r$.
The second equality follows by conditioning on the joint
history through time $t+r$, with respect to which the event
inside the indicator is measurable.\footnote{Indeed, denoting
this event by $A$, separation at time $t+r+1$ by $D$, and
the joint history through time $t+r$ by $\mathcal G_{t+r}$,
the tower property and the $\mathcal G_{t+r}$-measurability
of $A$ give $\mathbb P_t(A\cap D)
=\mathbb E_t\!\left[
\mathbb E[\mathbf1_A\mathbf1_D\mid\mathcal G_{t+r}]
\right]
=\mathbb E_t\!\left[
\mathbf1_A\mathbb P(D\mid\mathcal G_{t+r})
\right].$}
On this event, both chains are at $S^{t+r}$, and by maximal
coupling, the conditional probability of separation at the
next step equals the total variation distance between their
respective transition distributions.
The subsequent inequality follows by applying
\eqref{eq:online-coupled-transition-tv} at $x=S^{t+r}$
and using the definition of $Z_{t,r}$ and the fact that $B\le 2H_{\mathrm{hit}}$.
Finally, on the event inside the indicator, $Z_{t,r}\le 1/8$,
so the integrand is bounded by $1/(8B)$.

We now return to \eqref{eq:online-frozen-policy-comparison}.
Applying \eqref{eq:online-coupled-transition-tv} with $r=u-t$
and using the monotonicity of $Z_{t,r}$ in $r$,
\begin{align*}
q_t
\le \frac{H_{\mathrm{hit}}}{B+1}
+B\max_x\left\|
\bar P^{\pi^u}(\cdot\mid x)
-\bar P^{\pi^t}(\cdot\mid x)
\right\|_{\mathrm{TV}}\le \frac{H_{\mathrm{hit}}}{B+1}
+Z_{t,u-t}
\le \frac{H_{\mathrm{hit}}}{B+1}+Z_{t,B}.
\end{align*}
Since $q_t$ is $\mathcal F_t$-measurable, if
$q_t>H_{\mathrm{hit}}/(B+1)+1/8$, then $Z_{t,B}>1/8$
almost surely conditionally on $\mathcal F_t$, in which case
\eqref{eq:online-window-success} below holds trivially.
Otherwise, by \eqref{eq:online-coupling-separation-window},
we have
\begin{align*}
&\mathbb P_t\Big(
N_{t+B+1}(s)-N_t(s)=0,\
Z_{t,B}\le1/8
\Big)\\
&\le\mathbb P_t\Big(
\text{the frozen state trajectory misses }s
\text{ at times }t,\ldots,t+B
\Big)\\
&\quad+\mathbb P_t
\Bigg(
\begin{array}{c}
\text{the actual and frozen state trajectories separate}\\
\text{within the next }B\text{ steps and }Z_{t,B}\le1/8
\end{array}
\Bigg)\le q_t+\frac18\le\frac{H_{\mathrm{hit}}}{B+1}+\frac14,
\end{align*}
where the first inequality follows since, if the actual
state trajectory misses $s$ while the frozen state trajectory
visits $s$, the two state trajectories must have separated
within the window. Taking complements and using $2\le(B+1)/H_{\mathrm{hit}}\le3$,
we obtain
\begin{align}\label{eq:online-window-success}
\mathbb P_t\Big(
N_{t+B+1}(s)-N_t(s)\ge1
\ \text{or}\
Z_{t,B}>1/8
\Big)
\ge\frac34-\frac{H_{\mathrm{hit}}}{B+1}
\ge\frac{B+1}{8H_{\mathrm{hit}}}.
\end{align}

\smallskip\noindent
\emph{Step 3: Cumulative visitation bound.}
Since \eqref{eq:online-window-success} holds conditionally
on $\mathcal F_t$ at every window's starting time $t$, we
can apply it successively over nonoverlapping windows of length $B+1$, including each window's left endpoint. More precisely, fix $s\in\mathcal S$ and let
\begin{align*}
m:=\left\lfloor
\frac{b-a}{B+1}\right\rfloor, \qquad t_j:=a+j(B+1), \ \ j=0,\ldots,m.
\end{align*} 
Thus, $t_m\le b$, so all visits to $s$ counted in these $m$ windows
occur within $[a,b)$. We count the number of windows in which either state $s$ is visited
or the cumulative policy drift exceeds a prescribed threshold.
To this end, define the indicator random variables
$X_j$ for $j=0,\ldots,m-1$ by
\begin{align*}
X_j:=\mathbf1\left\{
N_{t_{j+1}}(s)-N_{t_j}(s)\ge1
\ \text{or}\
Z_{t_j, B+1}>\frac18
\right\}.
\end{align*}
Since $Z_{t_j,B+1}\ge Z_{t_j,B}$, \eqref{eq:online-window-success} gives $\mathbb P_{t_j}(X_j=1)\ge2\kappa$, where $\kappa:=(B+1)/(16H_{\mathrm{hit}})$, and hence,
\begin{align*}
\mathbb E_{t_j}[e^{-X_j}]
=1-(1-e^{-1})\mathbb P_{t_j}(X_j=1)\le1-2(1-e^{-1})\kappa
\le e^{-\kappa}.
\end{align*}
Moreover, $X_j$ is $\mathcal F_{t_{j+1}}$-measurable,
since both the state trajectory through time $t_{j+1}$
and the policy updates before time $t_{j+1}$ are known
at that time. Thus, iterating conditional
expectations gives
\begin{align*}
\mathbb E_a\left[e^{-\sum_{j=0}^{m-1}X_j}\right]
=\mathbb E_a\left[
e^{-\sum_{j=0}^{m-2}X_j}
\mathbb E_{t_{m-1}}[e^{-X_{m-1}}]\right]\le e^{-\kappa}
\mathbb E_a\left[e^{-\sum_{j=0}^{m-2}X_j}\right]
\le\cdots\le e^{-m\kappa}.
\end{align*}
Therefore, by Markov's inequality,
\begin{align*}
\mathbb P_a\bigg(
\sum_{j=0}^{m-1}X_j
<m\kappa-\log\frac{|\mathcal S|}{\varepsilon}
\bigg)
&=\mathbb P_a\!\left(
e^{-\sum_{j=0}^{m-1}X_j}
>\frac{|\mathcal S|}{\varepsilon}e^{-m\kappa}
\right)\cr 
&\le\frac{\varepsilon e^{m\kappa}}{|\mathcal S|}
\mathbb E_a\left[e^{-\sum_{j=0}^{m-1}X_j}\right]
\le\frac{\varepsilon}{|\mathcal S|}.
\end{align*}
Taking a union bound over all states shows that, conditional on
$\mathcal F_a$, the following holds simultaneously for all
$s\in\mathcal S$ with probability at least $1-\varepsilon$:
\begin{align*}
m\kappa-\log\frac{|\mathcal S|}{\varepsilon}
\le\sum_{j=0}^{m-1}X_j&\le\sum_{j=0}^{m-1}
\big(N_{t_{j+1}}(s)-N_{t_j}(s)\big)
+8\sum_{j=0}^{m-1}
Z_{t_j,B+1}\\
&=N_{t_m}(s)-N_a(s)
+8\delta_P H_{\mathrm{hit}}
\sum_{t=a}^{t_m-1}\sum_i
\|\pi_i^{t+1}(S^t)-\pi_i^t(S^t)\|_1\\
&\le N_b(s)-N_a(s)
+8\delta_P H_{\mathrm{hit}}
\sum_{t=a}^{b-1}\sum_i
\|\pi_i^{t+1}(S^t)-\pi_i^t(S^t)\|_1.
\end{align*}
The second inequality follows from the definition of $X_j$
and $\mathbf1\{Z_{t_j,B+1}>1/8\}
\le8Z_{t_j,B+1}$, and the last inequality follows from $t_m\le b$ and
the nonnegativity of the policy movements.

Finally, since $H_{\mathrm{hit}}\ge1$, we have
$$m\kappa\ge\frac{b-a}{16H_{\mathrm{hit}}}-\kappa
\ge\frac{b-a}{16H_{\mathrm{hit}}}-\frac14.$$ Substituting this bound into the preceding inequality,
rearranging, and using
$\frac14+\log(|\mathcal S|/\varepsilon)
\le\log(4|\mathcal S|/\varepsilon)$
establishes \eqref{eq:online-interval-visitation}, completing the proof.
\end{proof}

\section{Proofs of the Main Results}\label{app:main-theorems}

\subsection{Proof of Theorem~\ref{thm:fully-online-general-ne-regret}}\label{app:online-final-proof}
\begin{proof}
Fix $T\ge1$ and $\rho\in(0,1)$, and choose
\begin{align}\label{eq:online-final-tuning}
\!\!\!\eta=\frac{c_\eta(1-\gamma)^2}{n|\mathcal S|^2L_{\bar A}},\quad 
\zeta=\min\bigg\{\frac18,c_\zeta\bigg[\!
\left(\frac{n|\mathcal S|H_{\mathrm{hit}}A_{\max}\Lambda_T^2}{\eta T}\right)^{1/5}
\!\!\!\!\!\!+L_{\widehat A}+\beta\bigg]\bigg\},\quad
\omega=\frac{c_\omega\zeta^3}{A_{\max}\Lambda_T},
\end{align}
where $c_\eta,c_\omega$ are sufficiently small and $c_\zeta$ is
sufficiently large. If $\zeta=1/8$, the trivial bound
$(1-\gamma)\operatorname{Gap}(\pi)\le1$ suffices. Otherwise,
$M<5$ and
\[
\omega A_{\max}\Lambda_T/\zeta=c_\omega\zeta^2,\qquad
\beta+L_e\le(c_\zeta^{-1}+64\sqrt{c_\omega})\zeta<\zeta/C_0.
\]
Since $L_{\bar A}=2(1+L_d)^2$, our choice of $\eta$ ensures
\eqref{eq:online-potential-absorption} and
\eqref{eq:online-cumulative-absorption}. Thus the movement and
certificate bounds \eqref{eq:online-unweighted-movement} and
\eqref{eq:online-certificate-budget} hold on $\mathcal T_T$.

Set $H_T=\lceil C_H H_{\mathrm{hit}}\Lambda_T\rceil$,
where $C_H>0$ is a sufficiently large universal constant.
Applying Lemma~\ref{lem:online-frozen-visitation} to each window
$[t-H_T,t)\subseteq[0,T)$ with $\varepsilon=\rho/(2T)$ and
taking a union bound, we conclude that
\eqref{eq:online-interval-visitation} holds simultaneously
over all such windows with probability at least $1-\rho/2$.
By Lemma~\ref{lem:online-tracking}, the intersection of this
event with $\mathcal T_T$ has probability at least $1-\rho$. On this intersection, if a window contains only small updates,
then \eqref{eq:adaptive-stepsize} and
Lemma~\ref{lem:kl-projected-local-geometry}(ii) give
\begin{align*}
8\delta_P H_{\mathrm{hit}}\!
\sum_{\tau=t-H_T}^{t-1}\sum_i
\|\pi_i^{\tau+1}(S^\tau)-\pi_i^\tau(S^\tau)\|_1
&\le\frac{8\delta_P n|\mathcal S|\eta M}{1-\gamma}
\sum_{k=0}^{T-1}\frac1{k+2}
\lesssim\Lambda_T,
\end{align*}
where the last inequality uses \eqref{eq:online-final-tuning}.
Since $\log(8|\mathcal S|T/\rho)\lesssim\Lambda_T$, Lemma \ref{lem:online-frozen-visitation} ensures that every state
is visited within each such window for sufficiently large $C_H$.

Now, fix $[a,b)\subseteq[0,T)$ and discard times $t\in[a,b)$
for which $t<a+H_T$ or some state is not visited in
$[t-H_T,t)$. As argued above, every window missing a state
contains a substantial update. Moreover, each substantial
update by a player can account for at most $H_T$ discarded
times. Thus
\begin{align}\label{eq:online-exceptional-visits}
\!\!\!\#\{\text{discarded times}\}
&\le H_T+H_T\!\!\!\!\sum_{\substack{(s,k)\\a\le\tau_k(s)<b}}
\!\!\!\sum_i\mathbf1\{\eta_i^k(s)=\eta\}\notag\\
&\lesssim H_T+\frac{(1-\gamma)H_T}{\eta\zeta^2}
\!\!\!\!\sum_{\substack{(s,k)\\a\le\tau_k(s)<b}}\!\!\!\sum_i
\langle\Delta_i^k(s),r_i^k(s)\rangle\lesssim\frac{n|\mathcal S|H_T}{\eta\zeta^2},
\end{align}
where the second inequality follows from
\eqref{eq:online-substantial-improvement} and the nonnegativity
of $\langle\Delta_i^k(s),r_i^k(s)\rangle$,
which together imply $\mathbf1\{\eta_i^k(s)=\eta\}\leq 1
\lesssim\frac{1-\gamma}{\eta\zeta^2}
\langle\Delta_i^k(s),r_i^k(s)\rangle$, and the last inequality follows from
\eqref{eq:online-unweighted-movement}.

At each remaining time $t$, the most recent visit to every
state $s$ lies in $[t-H_T,t)$. By
Lemma~\ref{lem:online-ne-gap},
\begin{align*}
(1-\gamma)\operatorname{Gap}(\pi^t)
&\le\max_{i,s}\Big\{f_i^{N_t(s)-1}(s)
+2\|\bar A_i^{\pi^t}(s)-\bar A_i^{N_t(s)-1}(s)\|_\infty\Big\}\\
&\le\max_{i,s}f_i^{N_t(s)-1}(s)
+L_{\bar A}\sum_{\tau=t-H_T}^{t-1}\max_x\sum_j
\|\pi_j^{\tau+1}(x)-\pi_j^\tau(x)\|_1\\
&\le C\zeta+\sum_{i,s}
\big(f_i^{N_t(s)-1}(s)-C\zeta\big)_+
+L_{\bar A}\sum_{\substack{(s,k)\\t-H_T\le\tau_k(s)<t}}
\sum_j\|\Delta_j^k(s)\|_1,
\end{align*}
where the second inequality follows by telescoping the
advantage differences from the most recent visit to each
state, applying \eqref{eq:online-advantage-sensitivity} to
each pair of consecutive policies, and extending the resulting
sum to the entire window $[t-H_T,t)$. The last inequality
uses the fact that, for each $\tau=\tau_k(s)$, the policy
changes only at $s$, so that
$\max_x\sum_j\|\pi_j^{\tau+1}(x)-\pi_j^\tau(x)\|_1
=\sum_j\|\Delta_j^k(s)\|_1$. 

Summing the preceding inequality over the remaining times,
using $(1-\gamma)\operatorname{Gap}(\pi^t)\le1$ at the
discarded times, and invoking \eqref{eq:online-exceptional-visits},
we obtain
\begin{align}\label{eq:online-local-regret-master}
(1-\gamma)\sum_{t=a}^{b-1}\operatorname{Gap}(\pi^t)
&\lesssim (b-a)\zeta+\frac{n|\mathcal S|H_T}{\eta\zeta^2}
+H_T\sum_{s,k}\sum_i\big(f_i^k(s)-C\zeta\big)_+\notag\\
&\quad+L_{\bar A}H_T\sum_{\substack{(s,k)\\a\le\tau_k(s)<b}}\sum_j\|\Delta_j^k(s)\|_1,
\end{align}
where in deriving \eqref{eq:online-local-regret-master}, we used
\begin{align*}
\sum_{\substack{t\in[a,b)\\t\text{ remaining}}}
\sum_{i,s}\big(f_i^{N_t(s)-1}(s)-C\zeta\big)_+
&\le H_T\sum_{\substack{(s,k)\\a\le\tau_k(s)<b}}
\sum_i\big(f_i^k(s)-C\zeta\big)_+,\\
\sum_{\substack{t\in[a,b)\\t\text{ remaining}}}
\sum_{\substack{(s,k)\\t-H_T\le\tau_k(s)<t}}
\sum_j\|\Delta_j^k(s)\|_1
&\le H_T\sum_{\substack{(s,k)\\a\le\tau_k(s)<b}}
\sum_j\|\Delta_j^k(s)\|_1.
\end{align*}
Indeed, at every remaining time $t$, the most recent visit to
each state $s$ lies in $[t-H_T,t)\subseteq[a,b)$. Thus, in
the first sum, $N_t(s)-1=k$ implies
$\tau_k(s)=\tau_{N_t(s)-1}(s)\in[t-H_T,t)$, whereas the second
sum explicitly ranges over visits satisfying
$\tau_k(s)\in[t-H_T,t)$. Consequently, in both sums, a fixed
visit $(s,k)$ can contribute only at times satisfying
$\tau_k(s)<t\le\tau_k(s)+H_T$, and hence at most $H_T$ times.

Taking $[a,b)=[0,T)$ and substituting
\eqref{eq:online-certificate-budget} and
\eqref{eq:online-unweighted-movement} into
\eqref{eq:online-local-regret-master}, we obtain
\begin{align*}
\frac{1-\gamma}{T}\sum_{t=0}^{T-1}\operatorname{Gap}(\pi^t)
&\lesssim\zeta+\frac{n|\mathcal S|H_T}{T}
\bigg(\frac1{\eta\zeta^2}+\frac1{\eta\omega\zeta}
+\frac{L_{\bar A}}{(1-\gamma)\zeta}\bigg)\\
&\lesssim\zeta+\frac{n|\mathcal S|H_T}{\eta\omega\zeta T}\lesssim\zeta+
\frac{n|\mathcal S|H_{\mathrm{hit}}A_{\max}\Lambda_T^2}
{\eta T\zeta^4}
\lesssim\zeta,
\end{align*}
where the second inequality uses $\omega\le\zeta$ and
$\eta\omega L_{\bar A}/(1-\gamma)\lesssim1$, while the third
uses $H_T\lesssim H_{\mathrm{hit}}\Lambda_T$ and
$\omega=c_\omega\zeta^3/(A_{\max}\Lambda_T)$. Finally, the last inequality follows from \eqref{eq:online-final-tuning},
which ensures that
$n|\mathcal S|H_{\mathrm{hit}}A_{\max}\Lambda_T^2/(\eta T)
\lesssim\zeta^5$. Substituting $\zeta$ and $\eta$ from
\eqref{eq:online-final-tuning} completes the proof.
\end{proof}

\subsection{Proof of Corollary~\ref{corr:online-anytime}}\label{app:online-anytime}
\begin{proof}
At time $t$, use the tuning in \eqref{eq:online-final-tuning} with
\begin{equation}\label{eq:online-anytime-tuning}
(\eta_t,\zeta_t,\omega_t)=(\eta,\zeta,\omega)\big|_{T=t+1}.
\end{equation}
Thus $\eta_t=\eta$, and $\zeta_t,\omega_t$ are nonincreasing,
so every stored policy remains feasible. The key observation is
that the parameters vary by at most a constant factor over each
dyadic interval. We exploit this property to recover, in
Steps~1--3, the tracking, potential improvement, and NE-gap bounds
of Lemmas~\ref{lem:online-tracking},
\ref{lem:online-potential-improvement}, and
\ref{lem:online-ne-gap}, respectively, up to universal constants.
Step~4 then applies the proof of
Theorem~\ref{thm:fully-online-general-ne-regret} on each such
interval and combines the resulting bounds by
geometric summation.

Fix $T\ge1$, let $a=\lfloor T/2\rfloor$, and write
$\zeta=\zeta_{T-1}$ and $\omega=\omega_{T-1}$.
For $a\le t<T$, \eqref{eq:online-anytime-tuning} gives
\[
\zeta\le\zeta_t\le2^{1/5}\zeta,\qquad
\omega\le\omega_t\le
2^{3/5}\bigg(1+\frac{\log2}{\Lambda_1}\bigg)\omega
\le(2-\omega)\omega.
\]
Consequently, writing $w_h=\omega_{\tau_h(s)}$, the
time-varying discount factors between any two visits $h\le k$
to $s$ in $[a,T)$ satisfy
\begin{align}\label{eq:anytime-geometric-comparison}
(1-\omega)^{2(k-h)}
\le\prod_{j=h+1}^k(1-w_j)
\le(1-\omega)^{k-h}.
\end{align}

\smallskip\noindent
\emph{Step 1: Reduction to Lemma~\ref{lem:online-tracking}.}
We first show that the time-varying discount factors in
\eqref{eq:key-tracking} can be replaced by deterministic
geometric weights. Indeed, for any $l\le k$ and
$0\le q\le\min_{l\le h\le k}w_h$, summation by parts gives
\begin{align}\label{eq:anytime-noise-reduction}
\bigg\|\sum_{h=l}^k w_h
\prod_{j=h+1}^k(1-w_j)\xi_i^h(s)\bigg\|_\infty
\le\max_{l\le p\le k}
\bigg\|\sum_{h=p}^k(1-q)^{k-h}w_h\xi_i^h(s)\bigg\|_\infty,
\end{align}
since $\prod_{j=h+1}^k(1-w_j)/(1-q)^{k-h}$ increases to one
as $h$ increases to $k$.

For visits in $[a,T)$, take $q=\omega$. For fixed $p,k$, restricting the increments in
Step~2 of Lemma~\ref{lem:online-tracking} to visits in $[a,T)$
preserves their martingale difference property.
Since $w_h$ is predictable and $w_h\le2\omega$, the increment
and variance bounds increase by factors of at most two and four,
respectively. Thus the same Freedman argument bounds
\eqref{eq:anytime-noise-reduction} by $C\sqrt{c_\omega}\zeta$.

To control the inherited estimates, take $q=0$ and consider
partial sums of $w_h\xi_i^h(s)$ starting at any deterministic
time $u$, stopped before their cumulative weight exceeds two.
Since $\omega_t A_{\max}/\zeta_t\le c_\omega\zeta_u^2/\Lambda_{u+1}$
for $t\ge u$, the increments and predictable quadratic variation
are bounded by $4c_\omega\zeta_u^2/\Lambda_{u+1}$ and
$2c_\omega\zeta_u^2/\Lambda_{u+1}$, respectively.
Hence the maximal Freedman inequality bounds
\eqref{eq:anytime-noise-reduction} by $C\sqrt{c_\omega}$
whenever $\sum_{h=l}^k w_h\le2$.
Both bounds hold simultaneously with probability at least
$1-\rho/2$ by taking logarithmic factors $6\Lambda_T$ and
$6\Lambda_{u+1}$ and union bounds over $i,s,a_i,T,p,k$
and $i,s,a_i,u$, respectively. Now, the shortest suffix with cumulative weight at least one
has weight at most two and discounts all preceding terms by
a factor of at most $e^{-1}$. Recursively applying the preceding
bound to such suffixes and the remaining prefix gives
$\|r_i^k(s)-z_i^k(s)\|_\infty
\le C\sqrt{c_\omega}\sum_{j\ge0}e^{-j}
\lesssim\sqrt{c_\omega}$, so $\|r_i^k(s)\|_\infty\le M$ as before.
Consequently, starting at each state's first visit in $[a,T)$,
Steps~3 and~4 of Lemma~\ref{lem:online-tracking} apply with $\omega$ at visit $h$ replaced by $w_h$,
$(1-\omega)^{k-h}$ replaced by
$\prod_{j=h+1}^k(1-w_j)$, and
$L_e=L_{\widehat A}+C\sqrt{c_\omega}\zeta$.

\smallskip\noindent
\emph{Step 2: Reduction to
Lemma~\ref{lem:online-potential-improvement}.}
Suppose $\zeta<1/8$, since otherwise the trivial gap bound
suffices. As before, $\beta+L_e<\zeta/C_0$.
The one-step estimates remain valid up to universal constants,
since $\zeta\le\zeta_t\lesssim\zeta$ and
$\omega\le\omega_t\le2\omega$. For the cumulative estimates,
we use \eqref{eq:anytime-geometric-comparison} twice. For each state $s$ visited in $[a,T)$, let
$l=N_a(s)$ denote its first local visit index in this interval.

First, its upper bound controls the initialization term in
\eqref{eq:three-terms-potential} and recovers
\eqref{eq:online-weighted-endpoint-drift}, since
\[
\sum_{\ell=l}^h w_\ell\prod_{j=\ell+1}^k(1-w_j)
\le\prod_{j=h+1}^k(1-w_j)\le(1-\omega)^{k-h}.
\]
Second, its lower bound and the complementary-slackness identity
\eqref{eq:online-complementarity-identity} with the actual
discount factors give, at every substantial update,
\[
\sum_{h=l}^{k-1}(1-\omega)^{2(k-h)}
\langle\Delta_i^h(s),r_i^h(s)\rangle
\le-\langle\pi_i^k(s),r_i^k(s)\rangle
\le2\langle\Delta_i^k(s),r_i^k(s)\rangle,
\]
where the first inequality uses the nonnegativity
of the improvements and the second follows from
\eqref{eq:online-substantial-complementarity}.
This recovers the history inequality used in
\eqref{eq:online-discounted-movement-square}. Since the small
stepsizes sum to at most $2\eta\omega\Lambda_T\le\eta$ per
player and state, the remainder of the proof is unchanged,
yielding \eqref{eq:online-unweighted-movement} on $[a,T)$.

\smallskip\noindent
\emph{Step 3: Reduction to Lemma~\ref{lem:online-ne-gap}.}
Since $\zeta\le\zeta_t\lesssim\zeta$, the local certificate
bound \eqref{eq:online-local-certificate} remains valid after
increasing the universal constant $C$. Moreover, the upper
bound in \eqref{eq:anytime-geometric-comparison} recovers the
geometric sums in \eqref{eq:inner-product-NE-gap} and
\eqref{eq:online-tracking-excess-sum}. The inherited
complementarity defect contributes at most $M/\omega$ per
player and state, which is absorbed into the existing bound.
Thus \eqref{eq:online-certificate-budget} holds on $[a,T)$.

\smallskip\noindent
\emph{Step 4: Reduction to
Theorem~\ref{thm:fully-online-general-ne-regret}.}
It remains to recover the visitation guarantee simultaneously
over all horizons. Set
$H_T=\lceil C_H H_{\mathrm{hit}}\Lambda_T\rceil$ as before
and apply Lemma~\ref{lem:online-frozen-visitation} with
$\varepsilon=\rho/(4T^3)$ per window. Since
$\log(16|\mathcal S|T^3/\rho)\lesssim\Lambda_T$ and
$H_{\mathrm{hit}}\eta_i^k(s)\le\eta/(k+2)$ at every small
update, the same discarded-time argument applies. A union
bound over all windows and horizons incurs a failure probability
of at most $\sum_{T\ge1}\rho/(4T^2)\le\rho/2$.

Consequently, with probability at least $1-\rho$, simultaneously
for all $T$ with $\zeta<1/8$, substituting
\eqref{eq:online-unweighted-movement} and
\eqref{eq:online-certificate-budget} from Steps~2 and~3 into
\eqref{eq:online-local-regret-master} gives
\[
(1-\gamma)\sum_{t=a}^{T-1}\operatorname{Gap}(\pi^t)
\lesssim (T-a)\zeta
+\frac{n|\mathcal S|H_T}{\eta\omega\zeta}
\lesssim T\zeta=T\zeta_{T-1},
\]
where the last inequality follows from
\eqref{eq:online-anytime-tuning} as in the fixed-horizon proof. The bound by $O(T\zeta_{T-1})$ also holds when
$\zeta=1/8$ by the trivial bound
$(1-\gamma)\operatorname{Gap}(\pi)\le1$.

Finally, we extend the preceding bound from $[a,T)$ to $[0,T)$
by recursively applying it to the remaining interval $[0,a)$.
Since $\Lambda_a\le\Lambda_T$, for $a\ge1$,
\eqref{eq:online-anytime-tuning} implies
$\zeta_{a-1}\le(T/a)^{1/5}\zeta_{T-1}$, and hence
\[
a\zeta_{a-1}\le(a/T)^{4/5}T\zeta_{T-1}
\le2^{-4/5}T\zeta_{T-1}.
\]
Thus, summing the preceding bound over successive dyadic
intervals gives
\begin{align*}
(1-\gamma)\sum_{t=0}^{T-1}\operatorname{Gap}(\pi^t)
&\lesssim T\zeta_{T-1}
+(1-\gamma)\sum_{t=0}^{a-1}\operatorname{Gap}(\pi^t)\\
&\lesssim T\zeta_{T-1}+a\zeta_{a-1}
+(1-\gamma)\sum_{t=0}^{\lfloor a/2\rfloor-1}
\operatorname{Gap}(\pi^t)\\
&\lesssim T\zeta_{T-1}
\big(1+2^{-4/5}+2^{-8/5}+\cdots\big)\lesssim T\zeta_{T-1}.
\end{align*}
Dividing by $T$ and substituting \eqref{eq:online-anytime-tuning}
completes the proof.
\end{proof}

\subsection{Proof of Theorem~\ref{thm:adaptive-last-iterate}}
\label{app:adaptive-last-iterate}

The key idea is to establish that, at each state, once all
players use small stepsizes for sufficiently many consecutive
visits, they continue to do so throughout the remaining horizon.
Crucially, this property can be established separately for
each state, even if substantial updates continue to occur
at other states. Thus, although the corresponding intervals
of small updates need not coincide across states, their
persistence ensures that all states eventually enter the
small-update regime simultaneously. To formalize this intuition, the proof of
Theorem~\ref{thm:adaptive-last-iterate} is organized into
three steps. In Step~1, we establish state-wise improvement
and movement budgets and combine them with the visitation
guarantee to show that, by time $\lfloor T/2\rfloor$, every
state has experienced a sufficiently long interval of
consecutive visits during which all players use small
stepsizes. In Step~2, we show that no substantial update
can occur at a state after its corresponding interval.
Indeed, during such an interval, the complementary-slackness
defect decays and the surrogate advantages stabilize, limiting
how much the duality gap used in the activation rule can
subsequently increase. Meanwhile, the activation threshold
in \eqref{eq:adaptive-stepsize} increases sufficiently to
dominate any such increase in the duality gap.
Together, these two steps ensure that, throughout the second
half of the horizon, every player uses a small stepsize at
every visited state, i.e., $\eta_i^{N_t(S^t)}(S^t)<\eta\ \forall i\in[n], \forall t\in[\lfloor T/2\rfloor,T)$.
Finally, in Step~3, we exploit this property to apply
Lemma~\ref{lem:online-ne-gap} at the terminal time and
obtain the desired result.

\medskip
\begin{proof}
Fix $T\ge1$ and $\rho\in(0,1)$, and choose
\begin{align}
\eta&=\frac{c_\eta(1-\gamma)}{n},\qquad
\omega=\min\bigg\{\frac14,
\frac{c_\omega n^2H_{\mathrm{hit}}\Lambda_T}{\zeta^2T}\bigg\},
\label{eq:adaptive-last-tuning}\\
\zeta&=\min\bigg\{\frac18,c_\zeta\bigg[
\bigg(\frac{n^6H_{\mathrm{hit}}A_{\max}\Lambda_T^2+
n|\mathcal S|H_{\mathrm{hit}}^2}{T}\bigg)^{1/9}
\!\!\!\!+\beta+\big(n^2(L_{\widehat A}+L_d)\big)^{1/3}
\bigg]\bigg\},
\label{eq:adaptive-last-zeta}
\end{align}
where we choose $c_\eta$ sufficiently small, then $c_\omega$
sufficiently large, and finally $c_\zeta$ sufficiently large.
As in the proof of
Theorem~\ref{thm:fully-online-general-ne-regret}, we may assume
$\zeta<1/8$, since otherwise the trivial bound
$(1-\gamma)\operatorname{Gap}(\pi^T)\le1$ suffices.
Since $\zeta<1/8$, \eqref{eq:adaptive-last-zeta} gives
$n^6H_{\mathrm{hit}}A_{\max}\Lambda_T^2/T
\le(\zeta/c_\zeta)^9$, so the cap on $\omega$ is inactive and
\begin{align}\label{eq:last-noise-scale}
\omega A_{\max}\Lambda_T
\le\frac{c_\omega}{c_\zeta^9}\frac{\zeta^7}{n^4},
\qquad
L_{\widehat A}+L_d
\le\frac{\zeta^3}{c_\zeta^3n^2},
\qquad
\beta\le\frac{\zeta}{c_\zeta}.
\end{align}
In particular, $M<5$, $L_{\bar A}\le8$, and both the
small-noise condition and \eqref{eq:online-potential-absorption}
hold, since $\omega A_{\max}\Lambda_T/\zeta\le c_\omega/c_\zeta^9$
and $n\eta(L_{\bar A}+L_dM)/(1-\gamma)\le13c_\eta$.

To that end, set $T_0=\lfloor T/2\rfloor$. Applying
Lemma~\ref{lem:online-frozen-visitation} to $[0,T_0)$ and
$[T_0,T)$ with $\varepsilon=\rho/4$ and taking a union bound
with Lemma~\ref{lem:online-tracking}, we obtain an event of
probability at least $1-\rho$ on which $\mathcal T_T$ and
both visitation bounds hold. We work on this event throughout.

\smallskip\noindent
\emph{Step 1: Existence of an interval of small updates.}
Fix $s\in\mathcal S$ and take $\mu=\delta_s$.
By taking the opponents' policies at $s$ to be deterministic
and removing the continuation-value term,
\eqref{eq:potential-advantage-span} and
\eqref{eq:A-delta-span}, together with
$\|\widetilde\Psi^\pi\|_\infty\lesssim n/(1-\gamma)$
under the normalization in
Lemma~\ref{lem:auxiliary-potential-comparison}, imply
\[
\operatorname{span}_{a_i}\Phi(s,a_i,a_{-i})
\lesssim1+\beta+nL_d\lesssim1.
\]
Consequently, $\operatorname{span}_a\Phi(s,a)\lesssim n$.
Let $x_k=\sum_i\|\Delta_i^k(s)\|_1$.
Since only the policy at state $s$ changes at
$t=\tau_k(s)$, applying the performance-difference
lemma with occupancy $d_\mu^{\pi^t}(s)=d_\mu^k(s)$
gives
\begin{align*}
\frac{1-\gamma}{d_\mu^k(s)}
\big(\widetilde\Psi^{\pi^t}(\mu)
-\widetilde\Psi^{\pi^{t+1}}(\mu)\big)&=\big\langle\pi^k(s)-\pi^{k+1}(s),
A_\Phi^{\pi^{t+1}}(s)\big\rangle\\
&=\big\langle\pi^k(s)-\pi^{k+1}(s),
\Phi(s)\big\rangle
+\gamma\big\langle
\bar P^{\pi^t}(\cdot\mid s)
-\bar P^{\pi^{t+1}}(\cdot\mid s),
\widetilde\Psi^{\pi^{t+1}}\big\rangle\\
&\le
\big\langle\pi^k(s)-\pi^{k+1}(s),\Phi(s)\big\rangle
+\gamma\delta_P x_k
\|\widetilde\Psi^{\pi^{t+1}}\|_\infty\\
&\le
\big\langle\pi^k(s)-\pi^{k+1}(s),\Phi(s)\big\rangle
+O(nL_d)x_k,
\end{align*}
where the first equality follows from the performance-difference
identity applied to the auxiliary potential, treating the joint
policy as a single-agent policy. The second equality follows from the definition
of the advantage function, the first inequality follows
from H\"older's inequality and
\eqref{eq:online-localized-transition-sensitivity}, and
the last inequality uses
$\|\widetilde\Psi^\pi\|_\infty\lesssim n/(1-\gamma)$
and $L_d=\gamma\delta_P/(1-\gamma)$.
Since $d_\mu^k(s)\ge1-\gamma>0$, dividing
\eqref{eq:adaptive-score-descent} by $d_\mu^k(s)$,
combining with the preceding inequality, and summing
over $k$ gives\footnote{Here and below, all sums over $k$ run from $0$ to
$N_T(s)-1$ unless otherwise specified.}
\begin{align}\label{eq:inner-final-e-x}
\!\!\!\sum_k\!\sum_i\!\langle\Delta_i^k(s),r_i^k(s)\rangle
&\!\lesssim\!\sum_k\!\big\langle\pi^k(s)\!-\!\pi^{k+1}(s),\Phi(s)\big\rangle
\!+\!\sum_k x_k\!\left(
\!\beta\!+\!O(nL_d)\!+\!\max_i\|e_i^k(s)\|_\infty
\!\right)\cr
&\!=\big\langle\pi^0(s)\!-\!\pi^{N_T(s)}(s),\Phi(s)\big\rangle
\!+\!\sum_k x_k\!\left(\!
\beta\!+\!O(nL_d)\!+\!\max_i\|e_i^k(s)\|_\infty
\!\right)\cr
&\!\lesssim n+\sum_k x_k\left(
\beta+nL_d+\max_i\|e_i^k(s)\|_\infty
\right),
\end{align}
where the last inequality
uses $\operatorname{span}_a\Phi(s,a)\lesssim n$. To control the last term above, we have
\begin{align}\label{eq:track-unweighted}
\|e_i^k(s)\|_\infty
&\le L_e+2M(1-\omega)^{k+1}
+\omega\sum_{\ell=0}^k(1-\omega)^{k-\ell}
\|\bar A_i^k(s)-\bar A_i^\ell(s)\|_\infty\cr
&\le L_e+2L_d+2M(1-\omega)^{k+1}+(1+L_d)\omega\sum_{\ell=0}^k(1-\omega)^{k-\ell}
\sum_j\|\pi_j^k(s)-\pi_j^\ell(s)\|_1\cr
&\le L_e+2L_d+2M(1-\omega)^{k+1}+(1+L_d)\omega\sum_{\ell=0}^k(1-\omega)^{k-\ell}
\sum_{u=\ell}^{k-1}x_u\cr
&\le L_e+2L_d+2M(1-\omega)^{k+1}
+(1+L_d)\sum_{u=0}^{k-1}(1-\omega)^{k-u}x_u,
\end{align}
where the first inequality follows from
\eqref{eq:online-endpoint-tracking} with $l=0$.
The second applies the second inequality in
\eqref{eq:intermediate-advantage-sensitivity} to the two
endpoint policies and uses
$\omega\sum_{\ell=0}^k(1-\omega)^{k-\ell}\le1$.
The third follows by telescoping the policy differences
and applying the triangle inequality, while the last
follows by interchanging the sums and using
$\omega\sum_{\ell=0}^u(1-\omega)^{k-\ell}
\le(1-\omega)^{k-u}$.
Moreover, repeating the proof of
\eqref{eq:online-weighted-movement} for a fixed state $s$
without the occupancy weights $d_\mu^k(s)$, and using
$\eta=c_\eta(1-\gamma)/n$, we obtain
\begin{align}\label{eq:x-zeta-unweighted}
\zeta\sum_k x_k
\lesssim1+\sum_k\sum_i
\langle\Delta_i^k(s),r_i^k(s)\rangle.
\end{align}
Hence, substituting the  tracking bound \eqref{eq:track-unweighted} into \eqref{eq:inner-final-e-x} gives
\begin{align*}
&\sum_k\sum_i
\langle\Delta_i^k(s),r_i^k(s)\rangle\\
&\lesssim n+
(\beta\!+\!nL_d\!+\!L_e)\sum_k x_k
+2M\sum_k(1-\omega)^{k+1}x_k
+(1\!+\!L_d)\sum_k x_k
\sum_{u=0}^{k-1}(1-\omega)^{k-u}x_u\\
&\lesssim n\!+\!
\frac{\beta\!+\!nL_d\!+\!L_e}{\zeta}
\bigg(1\!+\!\sum_k\sum_i
\langle\Delta_i^k(s),r_i^k(s)\rangle\bigg)
\!+\!\frac{n\eta M^2}{1-\gamma}
\!+\!\frac{n\eta(1\!+\!L_d)}{1-\gamma}
\sum_k\sum_i
\langle\Delta_i^k(s),r_i^k(s)\rangle\\
&\lesssim n+
\bigg(c_\eta+\frac{\beta+nL_d+L_e}{\zeta}\bigg)
\sum_k\sum_i
\langle\Delta_i^k(s),r_i^k(s)\rangle,
\end{align*}
where the second inequality follows from \eqref{eq:x-zeta-unweighted}, \eqref{eq:online-forward-movement}, and
\eqref{eq:x-delta-x}, respectively. The last inequality uses $M<5$, $L_d\lesssim1$,
$n\eta/(1-\gamma)=c_\eta$, and the fact that, by
\eqref{eq:last-noise-scale} and the definition of $L_e$,
\[
\frac{\beta+nL_d+L_e}{\zeta}
\le\frac1{c_\zeta}
+\frac{\zeta^2}{c_\zeta^3n}
+\frac{64\sqrt{c_\omega}\,\zeta^2}{c_\zeta^{9/2}n^2}
\lesssim1.
\]
Thus, choosing $c_\eta$ sufficiently small and $c_\zeta$
sufficiently large relative to $c_\omega$, we can absorb
the last term into the left-hand side. Combining the resulting
bound with the movement bound \eqref{eq:x-zeta-unweighted} yields
\begin{align}\label{eq:last-state-budget}
\sum_k\sum_i\langle\Delta_i^k(s),r_i^k(s)\rangle
&\lesssim n,\qquad
\sum_k x_k\lesssim\frac{n}{\zeta}.
\end{align}
Therefore, by \eqref{eq:online-substantial-improvement},
for any fixed $s\in\mathcal S$, the number of substantial updates
at $s$ is bounded above by
\begin{align}\label{eq:last-substantial-count}
\sum_k\sum_i
\mathbf1\{\eta_i^k(s)=\eta\}
&\lesssim
\frac{1-\gamma}{\eta\zeta^2}
\sum_k\sum_i
\langle\Delta_i^k(s),r_i^k(s)\rangle
\lesssim\frac{n^2}{\zeta^2},
\end{align}
where the last inequality follows from
\eqref{eq:last-state-budget} and
$\eta=c_\eta(1-\gamma)/n$. 

Now, summing the movement bound in \eqref{eq:last-state-budget}
over all states gives $\sum_{s,k}\sum_i\|\Delta_i^k(s)\|_1
\lesssim n|\mathcal S|/\zeta$.
Therefore, applying \eqref{eq:online-interval-visitation} to both
halves of the horizon gives, simultaneously for every $s\in\mathcal S$,
\begin{align}\label{eq:adaptive-visit-count}
\min\{N_{T_0}(s),N_T(s)-N_{T_0}(s)\}
&\ge\frac{T_0}{16H_{\mathrm{hit}}}
-C\Lambda_T-\frac{Cn|\mathcal S|H_{\mathrm{hit}}}{\zeta}\ge\frac{T}{64H_{\mathrm{hit}}},
\end{align}
where the last inequality follows from
\eqref{eq:adaptive-last-zeta}. Let $L:=\lceil\Lambda_T/\omega\rceil$. By
\eqref{eq:adaptive-last-tuning},
\begin{align}\label{eq:adaptive-stability-precision}
\frac{c_\omega n^2}{2\zeta^2}
\le\frac{T}{H_{\mathrm{hit}}L}
\le\frac{c_\omega n^2}{\zeta^2}.
\end{align}
Fix any $s\in\mathcal S$ and partition its first
$\lfloor T/(64H_{\mathrm{hit}})\rfloor$ visits into
disjoint local intervals of $2L$ consecutive visits, discarding
any remaining visits. Call an interval contaminated if
at least one player performs a substantial update
at $s$ during any visit in that interval. Since each substantial
update at $s$ contaminates at most one interval,
\eqref{eq:last-substantial-count} implies that, for sufficiently
large $c_\omega$, the number of intervals exceeds the
number of contaminated intervals. Thus, by the pigeonhole
principle, there exists a local interval $[h-L,h+L)$
of $2L$ consecutive visits to $s$, with
$h+L\le T/(64H_{\mathrm{hit}})$, such that
$\eta_i^k(s)<\eta$ for every $i\in[n]$ and every
$k\in[h-L,h+L)$.

\smallskip\noindent
\emph{Step 2: Stability of subsequent updates.}
Fix $s\in\mathcal S$ and its corresponding interval
$[h-L,h+L)$ from Step~1. Consider any
$h+L\le k<N_T(s)$ such that all updates on $[h-L,k)$
are small. It particular, this includes the first
subsequent visit containing a substantial update,
if one exists. 

To rule out subsequent substantial updates, we first
control how much the surrogate advantages can change over the small update interval $[h-L,k)$, and in particular at $h$. To that end, using the second inequality in \eqref{eq:intermediate-advantage-sensitivity} and
\eqref{eq:online-small-movement}, for any
$h-L\le\ell\le j\le k$, we have
\begin{align}\label{eq:online-terminal-tail-movement}
\|\bar A_i^j(s)-\bar A_i^\ell(s)\|_\infty
&\le(1+L_d)
\sum_{u=\ell}^{j-1}\sum_p\|\Delta_p^u(s)\|_1+2L_d\notag\\
&\le\frac{(1+L_d)n\eta M\omega\Lambda_T}{1-\gamma}
+2L_d
\lesssim\omega\Lambda_T+L_d,
\end{align}
where the last inequality uses
$\eta=c_\eta(1-\gamma)/n$, and $L_d,M\lesssim1$.

Applying \eqref{eq:online-endpoint-tracking} with
$l=h-L$ and $j\in\{h,k\}$ gives
\begin{align}\label{eq:tracking-small-last-iterate}
\|e_i^j(s)\|_\infty
&\le L_e+2M(1-\omega)^{j-h+L+1}
+\omega\sum_{\ell=h-L}^j(1-\omega)^{j-\ell}
\|\bar A_i^j(s)-\bar A_i^\ell(s)\|_\infty\cr
&\lesssim L_e+\frac1T+\omega\Lambda_T+L_d,
\end{align}
where we used $(1-\omega)^L\le e^{-\Lambda_T}\le1/T$
and the fact that the geometric weights sum to at most
one. Consequently, by the definition of the tracking error
and using \eqref{eq:online-terminal-tail-movement} and  \eqref{eq:tracking-small-last-iterate}, we obtain
\begin{align}\label{eq:online-terminal-score-variation}
\|r_i^k(s)-r_i^h(s)\|_\infty
&=\|\bar A_i^k(s)-\bar A_i^h(s)
+e_i^k(s)-e_i^h(s)\|_\infty\notag\\
&\le\|\bar A_i^k(s)-\bar A_i^h(s)\|_\infty
+\|e_i^k(s)\|_\infty+\|e_i^h(s)\|_\infty\notag\\
&\lesssim L_e+L_d+\omega\Lambda_T+\frac1T.
\end{align}

Next, to control the complementary-slackness defect
at $h$, splitting \eqref{eq:online-complementarity-identity}
at $h-L$ and using \eqref{eq:online-small-movement},
\begin{align}\label{eq:slackness-defect}
-\lambda\langle\pi_i^h(s),r_i^h(s)\rangle
&=\lambda\sum_{\ell<h}(1-\omega)^{h-\ell}
\langle\Delta_i^\ell(s),r_i^\ell(s)\rangle\cr
&=-\lambda(1-\omega)^L
\langle\pi_i^{h-L}(s),r_i^{h-L}(s)\rangle+\lambda\sum_{\ell=h-L}^{h-1}(1-\omega)^{h-\ell}
\langle\Delta_i^\ell(s),r_i^\ell(s)\rangle\cr
&\le\lambda M(1-\omega)^L
+\frac{\lambda\eta M^2\omega}{1-\gamma}
\sum_{\ell=h-L}^{h-1}\frac{(1-\omega)^{h-\ell}}{\ell+2}\cr
&\le\frac{\lambda M}{T}
+\frac{M^2\omega\Lambda_T}{\zeta},
\end{align}
where the second equality follows from
\eqref{eq:online-complementarity-identity} at $h-L$,
and the last inequality uses $(1-\omega)^L\le1/T$,
$\lambda=(1-\gamma)/(\eta\zeta)$, and
$\sum_{\ell=h-L}^{h-1}1/(\ell+2)\le\Lambda_T$.

The key observation is that the increase in the activation
threshold from $h$ to $k$ dominates the combined contribution
of the remaining complementary-slackness defect and the
variation in the surrogate advantages. Indeed, for every
$i\in[n]$, we have
\begin{align}\label{eq:no-activation-last}
G(\lambda\pi_i^k(s),r_i^k(s))
&\le-\min_{a_i}r_i^k(s,a_i)\cr
&\le G(\lambda\pi_i^h(s),r_i^h(s))
-\lambda\langle\pi_i^h(s),r_i^h(s)\rangle
+\|r_i^k(s)-r_i^h(s)\|_\infty\cr
&\le C_{\mathrm{act}}\zeta
\left(1+\frac{H_{\mathrm{hit}}h}{T}\right)
+c\left(L_e+L_d+\frac{\lambda}{T}
+\frac{\omega\Lambda_T}{\zeta}\right)\cr
&<C_{\mathrm{act}}\zeta
\left(1+\frac{H_{\mathrm{hit}}h}{T}\right)
+\frac{C_{\mathrm{act}}\zeta^3}{c_\omega n^2}\cr
&\le C_{\mathrm{act}}\zeta
\left(1+\frac{H_{\mathrm{hit}}(h+L)}{T}\right)\cr
&\le C_{\mathrm{act}}\zeta
\left(1+\min\left\{\frac{H_{\mathrm{hit}}k}{T},1\right\}\right).
\end{align}
Here, the first inequality follows from
\eqref{eq:online-complementarity-identity}, and the second
follows from the definition of $G$ and the triangle inequality.
The third inequality follows from
\eqref{eq:online-terminal-score-variation},
\eqref{eq:slackness-defect}, and the fact that the update
at $h$ is small, where $c>0$ is a  constant.
The fourth inequality follows from \eqref{eq:last-noise-scale}
for sufficiently large $c_\zeta$, and the fifth follows from
\eqref{eq:adaptive-stability-precision}. The last inequality
uses $h+L\le\min\{k,T/(64H_{\mathrm{hit}})\}$. Thus, by \eqref{eq:adaptive-stepsize}, every player uses
a small stepsize at $k$, ruling out a first subsequent
substantial update at $s$.

\smallskip\noindent
\emph{Step 3: Terminal NE-gap.}
By Steps~1 and~2, every state completes its interval
of small updates before $T_0$, after which no substantial
update occurs at that state. Moreover, by
\eqref{eq:online-complementarity-identity},
$G(\pi_i^k(s),r_i^k(s))\le-\min_{a_i}r_i^k(s,a_i)$.
Combining this observation with \eqref{eq:no-activation-last}
and \eqref{eq:tracking-small-last-iterate}, for every
$i\in[n]$ and $h+L\le k<N_T(s)$, we obtain
\begin{align}\label{eq:last-stable-certificate}
f_i^k(s)
&=G\big(\pi_i^k(s),r_i^k(s)\big)
+2\|e_i^k(s)\|_\infty\notag\\
&\le 2C_{\mathrm{act}}\zeta+2\|e_i^k(s)\|_\infty\notag\\
&\lesssim\zeta+L_e+L_d+\omega\Lambda_T+\frac1T
\lesssim\zeta,
\end{align}
where the last inequality follows from
\eqref{eq:last-noise-scale} and $\zeta\le1$.
Since every state is visited again
during $[T_0,T)$ by \eqref{eq:adaptive-visit-count},
\eqref{eq:last-stable-certificate} gives
\[
\max_{i,s}f_i^{N_T(s)-1}(s)\lesssim\zeta.
\]
Furthermore, all updates during $[T_0,T)$ are small.
Hence, since $\tau_{N_T(s)-1}(s)\in[T_0,T)$ for every
$s$, \eqref{eq:online-advantage-sensitivity} and
\eqref{eq:online-small-movement} imply
\[
2\max_{i,s}\|\bar A_i^{\pi^T}(s)
-\bar A_i^{N_T(s)-1}(s)\|_\infty
\le\frac{L_{\bar A}n\eta M\omega\Lambda_T}{1-\gamma}
\lesssim\zeta.
\]
Applying Lemma~\ref{lem:online-ne-gap}(i) at time $T$
therefore yields
\[
(1-\gamma)\operatorname{Gap}(\pi^T)\lesssim\zeta.
\]
Substituting \eqref{eq:adaptive-last-zeta} completes the proof.
\end{proof}

\subsection{Proof of Corollary~\ref{corr:fixed-last-iterate}}
\begin{proof}
We follow the proof of Theorem~\ref{thm:adaptive-last-iterate},
with two modifications to Steps~1 and~2. Since the rest of the
argument remains unchanged, we outline only the main differences.
Take $\eta$ as in \eqref{eq:online-final-tuning} and let
\begin{align*}
\zeta=\min\bigg\{\frac18,c_\zeta\bigg[
\bigg(\frac{n^3H_{\mathrm{hit}}A_{\max}\Lambda_T^2}{\eta^3T}
+\frac{n|\mathcal S|H_{\mathrm{hit}}^2}{(1-\gamma)T}\bigg)^{1/9}
\!\!\!\!\!+\beta+L_{\widehat A}\bigg]\bigg\},\quad
\omega=\min\bigg\{\frac14,
\frac{c_\omega nH_{\mathrm{hit}}\Lambda_T}
{\eta\zeta^2T}\bigg\},
\end{align*}
where $c_\eta$ is sufficiently small, $c_\omega$ is
sufficiently large, and finally $c_\zeta$ is sufficiently
large. As before, we may assume $\zeta<1/8$. Then the cap on $\omega$ is inactive, and we have
$\omega A_{\max}\Lambda_T\le
(c_\omega/c_\zeta^9)\eta^2\zeta^7/n^2$
and $\beta+L_{\widehat A}\le\zeta/c_\zeta$. In particular, $M<5$, the small-noise condition holds,
and $\beta+L_e<\zeta/C_0$. We work on the same
high-probability event as in the proof of
Theorem~\ref{thm:adaptive-last-iterate}.

\smallskip\noindent
\emph{Modification to Step~1.}
Since our choice of $\eta$ ensures
\eqref{eq:online-potential-absorption} and
\eqref{eq:online-cumulative-absorption}, we can bound the
cumulative improvement and policy movement at each state
directly using Lemma~\ref{lem:online-potential-improvement}(ii).
Indeed, applying \eqref{eq:online-linear-budget} with
$\mu=\delta_s$ and using $d_{\delta_s}^k(s)\ge1-\gamma$
gives
\begin{align*}
\sum_k\sum_i\langle\Delta_i^k(s),r_i^k(s)\rangle
\lesssim\frac{n}{1-\gamma},
\qquad
\sum_k x_k\lesssim\frac{n}{(1-\gamma)\zeta}.
\end{align*}
Consequently, \eqref{eq:last-substantial-count} gives
$O(n/(\eta\zeta^2))$ substantial updates per state,
while the second term under the ninth root in our choice
of $\zeta$ absorbs the additional factor $1/(1-\gamma)$
in the movement bound, yielding the same visitation
guarantee \eqref{eq:adaptive-visit-count}.
Moreover, with $L=\lceil\Lambda_T/\omega\rceil$, we have $\frac{c_\omega n}{2\eta\zeta^2}
\le\frac{T}{H_{\mathrm{hit}}L}
\le\frac{c_\omega n}{\eta\zeta^2}$. Thus, the same pigeonhole argument yields an interval
$[h-L,h+L)$ of consecutive small updates at every
state $s$, with $h+L\le T/(64H_{\mathrm{hit}})$.

\smallskip\noindent
\emph{Modification to Step~2.}
For fixed feedback, we control the variation in the
surrogate advantages by tracking the conditional mean
of the estimator directly. Indeed, by
\eqref{eq:estimator-formula}, each coordinate of this
conditional mean is the difference between the expectation
of $g_i(s,\cdot)$ with $a_i$ fixed and its expectation
under the local joint policy. Hence, under the same
conditions on $h$ and $k$ as in Step~2, for every
$h-L\le\ell\le j\le k$, we have
\begin{align*}
\big\|\mathbb E_{\tau_j(s)}[\widehat A_i^j(s)]
-\mathbb E_{\tau_\ell(s)}[\widehat A_i^\ell(s)]\big\|_\infty
&\le2\sum_{u=\ell}^{j-1}x_u
\lesssim\omega\Lambda_T,
\end{align*}
where the first inequality follows from
\eqref{eq:advantage-span-policy-difference} and the product
TV bound, and the second follows from
\eqref{eq:online-small-movement} and
$n\eta/(1-\gamma)\lesssim1$.
Therefore, applying \eqref{eq:tracking-general-window}
with $l=h-L$ and
$v=\mathbb E_{\tau_j(s)}[\widehat A_i^j(s)]$
for $j\in\{h,k\}$, and arguing as in
\eqref{eq:tracking-small-last-iterate} and
\eqref{eq:online-terminal-score-variation}, yields
\begin{align*}
&\|r_i^k(s)-r_i^h(s)\|_\infty
+\big\|r_i^k(s)
-\mathbb E_{\tau_k(s)}[\widehat A_i^k(s)]\big\|_\infty\lesssim
\sqrt{\omega A_{\max}\Lambda_T/\zeta}
+\omega\Lambda_T+\frac1T.
\end{align*}
Since \eqref{eq:slackness-defect} remains unchanged,
our parameter choices and
$\lambda=(1-\gamma)/(\eta\zeta)$ give, for 
large $c_\zeta$,
\begin{align*}
-\lambda\langle\pi_i^h(s),r_i^h(s)\rangle
\!+\!\|r_i^k(s)-r_i^h(s)\|_\infty
\!\lesssim\!
\sqrt{\omega A_{\max}\Lambda_T/\zeta}
\!+\!\frac{\lambda}{T}
\!+\!\frac{\omega\Lambda_T}{\zeta}\!<\!\frac{C_{\mathrm{act}}\eta\zeta^3}{c_\omega n}
\!\le\!\frac{C_{\mathrm{act}}\zeta H_{\mathrm{hit}}L}{T}.
\end{align*}
Thus, the threshold comparison in
\eqref{eq:no-activation-last} again rules out any
subsequent substantial update at $s$. Moreover, by
Assumption~\ref{ass:online-one-sample-oracle} and the
preceding tracking bound, $\|e_i^k(s)\|_\infty
\lesssim L_{\widehat A}
+\sqrt{\omega A_{\max}\Lambda_T/\zeta}
+\omega\Lambda_T+1/T
\lesssim\zeta$,
which establishes \eqref{eq:last-stable-certificate}.

Finally, since $n\eta L_{\bar A}/(1-\gamma)\lesssim1$,
Step~3 applies without modification and gives
$(1-\gamma)\operatorname{Gap}(\pi^T)\lesssim\zeta$.
Substituting our choice of $\zeta$ completes the proof.
\end{proof}

\end{document}